\pdfoutput=1
\documentclass[letterpaper]{article} 
\let\origaddcontentsline\addcontentsline
\usepackage{aaai2027}  
\usepackage[hyphens]{url}  
\usepackage{graphicx} 
\usepackage{natbib}  
\usepackage{caption} 
\DeclareCaptionStyle{ruled}{labelfont=normalfont,labelsep=colon,strut=off} 

\usepackage{booktabs}

\usepackage{amsmath}
\usepackage{amssymb}
\usepackage{amsthm}
\usepackage{multirow}
\usepackage{tikz}
\usetikzlibrary{arrows.meta,decorations.pathreplacing}

\usepackage{array}
\usepackage{tabularx}
\usepackage{threeparttable}
\usepackage{multicol}
\usepackage{subcaption}
\usepackage{placeins}
\usepackage{xcolor}
\usepackage{enumitem}
\usepackage[titles]{tocloft}
\newenvironment{tnotes}{\begin{tablenotes}[flushleft]\footnotesize}{\end{tablenotes}}
\newcommand{\src}{\textit{Source:}\ }
\DeclareUrlCommand\file{\urlstyle{tt}}
\newcommand{\Cov}{\mathrm{Cov}}
\newtheorem*{propstar}{Proposition}
\providecommand{\texorpdfstring}[2]{#1}

\newtheorem{proposition}{Proposition}
\newtheorem{assumption}{Assumption}
\newcommand{\E}{\mathbb{E}}
\newcommand{\Var}{\mathrm{Var}}

\title{How Much of the Satellite--Poverty Temporal Gap Is Survey Noise?\\
Measuring and Respecting the Label-Noise Ceiling}
\author{
    Shammo Biswas,
    Md. Fahmid-Ul-Alam Juboraj,
    Md. Golam Rabiul Alam,
    Md. Ashraful Alam
}
\affiliations{
    BRAC University, Dhaka, Bangladesh\\
    \{shammo.biswas, md.fahmid.ul.alam.juboraj\}@g.bracu.ac.bd,
    \{rabiul.alam, ashraful.alam\}@bracu.ac.bd
}

\begin{document}

\maketitle

\begin{abstract}
Satellite imagery can map local wealth where household surveys are sparse, but
predicting wealth \emph{change}, which program evaluation and monitoring require,
is much harder. We show that much of this gap lies in the labels. Each ``ground
truth'' averages the asset index of only about 20 surveyed households, so
differencing two rounds compounds their sampling noise while the true signal is
far weaker. We introduce SANE (Survey-Anchored Noise Estimation), which
estimates the household variance behind this noise from public labels alone
and fixes a deep regressor's label-noise variance at each cluster's survey
sample size. The estimated variance yields a reliability bound on the $r^2$
any predictor can achieve and a decomposition attributing 30\% of the
level-to-change gap to sampling noise, and fused survey--satellite estimates
have 12.2\% lower MSE than the survey's own labels against later surveys at
matched locations. Our foundation-model variant, SANE-F, reaches $r^2 = 0.74$
for wealth levels, yet cluster-level change prediction stays near zero across
models: ResNet SANE reaches $r^2 = 0.004$ against a reliability bound of
$0.678$. Aggregated to time-stable districts, where labels are reliable,
differenced predictions reach $r^2 = 0.10$--$0.20$. On SustainBench's
five-country LSMS household panel, about half the change-label variance is still
sampling noise, and differenced predictions of our DHS-trained models explain
essentially none of it. Wealth change should therefore be reported only at
scales the survey design supports: detecting a 0.2\,SD change requires pooling
about 140 clusters per round.
\end{abstract}

\begin{links}
    \link{Code and extended version}{https://github.com/shammo-biswas/survey-noise-ceiling}
\end{links}

\section{Introduction}
\label{sec:intro}

Fine-grained poverty measurements underpin aid targeting, program
evaluation and SDG tracking, yet household surveys such as the Demographic
and Health Surveys (DHS) are expensive and infrequent
\citep{burke2021using}. A decade of work has shown that machine learning on
satellite imagery fills much of the \emph{spatial} gap, explaining roughly
$70\%$ of the variation in survey-derived cluster wealth
\citep{jean2016combining,yeh2020using,yeh2021sustainbench,cong2022satmae},
and these measures now feed policy directly \citep{ratledge2022using},
making the reliability of satellite-measured \emph{change} a first-order
concern.

The \emph{temporal} picture is far less encouraging. Prior work reports
strong village-level prediction of wealth \emph{levels} but only about half
that accuracy for district-aggregated \emph{change} \citep{yeh2020using}; in
our own train-on-past, test-on-future evaluation, level accuracy drops by
roughly a quarter, and direct cluster-level change prediction is close
to uninformative across methods. The default response has been better
models; we follow that path to its frontier and show that it does not close
the gap: a quantifiable part lies in the labels.

The ``ground truth'' wealth of a DHS cluster
is the mean asset index \citep{filmer2001estimating,rutstein2004dhs} of a
small sample: here the median label averages $22$ surveyed households
\citep{yeh2021sustainbench}, implying a label-noise variance $s^2/n_c$ that
attenuates any predictor's measured $r^2$
\citep{fuller1987measurement} and is
\emph{twice as damaging for differences}, since the change between two
noisy means carries the noise of both waves while the true signal is much
smaller. Deep approaches have largely ignored this structure, assuming
homoscedastic labels or learning variance freely from images
\citep{kendall2017uncertainties}, conflating label noise with model
uncertainty.

\begin{figure*}[t]
  \centering
  \includegraphics{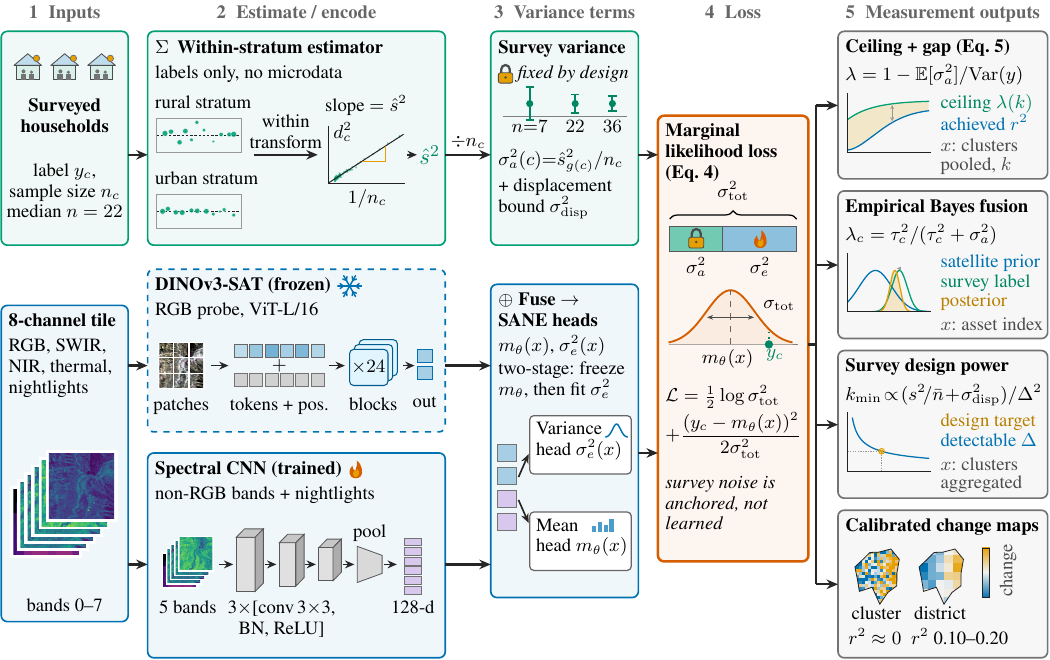}%
  \caption{The SANE-F pipeline. Public cluster labels alone identify $\hat
  s^2$ from the within-stratum slope of $(y_c-\bar y_S)^2$ on $1/n_c$;
  dividing by $n_c$ fixes $\sigma_a^2(c)$, a \emph{known} constant in
  \eqref{eq:loss}. Because $\sigma_{\mathrm{tot}}^2$ splits into survey and
  model terms, one trained model yields all four measurement outputs.}
  \label{fig:pipeline}
\end{figure*}

We place the survey sampling process at the center of the learning problem
(Fig.~\ref{fig:pipeline}). The paper estimates one quantity, the household
variance $s^2$ behind each label's sampling noise $s^2/n_c$, and its goal is
measurement under noisy labels, not accuracy: no label is corrected, and the
bound, decomposition, fusion and power law all follow from that estimate.
We make four contributions.

(1)~We introduce \textbf{SANE} (Survey-Anchored Noise Estimation), which recovers the household variance $s^2$ from public cluster labels
alone, with no microdata, then fixes each cluster's label-noise variance at
its actual DHS sample size, $\sigma_a^2(c)=s^2/n_c$. The objective is the
exact marginal maximum likelihood of a hierarchical survey model, so the
aleatoric term comes from the survey design rather than the network, which
therefore cannot inflate it to down-weight hard examples. SANE is
backbone-agnostic.

(2)~From $\sigma_a^2$ we derive a bound on the $r^2$ any predictor can
achieve against these noisy labels, and an exact decomposition of the
level-to-change gap separating \textbf{the cost of less reliable labels}
from what modeling might recover: holding reliability-corrected level
accuracy fixed, $30\%$ of the gap is sampling noise (${\sim}72\%$ with GPS
displacement bounded).

(3)~Treating the satellite prediction as a prior on the survey mean yields
posterior maps provably no worse than either source. On geographically
matched pairs of survey rounds, these fused labels achieve $12.2\%$ lower MSE
against the held-out round-two label than \textbf{the survey's own labels}
do, $3.9$ points of it from the imagery beyond image-free shrinkage, to our
knowledge the first demonstration that satellite-informed
estimates improve on the survey itself on independent data.

(4)~Cluster-level change is near zero for every method we trained, and stays
so on \textbf{true household panels} with no spatial mismatch; at the scale of
time-stable districts the labels become reliable and differenced level
predictions explain part of the change. Eq.~\eqref{eq:power} then prices
detectability in households: a $0.2$-SD change needs ${\sim}142$ pooled
clusters per round.

Anchoring costs nothing in accuracy. Under the anchored loss SANE-F, the
foundation-model instantiation of SANE, reaches $r^2 = 0.737$ on
SustainBench, above a plateau near $0.70$ that has held across a decade of
feature pipelines and backbones. Under a uniform recalibration protocol, the
anchored models are also the best calibrated we tested, by the widest margin
where survey noise dominates. Because the total variance splits into a survey
and a model term, contributions~2 to~4 are read off \emph{one} trained model
rather than separate procedures. Proofs and further analyses are in
Secs.~A--P of the extended version.

\section{Related Work}
\label{sec:related}

\paragraph{Satellite poverty mapping and temporal generalization.}
Satellite-based poverty mapping has progressed from nightlight-transfer
models \citep{jean2016combining} to continent-scale, multispectral, and
foundation-model representations
\citep{yeh2020using,rolf2021generalizable,chi2022microestimates,%
cong2022satmae,szwarcman2024prithvi}, evaluated on standardized benchmarks
\citep{yeh2021sustainbench,koh2021wilds,sharma2024kidsat}, with strong cross-sectional but weaker temporal
performance; a fuller taxonomy is in the extended version. Throughout, the survey
label is treated as ground truth, even where satellite wealth carries
policy weight \citep{ratledge2022using}. The temporal gap is usually
attributed to distribution shift, motivating temporal architectures and
pretraining on satellite time series \citep{zheng2026tempov}.

Imagery also
changes over time for reasons unrelated to wealth: atmospheric and seasonal
effects \citep{song2001classification} and cross-sensor differences between
Landsat generations \citep{roy2016characterization} and between DMSP and VIIRS
nightlights \citep{li2020harmonized}. Direct
attempts at change are rare and report weak results
\citep{kondmann2020measuring}, and
SustainBench's asset-index \emph{change} task, which we re-diagnose, has
stayed weak. \citet{yeh2020using} report that satellite estimates
explain up to half of \emph{district-aggregated} wealth change, evidence
consistent with but not explained by our two-scale account.

\paragraph{Survey sampling, small-area estimation, and uncertainty
learning.}
Noise attenuation of measured correlations and shrinkage of noisy direct
estimates toward a model are foundational in small-area estimation
\citep{fay1979estimates,elbers2003micro,rao2015small}, as are the DHS asset
index and its GPS displacement
\citep{rutstein2004dhs,burgert2013geographic}.
Deep poverty-mapping work has rarely engaged this theory. On the learning side, a freely learned heteroscedastic variance
\citep{kendall2017uncertainties} can down-weight hard examples and
destabilize the mean \citep{seitzer2022pitfalls}, and supplies no external
anchor for label-noise magnitude; ensembles
\citep{lakshminarayanan2017simple}, calibration
\citep{guo2017calibration,kuleshov2018accurate}, and conformal prediction
\citep{angelopoulos2023conformal} all calibrate against the \emph{observed}
labels without separating survey measurement noise from latent outcome
uncertainty, while label-noise learning \citep{song2022learning} must infer
the noise. Ours is estimated once from public survey labels and held fixed
during training, rather than inferred jointly with the model.

\section{Method}
\label{sec:method}

Figure~\ref{fig:pipeline} summarizes the pipeline: a survey noise model
(Sec.~\ref{sec:noise-model}), $s^2$ from labels alone (Sec.~\ref{sec:s2}),
the anchored loss (Sec.~\ref{sec:loss}), and what follows from it
(Secs.~\ref{sec:ceiling}--\ref{sec:displacement}).

\subsection{Survey Sampling Noise Model}
\label{sec:noise-model}

Let $\mu_c$ denote the true (unobservable) mean asset index of cluster $c$,
and let $x_c$ denote its satellite image. The DHS does not observe $\mu_c$;
it surveys a finite sample of $n_c$ households and reports the sample mean
\begin{equation}
  y_c \;=\; \frac{1}{n_c}\sum_{h=1}^{n_c} z_{ch},
  \qquad
  \Var\!\left(y_c \mid \mu_c\right) \;=\; \frac{s_c^2}{n_c}
  \;=:\; \sigma_a^2(c),
  \label{eq:sigma-a}
\end{equation}
where $z_{ch}$ is the asset index of household $h$ and $s_c^2$ is the
within-cluster household variance. The quantity $\sigma_a^2(c)$ is \emph{aleatoric label noise fixed by
survey design}: known once $s_c^2$ and $n_c$ are, irreducible by any model,
and, as shown below, what caps any predictor's accuracy against
$y_c$. In practice we use $\sigma_a^2(c) = \mathrm{DEFF}\cdot s^2_{g(c)}/n_c$,
where $g(c)$ indexes urban or rural status and $\mathrm{DEFF}$ is a
design-effect multiplier (default $1$; Sec.~C.4). No
finite-population correction applies (Sec.~C.6): $\mu_c$ is the place's
superpopulation wealth level, not one round's roster.

A wealth \emph{change} label between two survey rounds,
$\Delta y = y_c(t_2) - y_c(t_1)$, is a difference of two independent noisy
means, so the survey noises compound:
\begin{equation}
  \sigma_a^2(\Delta y) \;=\; \frac{s_1^2}{n_1} + \frac{s_2^2}{n_2}.
  \label{eq:delta-var}
\end{equation}
The true change signal is far weaker than the cross-sectional
$\Var(\mu_c)$, so change prediction suffers a double penalty: twice the
noise on a much weaker signal.

\begin{assumption}[Hierarchical survey model]
\label{ass:model}
(i)~$\mu_c \sim \mathcal{N}\!\big(m_\theta(x_c),\,\tau_\theta^2(x_c)\big)$;
(ii)~$y_c \mid \mu_c \sim \mathcal{N}\!\big(\mu_c,\,\sigma_a^2(c)\big)$ with
$\sigma_a^2(c)$ known given $s^2$ and $n_c$;
(iii)~sampling noise is independent across clusters and rounds, and
of $\mu_c$ given $x_c$.
\end{assumption}

The results below do not rely on Assumption~\ref{ass:model} equally.
Identity \eqref{eq:sigma-a} needs only uncorrelated within-cluster draws
with finite variance, and the bound, decomposition \eqref{eq:gap},
power law and aggregation curve inherit this and are
distribution-free. Normality enters only the likelihood \eqref{eq:loss},
the posterior and interval coverage, verified on LSMS microdata.

\subsection{Estimating $s^2$ from Labels Alone}
\label{sec:s2}

The single unknown in \eqref{eq:sigma-a} is $s^2$. Exact per-cluster values
require restricted DHS microdata; we instead estimate $s^2$ from public
cluster-level labels, making the method usable by any group working with
released SustainBench-style data. Define a stratum $S$ as a
(country $\times$ urban status $\times$ survey year $\times$ admin-1 region)
cell; all its clusters come from one survey round, so no real temporal
change enters within-stratum contrasts. Decompose the dispersion of cluster means inside a stratum as
$\E[(y_c - \bar{y}_S)^2] \approx \sigma_b^2 + s^2/n_c$, where
$\sigma_b^2$ is genuine between-cluster variation and $s^2/n_c$ the
sampling term we seek. The within (fixed effects) transform, demeaning both
$d_c^2=(y_c-\bar y_S)^2$ and $u_c = 1/n_c$ by their stratum means, removes
$\sigma_b^2$, so the pooled slope consistently estimates $s^2$:
\begin{equation}
  \hat{s}^2 \;=\;
  \frac{\sum_{c}\tilde u_c\,\tilde d_c^2}{\sum_{c}\tilde u_c^2},
  \qquad
  \tilde v_c := v_c - \bar v_{S(c)}.
  \label{eq:s2-hat}
\end{equation}
We retain strata with at least $8$ clusters and estimate urban and rural
slopes separately with shrinkage toward the global value, urbanicity being
the dominant axis of heterogeneity ($\hat s^2_R = 5.56$ vs.\
$\hat s^2_U = 0.89$; Sec.~C.1). A stratum-level bootstrap gives a 95\%
interval $[\,1.15,\,3.74\,]$ around $\hat s^2=2.298$ ($t=5.09$; 82{,}786
clusters in 2{,}158 strata), and every downstream ceiling and decomposition
carries this band.

Fitting dispersion against $1/n$ folds deviations from simple random
sampling into $\hat s^2$, so the estimator assumes only that label noise
scales as $1/n$ on average. Regressing repeat-surveyed locations' disagreement
on $1/n_1+1/n_2$ instead fails: between-location
variation, true change and displacement all enter that contrast
(Sec.~C.3).

\subsection{The $n$-Anchored Loss as Marginal Maximum Likelihood}
\label{sec:loss}

The network outputs a mean $m_\theta(x)$ and a nonnegative model variance
$\sigma_e^2(x)=\mathrm{softplus}(r_\theta(x))+\epsilon$. Under
Assumption~\ref{ass:model} with $\tau_\theta^2(x)=\sigma_e^2(x)$, integrating
out $\mu_c$ leaves the Gaussian marginal $y_c\,|\,x_c \sim
\mathcal{N}(m_\theta(x_c), \sigma_{\mathrm{tot}}^2(c))$ with
$\sigma_{\mathrm{tot}}^2(c) = \sigma_e^2(x_c) + \sigma_a^2(c)$, whose
negative log marginal likelihood is
\begin{equation}
  \mathcal{L}(\theta) = \frac{1}{|B|}\sum_{c\in B}
  \Big[
  \frac{\big(y_c - m_\theta(x_c)\big)^2}{2\,\sigma_{\mathrm{tot}}^2(c)}
  + \tfrac{1}{2}\log \sigma_{\mathrm{tot}}^2(c)
  \Big].
  \label{eq:loss}
\end{equation}
This is the heteroscedastic Gaussian NLL \citep{kendall2017uncertainties}
except that the aleatoric term is \emph{fixed by the survey design and passed
per sample}, so the network cannot inflate it; $\sigma_e^2(x)$ captures
epistemic and representation error: the variance of the \emph{latent}
residual $m_\theta(x)-\mu$, which the fusion of Sec.~\ref{sec:fusion} uses as
its prior variance.

We study four variants of \eqref{eq:loss}: \textsc{homo} (plain MSE),
\textsc{learned} ($\sigma_{\mathrm{tot}}^2=\sigma_e^2$, the Kendall--Gal
baseline), \textsc{anchored} ($\sigma_{\mathrm{tot}}^2=\sigma_a^2$), and \textsc{both}
($\sigma_a^2+\sigma_e^2$). The anchored variants constitute SANE; the
flagship is two-stage \textsc{both}, freezing the mean and retraining only
the variance head. Following \citet{seitzer2022pitfalls} we apply
$\beta$-NLL with $\beta=0.5$, since plain NLL lets the variance head
down-weight hard examples and degrades the mean ($r^2\,0.71 \to 0.66$).

\subsection{SANE-F: A Foundation-Model Stress Test}
\label{sec:hybrid}

The SANE loss is backbone-agnostic, so SANE names a method rather than a
network, and the bound argument grows stronger with the level predictor it
is tested against. SANE-F, the ``F'' for foundation model, is the single instantiation we
name separately: a \emph{frozen} DINOv3-SAT ViT-L/16 embedding of the RGB
bands \citep{simeoni2025dinov3} concatenated with a \emph{trained} spectral
CNN over the remaining bands, sharing no weights with the ResNet models and
trained under the identical loss and evaluation (Sec.~D). Where a
result says ``SANE'' without the suffix, the backbone is the multispectral
ResNet-18. Freezing is a choice, not a limitation: Proposition~\ref{prop:ceiling}
bounds fine-tuned models identically, as a LoRA fine-tune confirms
(Sec.~\ref{sec:res-level}).

DINOv3-SAT is pretrained on $0.6$\,m RGB, whereas
the benchmark provides $30$\,m 8-band Landsat. SANE-F's role is instrumental:
it tests whether the strongest available representation improves change
accuracy along with levels.

\subsection{The Label-Reliability Bound and the Gap Decomposition}
\label{sec:ceiling}

Because the target $y$ is itself noisy, no predictor can reach $r^2=1$.
Write $y=\mu+e$ with $e$ the sampling noise, independent of $\mu$ and of
any function of $x$.

\begin{proposition}[Reliability ceiling]
\label{prop:ceiling}
Let $\lambda = \big(\Var(y) - \E[\sigma_a^2]\big)/\Var(y) \in [0,1]$
denote the reliability of the labels. Then for any predictor $f(x)$,
$r^2(f(x),y) = \mathrm{corr}^2(f(x),y) \le \lambda$, with equality
approached as $f(x)\to\E[\mu\,|\,x]\to\mu$.
\end{proposition}

The proof is second-moment algebra (Sec.~B.1). Note $\lambda$ is an
\emph{upper bound} on agreement with noisy labels, not a target or a
readiness certificate: equality needs $\E[\mu\,|\,x]\to\mu$, so imagery must
determine latent wealth. It yields a computable bound per task and scale, reported with
stratum-bootstrap intervals as an \emph{estimated bound under the stated
survey-noise model}; the corrected accuracy
$r^2_{\mathrm{corr}} = r^2_{\mathrm{obs}}/\lambda$; and an \emph{exact} gap
decomposition. Writing
$r^2 = r^2_{\mathrm{corr}}\,\lambda$ for each setting and abbreviating
$a := r^2_{\mathrm{corr,lvl}}$ and $b := r^2_{\mathrm{corr},\Delta}$,
\begin{equation}
  r^2_{\mathrm{lvl}} - r^2_{\Delta}
  \;=\;
  a\,\big(\lambda_{\mathrm{lvl}} - \lambda_{\Delta}\big)
  \;+\;
  \big(a - b\big)\,\lambda_{\Delta},
  \label{eq:gap}
\end{equation}
whose first term is the irreducible survey-noise share and whose second the
model-addressable share. Identity \eqref{eq:gap} is algebraic, but the split
depends on term order: the noise term is the $r^2$ a predictor of level
accuracy $a$ would lose on labels as reliable as change labels. The modeling
content lies in $\lambda$, whose range across the $s^2$ bootstrap interval
we report.

\subsection{Empirical Bayes Fusion with a Domination Guarantee}
\label{sec:fusion}

Assumption~\ref{ass:model} makes the satellite model a per-cluster
\emph{prior} and the survey label a noisy \emph{observation}, so the
posterior over the true wealth $\mu_c$ is available in closed form:
\begin{equation}
  \hat\mu_c = \lambda_c\, y_c + (1-\lambda_c)\, m_\theta(x_c),
  \quad
  \lambda_c = \frac{\tau_c^2}{\tau_c^2 + \sigma_a^2(c)},
  \label{eq:posterior-mean}
\end{equation}
with $\tau_c^2 = \sigma_e^2(x_c)$ from the model-variance head of the
\textsc{both} variants, whose loss separates label noise from residual
variance; for \textsc{homo} or \textsc{learned} sources we
subtract $\sigma_a^2$ from the learned total.

\begin{proposition}[Domination]
\label{prop:domination}
Under Assumption~\ref{ass:model} (see Sec.~\ref{sec:res-fusion} for a
diagnostic violation), the posterior mean \eqref{eq:posterior-mean}
satisfies $\E[(\hat\mu_c - \mu_c)^2] =
\tau_c^2\sigma_a^2(c)/(\tau_c^2+\sigma_a^2(c)) \le
\min(\sigma_a^2(c), \tau_c^2)$.
\end{proposition}

The fused map is pointwise no worse than either input, provided
$\sigma_a^2$ is correct, the prior roughly unbiased and $\tau_c^2$
calibrated. We validate it \emph{externally}, against a later survey label
at a geographically matched location (Sec.~\ref{sec:change}), whose sampling
noise is independent of round one's (Sec.~\ref{sec:res-fusion}).

The same algebra applies to change: with
$\tau_\Delta^2 = \tau_1^2 + \tau_2^2$ and
$\sigma_\Delta^2 = \sigma_a^2(1) + \sigma_a^2(2)$, the shrinkage weight
$\rho_c = \tau_\Delta^2/(\tau_\Delta^2 + \sigma_\Delta^2)$ yields posterior
change maps with per-cluster intervals and improves held-out district
change estimates by $9.8\%$.

\subsection{Two Scales of Change and Survey Design Power}
\label{sec:change}

DHS re-surveys draw fresh enumeration areas each round, so no
cluster-level panel exists in the public data. We therefore construct change labels geographically, greedily matching
clusters from different rounds within a country and urban/rural stratum by
nearest neighbor inside the DHS displacement radius ($2$\,km urban,
$5$\,km rural; the $1\%$ of rural clusters displaced up to $10$\,km are left
unmatched), with a minimum three-year gap: $13{,}378$ pairs at a median
separation of $1.31$\,km ($33$ countries, 2004--2019). Such a pair compares two nearby but \emph{distinct} places, so its
difference carries spatial mismatch on top of the doubled sampling noise:
the variance of these pseudo-panel labels is $28\%$ sampling noise and $43\%$
spatial mismatch at each pair's own separation, leaving $29\%$
(${\approx}0.26$) unexplained by these two components: true change plus any
noise not modeled here. Sec.~\ref{sec:res-change} repeats the
decomposition on true household panels.

Equation \eqref{eq:delta-var} explains why cluster-level change labels are
so noisy, and it also motivates aggregation. Aggregating $k$ clusters of a
district with household counts $n_i$ into the $n$-weighted district mean
($N=\sum_i n_i$), the sampling variance of the aggregate falls as
\begin{equation}
  \sigma_a^2(\text{district})
  = \sum_i \Big(\frac{n_i}{N}\Big)^{\!2}\frac{s_i^2}{n_i}
  \;\approx\; \frac{\bar s^2}{N},
  \label{eq:district-var}
\end{equation}
roughly a factor $k$ below the per-cluster noise. Aggregation changes the
task as well as the labels, since it also averages out model error and
local variation that imagery cannot capture. We therefore claim only that
cluster-level change labels at DHS sample sizes are too noisy to support
change maps, while district-level labels are reliable enough to assess them.
Inverting the same algebra (Sec.~B.6) gives the minimum number of
aggregated clusters (average size $\bar n$) needed to detect a true change
$\Delta$ at level $\alpha$ and power $1-\beta$:
\begin{equation}
  k_{\min} =
  \frac{2\,(z_{1-\alpha/2}+z_{1-\beta})^{2}}{\Delta^{2}}
  \big(\mathrm{DEFF}\,s^{2}/\bar n + \sigma_{\mathrm{disp}}^{2}\big),
  \label{eq:power}
\end{equation}
that is, $k_{\min}\bar n$ households per round.

\subsection{Displacement Noise and Evaluation Protocol}
\label{sec:displacement}
\paragraph{Bounding displacement noise.}

DHS displaces released cluster coordinates by up to $2$\,km (urban) and
$5$\,km (rural), with a further $1\%$ of rural clusters displaced up to
$10$\,km, for privacy \citep{burgert2013geographic}. This injects a second
noise component our sampling term does not cover: the label
describes a location the image does not exactly show. We bound it with a sampling-noise-corrected semivariogram, evaluating its
spatial component at the $2$/$5$\,km radius that covers $99\%$ of clusters
(Sec.~B.8). The bound is material, roughly
doubling the test-split label-noise budget ($0.156 \to 0.356$). We
report it beside $\sigma_a^2$, fold it into the reliability bound
($\lambda_{\mathrm{fold}} = 0.923$ vs.\ $0.966$), and include
$2\sigma_{\mathrm{disp}}^2$ in \eqref{eq:power}.

\paragraph{Uncertainty evaluation protocol.}
\label{sec:uq-eval}

We score the Gaussian predictive distribution by NLL, ECE, $90\%$
coverage and width, and AUSE \citep{ilg2018uncertainty}, overall and for
policy-critical subgroups. Because test countries are unseen, every model is
also reported under one validation-fitted recalibration: a scalar $t$
minimizing validation NLL, applied to the non-anchored variance only.
Split-conformal intervals are a distribution-free complement.

\section{Experiments and Results}
\label{sec:results}

We evaluate on the SustainBench DHS asset-wealth task
\citep{yeh2021sustainbench}: $86{,}936$ clusters across $48$ countries, each
labeled with the mean PCA-based asset index of its surveyed households and
paired with an $8$-band $255\times255$ tile.

Each Landsat input is the per-pixel median of
cloud-free observations over a three-year window centered on the survey year;
nightlights are the DMSP annual composite nearest that year before 2012 and a
three-year VIIRS median from 2012 onward. Compositing suppresses seasonal and short-run
variation but not sensor changes; with the survey term fixed, such image-side
variation is absorbed by $\sigma_e$, and
change intervals still cover $0.90$ (Sec.~I).

The country-wise split (train
$59{,}617$ / val $16{,}776$ / test $10{,}543$) admits no spatial leakage.
Backbones are a multispectral ResNet-18, used for all same-backbone
uncertainty comparisons, and the frozen SANE-F model of
Sec.~\ref{sec:hybrid}; seeds are 3--5 where marked.

\subsection{The Noise Model Is Identified and Validated}
\label{sec:res-noise}

The within-stratum estimator (Eq.~\ref{eq:s2-hat}) yields
$\hat s^2 = 2.298$ ($t = 5.09$) from $82{,}786$ clusters in $2{,}158$
strata (interval $[1.15,\,3.74]$; urban $0.89$, rural $5.56$). It is
stable by sensor era but not by wealth ($10.75$ in the poorest tercile,
$0.49$ in the richest), so our grouped $\sigma_a^2$ \emph{understates} noise
for the poorest clusters and the irreducible share is conservative there.

Semi-synthetic recovery returns $s^2$ within $11\%$ bias and the implied
reliability within $0.01$ across six settings (Sec.~E.1). Identification
requires that within-stratum variation in $n$ be unrelated to latent
dispersion. Within strata, $n$ is essentially unrelated to wealth
($r = -0.03$), and controlling for satellite-predicted wealth leaves
$\hat s^2$ at $2.3$--$2.4$.

Two surveys whose cluster takes vary by design
(Colombia 2010, Egypt 2014) carry two thirds of the identifying variation;
excluding them raises $\hat s^2$ beyond what the spatial semivariogram
admits, and its admissible maximum ($2.95$) would raise the identified noise
share of Sec.~\ref{sec:res-gap} from $30\%$ to $39\%$, so the reported
estimate is conservative (Sec.~O.2). Likewise, the label-only $\hat s^2$ uses all
surveyed clusters, test countries included; from training and validation
countries alone it is $2.78$, raising the share to $37\%$. Finally, pooling $k$ random test
clusters per district-year raises achieved level $r^2$ in lockstep with the
bound $\lambda(k)$, from $0.659$ at $k{=}1$ to $0.791$ at $k{=}16$. This is a
levels result: it confirms the $1/k$ noise law behind aggregation, not change
itself.

\subsection{Level Benchmark and Calibration}
\label{sec:res-level}

The reliability bound on this split is $\lambda = 0.966$, so the level task
was never noise-limited; what had plateaued near $r^2 \approx 0.70$ was a
generation of models. SANE-F reaches $r^2 = 0.737 \pm 0.004$, four points
above the best prior baseline (Table~\ref{tab:level}), though its margin
over concatenated spectral statistics is within seed noise. Within the
ResNet tier the edge comes from having a variance head at all, not from
anchoring ($p \approx 0.12$): anchoring's value is the decomposition.

\paragraph{Calibration.}
Raw calibration is at parity (flagship NLL $1.635$ vs.\ $1.618$--$1.630$);
under country shift every heteroscedastic model under-estimates its variance
($t \approx 1.3$--$1.9$). After recalibration the anchored models
are best (NLL $1.589$, ECE $0.022$ against $1.591$--$1.599$ and
$0.028$--$0.034$), with the largest margin on the smallest-$n$ quartile,
where $s^2/n$ dominates (the poorest quintile is the exception, as the
wealth-dependent $s^2$ of Sec.~\ref{sec:res-noise} predicts). Split conformal
attains its $90\%$ target on held-out countries ($0.90$), and its intervals
are $14\%$ narrower on SANE-F than on the homoscedastic model ($3.73$ vs.\
$4.32$). Per-subgroup tables are in the extended version.

\begin{figure}[t]
  \centering
  \begin{minipage}[t]{0.315\columnwidth}
    \centering
    \includegraphics[width=\linewidth]{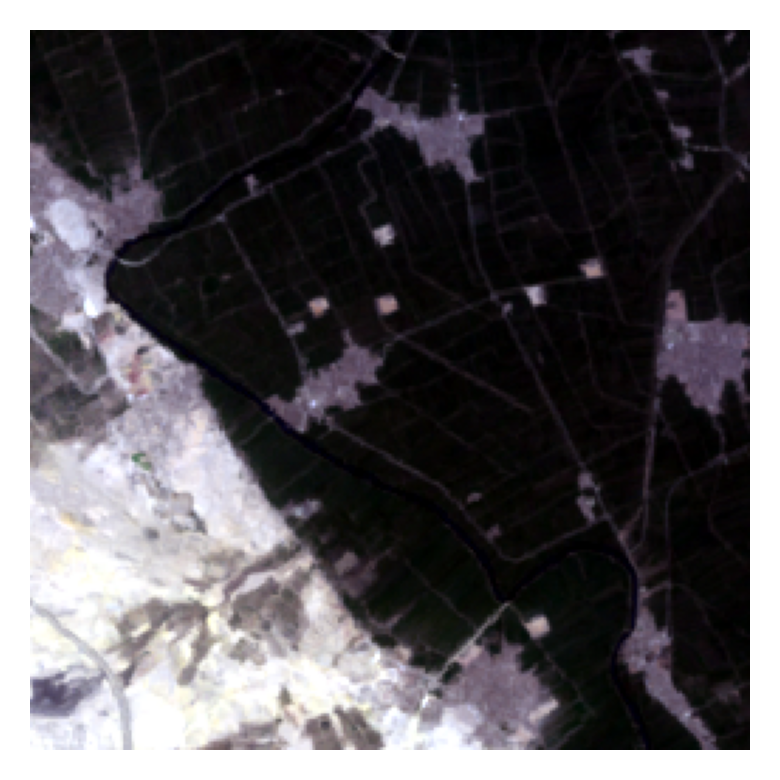}\\[1pt]
    {\footnotesize (a)}
  \end{minipage}\hfill
  \begin{minipage}[t]{0.315\columnwidth}
    \centering
    \includegraphics[width=\linewidth]{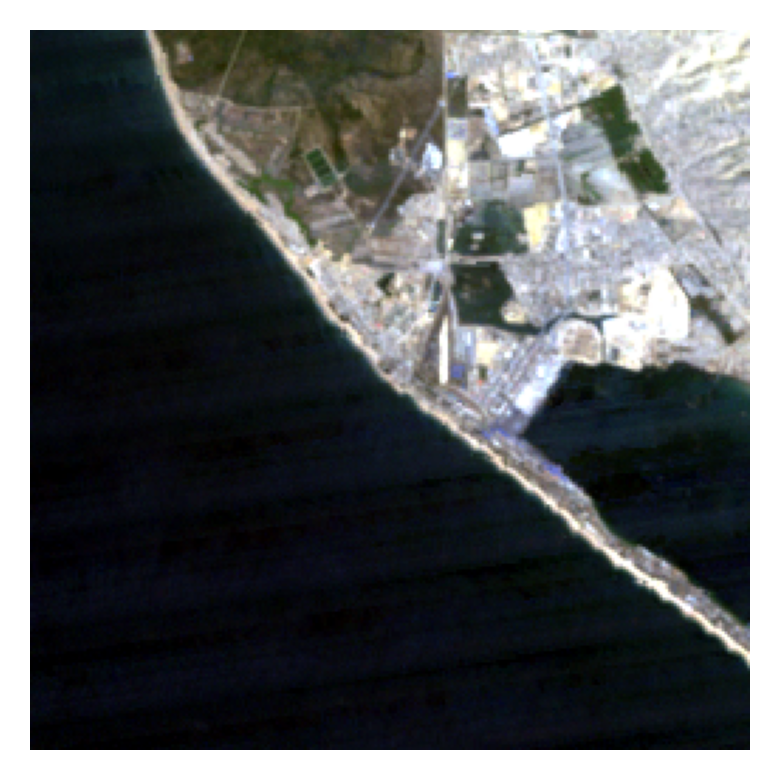}\\[1pt]
    {\footnotesize (b)}
  \end{minipage}\hfill
  \begin{minipage}[t]{0.315\columnwidth}
    \centering
    \includegraphics[width=\linewidth]{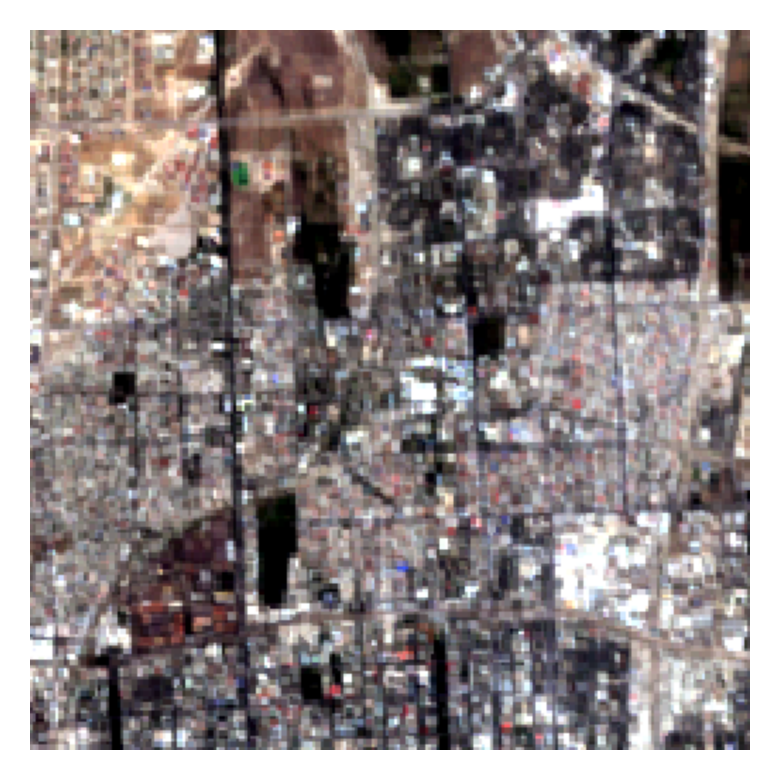}\\[1pt]
    {\footnotesize (c)}
  \end{minipage}
  \caption{Held-out variance splits (SANE-F).
  (a)~Label-noise-dominated: $n{=}7$, $\sigma_a{=}0.89$,
  $\sigma_{\mathrm{tot}}{=}1.18$. (b)~Model-error-dominated: $n{=}36$,
  $\sigma_a{=}0.16$, $\sigma_{\mathrm{tot}}{=}0.73$. (c)~Well measured and
  predicted: $n{=}52$, $\sigma_a{=}0.13$, $\sigma_{\mathrm{tot}}{=}0.51$.}
  \label{fig:tiles}
\end{figure}

\paragraph{Effect of anchoring on the variance decomposition.}
Fig.~\ref{fig:tiles} makes the split concrete: tiles can look equally
predictable in pixels yet carry very different uncertainty for reasons
visible only in $n_c$. Two controls locate the mechanism: anchoring without
a model-variance head keeps accuracy but undercovers badly (NLL $8.79$),
while fixing $s^2 = 1$ leaves accuracy unchanged ($r^2 = 0.686$) yet
corrupts every output built on it, from the fusion gain ($+3.7\%$ vs.\
$+8.5\%$) to the recalibrated intervals (ECE $0.041$ vs.\ $0.022$).

\paragraph{Representation helps levels, not change.}
SatMAE reaches only $0.634$, below an ImageNet ViT ($0.676$), and
the multispectral Prithvi-EO-2.0 \citep{szwarcman2024prithvi}
probes to $0.699$, below RGB-only
DINOv3-SAT: accuracy follows pretraining scale, not sensor match.
None of these representations moves change, and neither does fine-tuning: LoRA
\citep[$r{=}8$;][]{hu2022lora} reaches $r^2 = 0.741$ yet leaves cluster
change at $0.023$.

\begin{table}[t]
\centering
\footnotesize
\setlength{\tabcolsep}{2.2pt}
\caption{Level task, country-split test set ($n = 10{,}543$). Subscripts
denote standard deviations across 3--5 seeds; all other entries are single
runs.
Bold: best per column (Cov$_{90}$: closest to $0.90$), excluding the
$^{\P}$LoRA ablation. More baselines are in the extended version.}
\label{tab:level}
\begin{tabular}{@{}l ccccc@{}}
\toprule
Model & $r^2$ & NLL & ECE & Cov$_{90}$ & AUSE \\
\midrule
Random forest (our run) & .697 & -- & -- & -- & -- \\
\midrule
ResNet-18, homosc.\ $\sigma$ & $.675_{\pm.008}$ & 1.707 & \textbf{.029} & \textbf{.900} & .497 \\
ResNet-18, learned $\sigma$ & $.685_{\pm.002}$ & 1.630 & .088 & .849 & .308 \\
ResNet-18, ensemble & .686 & 1.629 & .082 & .853 & .314 \\
ResNet-18, SANE & .687 & 1.635 & .087 & .829 & .313 \\
\midrule
ViT-B (IN-1k), \textsc{both} & $.676_{\pm.004}$ & 1.619 & .085 & .849 & .309 \\
SatMAE (ViT-L), \textsc{both} & .634 & 1.778 & .133 & .750 & .313 \\
\midrule
Prithvi $+$ spec.\ stats & .714 & 1.545 & .058 & .847 & .339 \\
DINOv3 RGB probe & .714 & \textbf{1.526} & .054 & .888 & \textbf{.307} \\
DINOv3 $+$ spec.\ stats & $.719_{\pm.014}$ & 1.549 & .087 & .833 & .312 \\
SANE-F & $\mathbf{.737}_{\pm.004}$ & 1.610 & .077 & .809 & .347 \\
DINOv3 LoRA $+$ spec.$^{\P}$ & .741 & -- & -- & -- & -- \\
\bottomrule
\end{tabular}
\end{table}

\subsection{Ceilings, the Gap, and Its Decomposition}
\label{sec:res-gap}

\begin{figure}[t]
  \centering
  \includegraphics[width=\columnwidth]{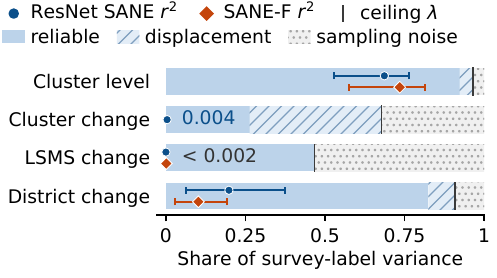}
  \caption{Achieved $r^2$ (ResNet SANE: $0.69$, $0.004$, ${<}\,0.002$,
  $0.20$; 95\% intervals, country-clustered, LSMS over clusters) against
  the sampling-only ceiling $\lambda$. SANE-F: level from one seed; no
  change-trained model for DHS pairs. Rows: $10{,}543$ test clusters;
  $13{,}086$ DHS pairs; five-country LSMS panel; $414$ held-out
  time-stable district pairs.}
  \label{fig:twoscale}
\end{figure}

The same setup reproduces the field's gaps. Under a temporal split
(train $\le 2013$, test $\ge 2015$) the level recipe drops from
$r^2 = 0.686$ to $0.520$, and every model family drops (deep models
by $0.14$--$0.17$, a random forest by $0.35$, ridge by $0.25$), so the gap is
not an artifact of one architecture. Cluster-scale change
prediction collapses to $r^2 = 0.004$ (Fig.~\ref{fig:twoscale}).

Holding reliability-corrected level accuracy fixed, the decomposition
(Eq.~\ref{eq:gap}) attributes $30.0\%$ of that gap to the lower
reliability of change labels ($\lambda_{\mathrm{lvl}} = 0.966$,
$\lambda_{\Delta} = 0.678$; $14.8$--$50.0\%$ across the $s^2$ interval).

Folding in the displacement bound (Sec.~\ref{sec:displacement}), which enters a change
label twice and is exactly what aggregation averages out, raises this to as
much as $71.9\%$ ($55.2$--$93.8\%$), a \emph{bound} rather than an
estimate, since the semivariogram also absorbs genuine fine-scale variation.
The share is the same with SANE-F ($30.0\%$), and the
``model-addressable'' remainder is an \emph{upper bound} on what modeling can
recover; we assign it no single cause. Across the bootstrap
interval the cluster-change bound spans $0.475$--$0.838$, while the
district bound never binds ($0.909$; $0.83$ with displacement).

\paragraph{Robustness.}
Violations of Assumption~\ref{ass:model} leave the decomposition standing:
the bound needs no Gaussianity, the DEFF multiplier absorbs
non-iid sampling, and a GLS variant with a per-survey random effect
($\hat\omega^2 = 0.242$) measures correlated survey noise, but its
components sum to $1.18$ against $\Var(\Delta y) = 0.947$, so we report it
only in the extended version (Sec.~E.4).

\subsection{The Two-Scale Change Result}
\label{sec:res-change}

Fig.~\ref{fig:twoscale} summarizes the paper's central empirical finding.
At cluster scale every change method is indistinguishable from predicting
zero ($r^2 = 0.004$, 95\% CI $0.000$--$0.011$), and change accuracy barely
varies with representation quality: as level $r^2$ rises from $0.675$ to $0.741$,
cluster-change $r^2$ stays within $0.016$--$0.029$ under the difflevels
pairing (the figure uses nearest-neighbor/time pairing). Survey noise caps
what can be \emph{validated} at this scale at $\lambda_\Delta = 0.678$, or
$0.263$ with displacement folded in, and every model falls one to two orders
of magnitude short of either cap.

On time-stable admin-1 units (GADM~4.1 boundaries, fixed across rounds),
aggregating level predictions (Eq.~\ref{eq:district-var}) and
differencing gives $r^2 = 0.20$ with the ResNet flagship (95\% CI
$0.06$--$0.37$; $414$ held-out district pairs) and $0.10$ with SANE-F
($0.03$--$0.19$), against a bound of $0.91$ that never binds. Label noise is only $8\%$ of the gap between level
and district change, so at this scale the shortfall is not label noise.

On the surveys' own region codes, which for $45\%$ of clusters do not track a fixed
area across rounds, the same analysis gives $0.49$. Leaving out any one
country gives $0.14$--$0.24$, and a learned ridge de-biasing layer
\emph{underperforms} the plain difference ($0.02$ vs.\ $0.20$; Sec.~O.3).

A natural objection is that pseudo-panel ``label noise'' is really the
spatial mismatch of comparing different places. True household panels have
none, yet sampling noise remains. On SustainBench's LSMS change task
($1{,}665$ labels from $1{,}287$ clusters in five countries, each the mean
change of the same households) the labels-only estimator is identified
($\hat s^2_\Delta = 1.58$, $t = 5.7$) and bounds change $r^2$ at
$\lambda_\Delta = 0.47$ (95\% CI $0.32$--$0.75$; lower still within single
countries): about half the variance of the benchmark's change labels is
sampling noise, against $\lambda = 0.81$ for the same households' levels.
Our DHS-trained models transfer to these levels without LSMS training
($r^2 = 0.48$ ResNet, $0.55$ SANE-F), yet their differenced predictions
explain none of the change ($r^2 < 0.002$; no country above $0.02$).

In the Nigeria General Household Survey--Panel \citep{nbs2023ghspanel}, which
re-interviews households in $497$ enumeration areas across waves~1 (2010/11)
and~2 (2012/13), sampling noise is $39\%$ of area-level change variance (95\%
CI $34$--$47\%$) once the cross-wave covariance of re-interviewed households
is counted, and would be $66\%$ under fresh draws, as in DHS. Its
population and index differ from DHS, so this is a design contrast, not a
controlled comparison: re-interviewing households, not removing mismatch,
is what reduces sampling noise.

\subsection{Downstream Measurement Tools}
\label{sec:res-fusion}
\paragraph{Empirical Bayes fusion.}

Table~\ref{tab:fusion} evaluates the posterior maps
(Eq.~\ref{eq:posterior-mean}). On the $13{,}378$ matched pairs of
Sec.~\ref{sec:change}, fusion with the ResNet SANE prior achieves $9.9\%$
lower MSE against the independent round-two label than the raw label does,
rising to $12.2\%$ with SANE-F; the gain sits where theory places it
(ResNet: $15.0\%$ rural vs.\ $4.7\%$ urban).

An image-free Fay--Herriot control \citep{fay1979estimates} with the same
estimated survey variance recovers $+8.3\%$, so generic shrinkage accounts for
most of the gain. On identical pairs the SANE-F prior lowers MSE by a further
$3.9$ points of raw MSE (country-clustered 95\% CI $2.2$--$5.6$; positive in
all $3{,}000$ resamples), the ResNet prior by $1.6$ ($-0.2$ to $3.2$). This
isolates the imagery's contribution, not that of training-time anchoring.
With $s^2 = 1$ in the weights the gain on the same predictions falls
from $8.5\%$ to $3.7\%$, below Fay--Herriot, so it rests on the estimated $s^2$.

One secondary check is negative: using fused, not raw, labels to predict a district's
held-out half is $5.5\%$ \emph{worse}, as the prior's error is spatially
correlated within a district; across-time prediction is unharmed.

\begin{table}[t]
\centering
\footnotesize
\setlength{\tabcolsep}{5pt}
\caption{Empirical Bayes fusion: MSE of round-one estimators against an
independent round-two label, over $13{,}378$ matched pairs. ResNet SANE source: mean posterior weight $\bar\lambda = 0.841$
(satellite share $15.9\%$); on time-stable districts, change fusion $+9.8\%$ and
within-district holdout $-5.5\%$.}
\label{tab:fusion}
\begin{tabular}{@{}lcc@{}}
\toprule
Round-1 estimator & MSE ($\downarrow$) & vs.\ raw survey \\
\midrule
Raw survey label                          & 0.938 & -- \\
Satellite prior alone (ResNet SANE)       & 1.094 & $-16.6\%$ \\
Fay--Herriot shrinkage (no imagery)       & 0.860 & $+8.3\%$ \\
Fused, GLS source                         & 0.854 & $+9.0\%$ \\
Fused, ResNet SANE source                 & 0.845 & $+9.9\%$ \\
Fused, SANE-F source                      & \textbf{0.824} & $\mathbf{+12.2\%}$ \\
\bottomrule
\end{tabular}
\end{table}

\paragraph{From noise model to survey design.}
\label{sec:res-power}

Inverting the noise model (Eq.~\ref{eq:power}, $\alpha = 0.05$, 80\% power,
displacement included) says, before any model is consulted, when a change
claim is trustworthy. Detecting a $0.1$-SD change requires pooling roughly
$565$ clusters per round; $0.2$ SD requires $142$; $0.5$ SD requires $23$. A single cluster of $n = 22$
households cannot resolve a change below ${\approx}1.4$ SD from sampling
noise alone ($2.4$ with displacement), so it can never support a
policy-relevant change claim, whereas the median held-out district pair in
our data pools about $20$ clusters per round and detects $0.31$ SD ($0.53$
with displacement). Larger samples help
only in part: at $n = 100$ a $0.2$-SD change still needs about $105$
clusters with displacement, $11$ without.

\subsection{Discussion}
\label{sec:discussion}

The results constrain one another. The level task was never noise-limited,
so its plateau was a modeling plateau and a stronger representation moved
it. Cluster-level change is noise-limited in what it can \emph{validate},
but noise does not explain the near-zero result: achieved $r^2$ sits far
below the bound with or without displacement ($0.263$, $0.678$).

The remaining shortfall may reflect prediction error, information
unavailable in $30$\,m imagery and residual spatial mismatch: per round,
unexplained level variance (${\approx}1.3$) is about five times the
change-label variance left after sampling and mismatch (${\approx}0.26$).
Survey noise sets what can be measured, not why models miss the rest.

The district restriction applies to \emph{change}, not levels:
fine-grained targeting runs on levels, where the ceiling is high and fused
maps are the lowest-MSE estimator in our evaluation. For sub-district change
the options are limited: publish fused change maps with their wide intervals,
pool more survey rounds, increase household sample sizes
(Eq.~\ref{eq:power}), or refrain from the claim. At current DHS
sample sizes, sub-district change is a survey-design problem before a
modeling one.

\section{Conclusion}
\label{sec:conclusion}
 
Cluster labels carry sampling noise that differencing amplifies. SANE
estimates it from released labels and yields a reliability bound, a gap
decomposition and a survey--satellite posterior. Across DHS
pseudo-panels and true household panels, cluster-level change remains
unreliable, while time-stable districts make change measurable, and a
foundation-model predictor that advances the level state of the art does
not change this. In practice, we recommend consulting Eq.~\eqref{eq:power}
before claiming progress and reporting change at the district rather than the
cluster scale, with explicit intervals.

\paragraph{Limitations.}
$s^2$ comes from public labels, has a wide (propagated) bootstrap
interval and is wealth-dependent; displacement is bounded rather than
identified, so the sampling-only share is a lower bound. Panel evidence
covers five African LSMS countries, all satellite results use one benchmark
family, district change is predicted only modestly, and labels proxy
durable-asset wealth, not consumption poverty.

\paragraph{Data use and privacy.}
We use public cluster labels at DHS's displaced coordinates
\citep{burgert2013geographic} and LSMS microdata under its public-use terms,
and attempt no re-identification or recovery of true locations. Reporting
change at district scale with explicit intervals also limits how finely
wealth maps could be misused for exclusionary targeting.

\bibliography{aaai2027}

\onecolumn
\pagestyle{plain}
\let\addcontentsline\origaddcontentsline
\setcounter{tocdepth}{2}
\setcounter{table}{0}
\setcounter{figure}{0}
\setcounter{equation}{0}
\renewcommand{\thetable}{S\arabic{table}}
\renewcommand{\thefigure}{S\arabic{figure}}
\renewcommand{\theequation}{S\arabic{equation}}
\captionsetup{font=small, labelfont=bf, justification=raggedright,
  singlelinecheck=false, skip=5pt}
\captionsetup[sub]{font=small, labelfont=normalfont, justification=centering,
  skip=2pt}
\renewcommand{\topfraction}{0.85}
\renewcommand{\bottomfraction}{0.6}
\renewcommand{\textfraction}{0.12}
\renewcommand{\floatpagefraction}{0.7}
\setcounter{topnumber}{3}
\setcounter{bottomnumber}{2}
\setcounter{totalnumber}{5}
\setlength{\intextsep}{14pt plus 3pt minus 2pt}
\setlength{\textfloatsep}{14pt plus 3pt minus 2pt}
\setlength{\floatsep}{14pt plus 2pt minus 2pt}
\raggedbottom
\setlist[itemize]{leftmargin=1.4em, itemsep=3pt, topsep=4pt}
\renewcommand{\arraystretch}{1.2}
\setlength{\tabcolsep}{5pt}
\makeatletter
\setlength{\@fptop}{0pt}
\setlength{\@fpsep}{16pt plus 4pt}
\setlength{\@fpbot}{0pt plus 1fil}
\makeatother

\begin{center}
{\LARGE\bfseries Supplementary Material\par}
\vspace{8pt}
{\large How Much of the Satellite--Poverty Temporal Gap Is Survey Noise?\\
Measuring and Respecting the Label-Noise Ceiling\par}
\vspace{8pt}
{\small Code and data:
\url{https://github.com/shammo-biswas/survey-noise-ceiling}\par}
\end{center}

\FloatBarrier
\section*{Overview}
\label{app:overview}

This extended version reproduces the AAAI-27 paper (pages~1--9) and adds
the supplementary sections below, which the paper cites by letter (for
example, Sec.~B.1).
Sections~\ref{app:related}--\ref{app:validation} give the extended related
work, the deferred proofs, the $\hat s^2$ estimator, the SANE-F
specification and the noise-model validation;
Sections~\ref{app:level}--\ref{app:fusion} the full results behind
main-paper Tables~1--2 and Fig.~3; and
Sections~\ref{app:lsms}--\ref{app:repro} the household panels, a targeting
study, the extended limitations and reproducibility.
Section~\ref{app:final} reports the analyses added for the final version,
and Section~\ref{app:errata} lists every value corrected since the review
version.

References such as ``Eq.~(8)'', ``Table~1'' or ``Sec.~4.3'' point to the
paper; lettered sections and S-numbered tables, figures and equations
(``Table~S16'') are in this part.
Tables~\ref{tab:s-roadmap}--\ref{tab:s-constants} (next page) map each
pointer in the main text to its section here and collect the notation and
constants. Every number is read from a released artifact file, indexed in
Section~\ref{app:repro}.

\FloatBarrier
\section*{Contents}
\vspace{-2pt}
\begin{multicols}{2}
\footnotesize
\makeatletter
\@starttoc{toc}
\makeatother
\end{multicols}

\clearpage
\FloatBarrier
\section*{Roadmap, Notation and Constants}
\addcontentsline{toc}{section}{Roadmap, Notation and Constants}
\label{app:roadmap}

\begin{center}
\footnotesize
\setlength{\tabcolsep}{4pt}
\captionsetup{justification=centering,hypcap=false}
\captionof{table}{Roadmap: every pointer the paper makes into Sections A--P.}
\label{tab:s-roadmap}
\begin{tabular}[t]{@{}llc@{}}
\toprule
Main text & Pointer & Here \\
\midrule
Sec.~2 & related-work taxonomy & \ref{app:related} \\
Sec.~3.1 & DEFF sweep & \ref{app:deff} \\
Sec.~3.1 & no finite-population correction & \ref{app:fpc} \\
Sec.~3.2 & urban/rural shrinkage & \ref{app:estimator} \\
Sec.~3.2 & estimator identification & \ref{app:ident} \\
Sec.~3.2 & repeated pairs fail & \ref{app:pairslope} \\
Sec.~3.2 & tuning-constant sweeps & \ref{app:s2sens} \\
Sec.~3.3 & GLS likelihood & \ref{app:gls} \\
Sec.~3.4 & SANE-F protocol & \ref{app:sanef} \\
Sec.~3.5, Prop.~1 & proof & \ref{app:prop1} \\
Sec.~3.5, Eq.~(5) & identity & \ref{app:gapid} \\
Sec.~3.6, Prop.~2 & proof & \ref{app:prop2} \\
Sec.~3.7, Eq.~(8) & power-law derivation & \ref{app:power} \\
Sec.~3.7 & power under correlation & \ref{app:powerrho} \\
Sec.~3.7 & split of change variance & \ref{app:split} \\
Sec.~3.8 & corrected semivariogram & \ref{app:semivar} \\
Sec.~4 & change-interval coverage & \ref{app:change} \\
Sec.~4.1 & sensor era, wealth & \ref{app:s2het} \\
\bottomrule
\end{tabular}\hspace{1.5em}%
\begin{tabular}[t]{@{}llc@{}}
\toprule
Main text & Pointer & Here \\
\midrule
Sec.~4.1 & semi-synthetic recovery & \ref{app:synth} \\
Sec.~4.1 & $n$ within strata; Colombia, Egypt & \ref{app:nstrata} \\
Sec.~4.1 & aggregation curve & \ref{app:agg} \\
Table~1 & seeds; ablations & \ref{app:seeds}, \ref{app:ablations} \\
Table~1 & further baselines & \ref{app:ext} \\
Sec.~4.2 & per-subgroup tables & \ref{app:subg} \\
Sec.~4.2 & split conformal & \ref{app:conformal} \\
Sec.~4.2 & country-clustered CIs & \ref{app:clustered} \\
Sec.~4.3 & GLS components sum $1.18$ & \ref{app:glsoverflow} \\
Sec.~4.3 & temporal split & \ref{app:timesplit} \\
Fig.~3, Sec.~4.4 & cluster-scale change & \ref{app:change} \\
Sec.~4.4 & time-stable districts & \ref{app:gadm} \\
Sec.~4.4 & LSMS change task; Nigeria & \ref{app:lsms} \\
Table~2, Sec.~4.5 & fusion breakdown & \ref{app:fusion} \\
Sec.~4.5 & Fay--Herriot, paired & \ref{app:fh} \\
Sec.~4.5 & power at real scales & \ref{app:power} \\
-- & water index; targeting & \ref{app:water}, \ref{app:targeting} \\
\bottomrule
\end{tabular}
\end{center}

\vspace{6pt}
\noindent
\begin{minipage}{\linewidth}
\footnotesize
\captionsetup{hypcap=false}
\begin{minipage}[t]{0.53\linewidth}
\centering
\captionof{table}{Symbol glossary.}
\label{tab:s-notation}
\begin{tabular}{@{}l>{\raggedright\arraybackslash}p{5.6cm}@{}}
\toprule
Symbol & Meaning \\
\midrule
$\mu_c$ & true, unobservable mean asset index of cluster $c$ \\
$y_c$ & observed survey mean; the released label \\
$n_c$ & households surveyed in cluster $c$ (median $22$) \\
$s^2$ & within-cluster household variance of the index \\
$\sigma_a^2(c)$ & $\mathrm{DEFF}\cdot s^2_{g(c)}/n_c$; label noise, fixed by
survey design, never learned \\
$\sigma_e^2(x)$ & model variance; the only learned term \\
$\sigma^2_{\mathrm{tot}}$ & $\sigma_a^2 + \sigma_e^2$; the likelihood variance \\
$\tau_c^2$ & prior variance on $\mu_c$ given the image \\
$\sigma^2_{\mathrm{disp}}$ & GPS displacement noise (bounded, not identified) \\
$\omega^2$ & survey-round random-effect variance (GLS) \\
$\lambda$ & label reliability; the ceiling on $r^2$ (Prop.~1) \\
$\lambda_c$ & posterior weight on the survey label (Eq.~6) \\
$\rho_c$ & posterior weight for \emph{change} maps \\
$r^2_{\mathrm{corr}}$ & $r^2_{\mathrm{obs}}/\lambda$; ceiling-corrected accuracy \\
\bottomrule
\end{tabular}

\vspace{4pt}
\parbox{\linewidth}{\raggedright\footnotesize Bare $\lambda$ is the
reliability ceiling of Prop.~1; $\lambda_c$ is the per-cluster posterior
weight of Eq.~(6). They are unrelated quantities.}
\end{minipage}\hfill
\begin{minipage}[t]{0.44\linewidth}
\centering
\captionof{table}{Constants used throughout.}
\label{tab:s-constants}
\setlength{\tabcolsep}{4pt}
\begin{tabular}{@{}llc@{}}
\toprule
Quantity & Value & Sec. \\
\midrule
$\hat s^2$ (pooled) & $2.298$ \ $[1.15,\,3.74]$ & \ref{app:estimator} \\
\quad $t$ statistic & $5.09$ & \ref{app:estimator} \\
$\hat s^2_U$ (urban) & $0.89$ & \ref{app:estimator} \\
$\hat s^2_R$ (rural) & $5.56$ & \ref{app:estimator} \\
$\sigma_b^2$ & $0.641$ & \ref{app:s2het} \\
clusters & $82{,}786$ & \ref{app:estimator} \\
strata & $2{,}158$ & \ref{app:estimator} \\
$\lambda_{\mathrm{lvl}}$ & $0.966$ \ $[0.945,\,0.983]$ & \ref{app:band} \\
$\lambda_{\Delta}$, cluster & $0.678$ \ $[0.475,\,0.838]$ & \ref{app:band} \\
$\lambda_{\Delta}$, cluster, displ. & $0.263$ \ $[0.15,\,0.35]^{\ast}$ & \ref{app:gadm} \\
$\lambda_{\Delta}$, district, GADM & $0.909$ \ $[0.85,\,0.97]^{\ast}$ & \ref{app:gadm} \\
$\lambda_{\Delta}$, district, codes & $0.955$ \ $[0.926,\,0.977]$ & \ref{app:band} \\
$\lambda_{\mathrm{fold}}$ (level) & $0.9233$ & \ref{app:semivar} \\
sampling-noise share & $30.0\%$ \ $[14.8,\,50.0]$ & \ref{app:gapid} \\
folded share (envelope) & $71.9\%$ \ $[55.2,\,93.8]$ & \ref{app:gapid} \\
$\Var(\Delta y)$ & $0.947$ & \ref{app:power} \\
$\mathrm{SD}(\Delta y)$ & $0.936$ & \ref{app:power} \\
$\hat\omega^2$ (GLS) & $0.242$ & \ref{app:glsoverflow} \\
$k_{\min}(0.2\,\mathrm{SD})$ & $142$ clusters, $3{,}106$ hh & \ref{app:power} \\
\bottomrule
\end{tabular}

\vspace{4pt}
\parbox{\linewidth}{\raggedright\footnotesize Brackets: the
stratum-bootstrap $95\%$ band, propagated to every downstream quantity;
$^{\ast}$country-clustered bootstrap interval.}
\end{minipage}
\end{minipage}

\clearpage
\appendix

\FloatBarrier
\section{Extended Related Work}
\label{app:related}
The main text compresses this literature to a paragraph. The four axes
below are what that compression preserves; all works named here appear in
the main paper's reference list.

\paragraph{Axis 1: what the representation is pretrained on.}
Four families appear in our ladder: hand-designed random features
(MOSAIKS; Rolf et al.\ 2021); ImageNet-scale natural imagery (ViT-B/IN1k,
ResNet-18); satellite-specific masked autoencoding at or near benchmark
resolution (SatMAE, Cong et al.\ 2022; Prithvi-EO-2.0, Szwarcman et al.\
2025); and web-scale self-supervision distilled to satellite imagery
(DINOv3-SAT; Sim\'eoni et al.\ 2025). The ordering by level $r^2$ does not follow modality match: natively
multispectral $30$\,m Prithvi-EO-2.0 ($0.699$) trails an RGB-only
DINOv3-SAT probe ($0.714$), so pretraining scale dominates
sensor-modality match.

\paragraph{Axis 2: what the label is assumed to be.}
Most poverty-mapping work treats the cluster label as ground truth. The
small-area estimation tradition (Fay and Herriot 1979; Elbers, Lanjouw,
and Lanjouw 2003; Rao and Molina 2015) instead treats it as a noisy direct
estimate with a design variance, but does not connect that variance to a
learned model's attainable accuracy. We sit in the second camp and supply
the missing connection: the design variance becomes a per-sample constant
in the training objective, and from there a bound, a decomposition, a
posterior, and a power law.

\paragraph{Axis 3: level versus change.}
Nearly all reported results are cross-sectional. Work that does map change
either aggregates to coarse administrative units without stating a noise
floor, or reports cluster-level change without comparing it to what the
label noise permits (Kondmann and Zhu 2020). This holds across the
standardized benchmarks the field evaluates on (SustainBench, Yeh et al.\
2021; WILDS, Koh et al.\ 2021; KidSat, Sharma et al.\ 2024), none of which
publishes a label-noise floor alongside its leaderboard. The two-scale
evaluation of Sec.~\ref{app:change} is the contribution here: the same
predictions are evaluated at both scales against scale-specific ceilings.

\paragraph{Axis 4: uncertainty.}
Deep ensembles (Lakshminarayanan, Pritzel, and Blundell 2017), MC dropout,
and learned heteroscedastic heads (Kendall and Gal 2017) all produce a
$\sigma$; none decomposes it into a survey-design component and a model
component, which is precisely what the ceiling, the power analysis, and
the fusion require. Split conformal (Angelopoulos and Bates 2023) supplies
coverage guarantees but no decomposition either, as
Sec.~\ref{app:conformal} shows empirically.

\paragraph{Concurrent work.}
The temporal wealth foundation model of Zheng et al.\ (2026), concurrent
and without public weights, reports Africa-wide level
$r^2 \approx 0.68$ and notes temporal degradation. It proposes a
representation, whereas we propose an evaluation theory for the change
maps such representations produce; the power law of
Sec.~\ref{app:power} applies to it unchanged.

\FloatBarrier
\section{Derivations and Proofs}
\label{app:derivations}
This section proves the four results the main paper states without proof.
Throughout, $y = \mu + e$ with $\E[e \mid \mu, x] = 0$,
$\Var(e \mid c) = \sigma_a^2(c)$, and $e$ independent of $\mu$ and of
every function of $x$ (Assumption~1(iii) of the main paper). Only
Secs.~\ref{app:prop2} and~\ref{app:gls} use normality; the ceiling, the
decomposition, the power law, and the aggregation curve are
distribution-free.

\subsection{Proposition 1: The Reliability Ceiling}
\label{app:prop1}
\begin{propstar}
Let $\lambda = \big(\Var(y) - \E[\sigma_a^2]\big)/\Var(y)$. Then every
predictor $f(x)$ satisfies
$r^2(f(x), y) = \mathrm{corr}^2(f(x), y) \le \lambda$.
\end{propstar}

\begin{proof}
Since $\Cov(\mu, e) = 0$, the law of total variance gives
$\Var(y) = \Var(\mu) + \E[\sigma_a^2]$, hence
$\Var(\mu) = \lambda\,\Var(y)$. Because $e$ is independent of any function
of $x$ we have $\Cov(f(x), e) = 0$ and therefore
$\Cov(f(x), y) = \Cov(f(x), \mu)$. Cauchy--Schwarz gives
$\Cov(f(x), \mu)^2 \le \Var(f(x))\,\Var(\mu)$, so
\begin{equation}
\mathrm{corr}^2(f(x), y)
 = \frac{\Cov(f,\mu)^2}{\Var(f)\,\Var(y)}
 \le \frac{\Var(\mu)}{\Var(y)} = \lambda. \qedhere
\end{equation}
\end{proof}

Only second moments enter, so the bound is distribution-free given the
second-moment conditions of Assumption~1. Equality requires $f(x)$ affine
in $\mu$, so $\lambda$ is an upper bound that is not in general
attainable, and is itself estimated rather than known. The argument
applies verbatim to a change label with
$\sigma_a^2(\Delta y) = s^2_1/n_1 + s^2_2/n_2$ and to any aggregation
scale, which makes $\lambda(k)$ of Sec.~\ref{app:agg} well defined.

\subsection{Identification of the Within-Stratum Estimator}
\label{app:ident}
This subsection derives why the within-stratum slope identifies $s^2$,
including the finite-stratum terms, and quantifies the resulting bias.
Let stratum $S$ contain $K$ clusters. Write $y_c = m_S + b_c + e_c$, with
$b_c$ the genuine between-cluster deviation, $\Var(b_c) = \sigma_b^2$, and
$e_c$ the survey sampling error, $\Var(e_c) = s^2 u_c$ with $u_c = 1/n_c$.
The $b$ and $e$ are mutually independent and independent across clusters,
and all clusters share one survey round, so no real temporal change
enters. Put $w_c = b_c + e_c$ and $v_c = \Var(w_c) = \sigma_b^2 + s^2u_c$.

\paragraph{Squared residual about the estimated stratum mean.}
With $\bar y_S = m_S + \bar w$ and $d_c = y_c - \bar y_S = w_c - \bar w$,
\begin{equation}
\begin{aligned}
\E[d_c^2] &= v_c - \frac{2v_c}{K} + \frac{\bar v}{K}\\
 &= \sigma_b^2\Big(1 - \frac1K\Big)
 + s^2\Big[u_c\Big(1-\frac2K\Big) + \frac{\bar u}{K}\Big].
\end{aligned}
\end{equation}
Because $\bar y_S$ is estimated from the same observations, both
finite-stratum terms appear: $\sigma_b^2$ is attenuated by $(1 - 1/K)$,
and the sampling term depends on the other cluster sizes in the stratum
through $\bar u$.

\paragraph{The within transform removes both exactly.}
Averaging over the stratum gives $(1-1/K)(\sigma_b^2 + s^2\bar u)$, so
subtracting it,
\begin{equation}
\E[\tilde d_c^{\,2}] = s^2\Big(1 - \frac{2}{K}\Big)\tilde u_c,
\qquad
\tilde x = x - \overline{x}_S .
\label{eq:within}
\end{equation}
This is the formal justification for demeaning \emph{both} $d^2$ and $1/n$
rather than regressing $d^2$ on $1/n$ directly: $\sigma_b^2$ cancels
exactly, with no residual dependence, and the dependence on the other
cluster sizes collapses into a single scalar factor. A raw regression
would retain $\sigma_b^2(1-1/K)$ in the intercept and $\bar u/K$ in the
slope.

\paragraph{Bias of the pooled estimator.}
With $\hat s^2 = \sum_c \tilde u_c \tilde d_c^{\,2} / \sum_c \tilde u_c^2$
and $W_S = \sum_{c \in S} \tilde u_c^2$,
\begin{equation}
\E[\hat s^2] \;\approx\; s^2 \cdot
 \frac{\sum_S (1 - 2/K_S)\,W_S}{\sum_S W_S} .
\end{equation}
The estimator is consistent as stratum sizes grow, with a downward
finite-stratum bias of order $2/K$. On the retained strata ($K \ge 8$;
median $K = 20$, mean $38.4$) the attenuation factor is $0.956$, a
predicted bias of $-4.4\%$, and the semi-synthetic recovery of
Sec.~\ref{app:synth} measures $-3.2\%$ to $-10.9\%$ across six settings,
so theory and simulation agree in sign and magnitude. Applying the
correction gives $\hat s^2 = 2.405$ against the reported $2.298$, well
inside the bootstrap interval $[1.15, 3.74]$ across which every ceiling
and share is reported. We report the uncorrected estimate because its
direction is conservative: understating $s^2$ understates the label noise
and so understates the irreducible share of the gap.

\paragraph{Conditions.}
Eq.~\eqref{eq:within} requires only (i) independent sampling errors across
clusters with variance proportional to $1/n_c$, (ii) $b$ independent of
$e$, and (iii) one survey round per stratum; no distributional assumption
is used. Unbalanced $n_c$ is the favorable case, since it is variation in
$n_c$ within a stratum that identifies $s^2$. Strata with no such
variation contribute $\tilde u_c = 0$ and drop out automatically, which is
why the estimator is not identified on the LSMS panel of
Sec.~\ref{app:lsms}, where the survey takes a fixed $10$ households per
enumeration area.

\subsection{The Gap-Decomposition Identity, Eq.~(5)}
\label{app:gapid}
With $a := r^2_{\mathrm{corr,lvl}}$ and $b := r^2_{\mathrm{corr},\Delta}$,
where $r^2_{\mathrm{corr}} = r^2_{\mathrm{obs}}/\lambda$, we have
$r^2_{\mathrm{lvl}} = a\lambda_{\mathrm{lvl}}$ and
$r^2_{\Delta} = b\lambda_{\Delta}$. Adding and subtracting
$a\lambda_{\Delta}$,
\begin{equation}
r^2_{\mathrm{lvl}} - r^2_{\Delta}
 = \underbrace{a\big(\lambda_{\mathrm{lvl}} - \lambda_{\Delta}\big)}
   _{\text{irreducible survey noise}}
 + \underbrace{\big(a - b\big)\lambda_{\Delta}}
   _{\text{model-addressable}} .
\end{equation}
The identity is purely algebraic; all modeling content sits in $\lambda$.
The first term is what is lost from the reliability drop alone, holding
corrected accuracy fixed; the second is the drop in corrected accuracy.
The split depends on this ordering: evaluating the first term at $b$
rather than $a$ would attribute far less of the gap to noise.
At the canonical values $a = 0.710$, $b = 0.006$,
$\lambda_{\mathrm{lvl}} = 0.966$, $\lambda_{\Delta} = 0.678$:
irreducible $= 0.710 \times 0.288 = 0.2051$, addressable
$= 0.704 \times 0.678 = 0.4778$, summing to $0.6829 = 0.6865 - 0.0036$ as
required, for a sampling-noise share of $0.2051/0.6829 = 30.0\%$.
Because the remainder is the
\emph{corrected}-accuracy drop, the ``model-addressable'' share is itself
an upper bound on what better modeling can recover.

The estimated share was stable across the models we evaluated
($30.0\%$ for both the ResNet SANE flagship and SANE-F), as expected since
$\lambda$ depends only on the labels and the survey design. Across the $s^2$ bootstrap band the share ranges
$14.8$--$50.0\%$ (Table~\ref{tab:s-band}), and folding in the displacement
bound of Sec.~\ref{app:semivar} raises it to as much as $71.9\%$
($55.2$--$93.8\%$ across the band). We report $30.0\%$ as the sampling-only
share, a lower bound, and the folded figure only as an upper envelope, since
the semivariogram also absorbs genuine fine-scale variation.

\subsection{Proposition 2: Domination of the Fused Estimator}
\label{app:prop2}
\begin{propstar}
Under Assumption~1, with
$\lambda_c = \tau^2_c/(\tau^2_c + \sigma_a^2(c))$, the posterior mean
$\hat\mu_c = \lambda_c y_c + (1-\lambda_c) m_\theta(x_c)$ satisfies
$\E[(\hat\mu_c - \mu_c)^2] = \tau^2_c \sigma_a^2(c)/(\tau^2_c +
\sigma_a^2(c)) \le \min(\sigma_a^2(c), \tau^2_c)$.
\end{propstar}

\begin{proof}
Assumption~1 gives the conjugate normal pair
$\mu_c \mid x \sim \mathcal{N}(m_\theta, \tau^2_c)$ and
$y_c \mid \mu_c \sim \mathcal{N}(\mu_c, \sigma_a^2)$. The standard
Gaussian update yields posterior mean
$\lambda_c y_c + (1-\lambda_c)m_\theta$ and posterior variance
$\tau^2_c\sigma_a^2/(\tau^2_c + \sigma_a^2)$, which is the MSE of the
posterior mean against $\mu_c$. As a harmonic combination,
$\tau^2_c\sigma_a^2/(\tau^2_c+\sigma_a^2) = (1/\tau^2_c +
1/\sigma_a^2)^{-1} \le \min(\sigma_a^2, \tau^2_c)$, since dropping either
reciprocal from the denominator can only increase the expression. The two
inputs are exactly the raw survey label (MSE $\sigma_a^2$ against $\mu_c$)
and the satellite prior alone (MSE $\tau^2_c$).
\end{proof}

The guarantee is conditional on the model: it needs $\sigma_a^2$ correct,
the prior conditionally unbiased, and $\tau^2_c$ calibrated. Pooling
within a district the prior's error is spatially correlated and
conditional unbiasedness fails (Sec.~\ref{app:fusion}), which is why the
primary fusion validation in the main paper is the independent-revisit
design, where the round-two label is independent of everything computed
from round one. The same algebra with
$\tau^2_\Delta = \tau^2_1 + \tau^2_2$ and
$\sigma^2_\Delta = \sigma_a^2(1) + \sigma_a^2(2)$ gives the change-map
shrinkage weight $\rho_c = \tau^2_\Delta/(\tau^2_\Delta + \sigma^2_\Delta)$.

\subsection{Marginal Likelihood of the Survey-Effect (GLS) Variant}
\label{app:gls}
Under the survey-effect extension of Assumption~1, all clusters $i = 1,
\dots, m_s$ observed in the same survey round $s$ share a round-level
effect $u_s \sim \mathcal{N}(0, \omega^2)$, so the residual vector $r_s =
(y_i - f(x_i))_{i \le m_s}$ has covariance
\begin{equation}
\Sigma_s \;=\; D_s + \omega^2 \mathbf{1}\mathbf{1}^\top,
\qquad
D_s \;=\; \mathrm{diag}\!\big(\sigma^2_{\mathrm{tot}}(c_i)\big),
\end{equation}
with $\sigma^2_{\mathrm{tot}}(c) = \sigma_e^2(x_c) + s^2/n_c$ as in the
main text. Sherman--Morrison--Woodbury gives the exact inverse and
log-determinant without forming $\Sigma_s$:
\begin{align}
\Sigma_s^{-1} &= D_s^{-1}
 - \frac{\omega^2}{1 + \omega^2 \kappa_s}\, D_s^{-1}\mathbf{1}\mathbf{1}^\top D_s^{-1}, \\
\log\det\Sigma_s &= \textstyle\sum_i \log d_i \;+\; \log\!\big(1 + \omega^2 \kappa_s\big),
\end{align}
where $d_i$ are the diagonal entries of $D_s$ and
$\kappa_s = \sum_i 1/d_i$. The per-survey negative log-likelihood used as
the training loss is therefore
\begin{equation}
\begin{aligned}
\mathcal{L}_s = \tfrac12\Big[\,
 & r_s^\top D_s^{-1} r_s
 - \frac{\omega^2 \big(\sum_i r_i/d_i\big)^2}{1 + \omega^2 \kappa_s} \\
 & + \textstyle\sum_i \log d_i + \log(1 + \omega^2 \kappa_s)
 + m_s \log 2\pi \Big],
\end{aligned}
\end{equation}
which costs $O(m_s)$ per survey and reduces to the independent SANE loss
(main paper, Sec.~3.3) as $\omega^2 \to 0$. Trained jointly with a softplus
parameterization, the fitted value is $\hat\omega^2 = 0.242$, i.e.\
$2\hat\omega^2 = 0.484 \approx 51.1\%$ of $\Var(\Delta y) = 0.947$; batching uses a
\texttt{SurveyBatchSampler} that guarantees whole survey groups per batch.
Sec.~\ref{app:glsoverflow} explains why this component is reported
separately from the main decomposition.

\subsection{Derivation of the Power Law, Eq.~(8)}
\label{app:power}
Let a reporting unit aggregate $k$ clusters of average sample size
$\bar n$ per survey round. The sampling variance of the aggregated mean in
one round is $\mathrm{DEFF}\, s^2 / (k \bar n)$, and GPS displacement adds
at most $\sigma^2_{\mathrm{disp}} / k$; a change estimate differences two
independent rounds, doubling both terms:
\begin{equation}
\Var(\widehat{\Delta}) \;=\; \frac{2}{k}\Big(\frac{\mathrm{DEFF}\, s^2}{\bar n}
 + \sigma^2_{\mathrm{disp}}\Big).
\end{equation}
A two-sided level-$\alpha$ test detects a true change $\Delta$ with power
$1-\beta$ iff
$|\Delta| \ge (z_{1-\alpha/2} + z_{1-\beta})\sqrt{\Var(\widehat{\Delta})}$,
which solved for $k$ gives Eq.~(8) of the main paper:
\begin{equation}
k_{\min} \;=\; \Big(\frac{z_{1-\alpha/2} + z_{1-\beta}}{\Delta}\Big)^{\!2}
 \cdot 2\Big(\frac{\mathrm{DEFF}\, s^2}{\bar n} + \sigma^2_{\mathrm{disp}}\Big).
\end{equation}
Table~\ref{tab:s-power} evaluates this at $\alpha = 0.05$, power $0.8$
($z_{1-\alpha/2} + z_{1-\beta} = 2.802$), $\bar n = 22$,
$\hat s^2 = 2.298$ and the displacement bound of Sec.~\ref{app:semivar},
with SD units referenced to $\mathrm{SD}(\Delta y) = 0.936$.

\begin{table}[htbp]
\centering
\small
\begin{threeparttable}
\caption{Minimum pooled clusters and households to detect a true change.}
\label{tab:s-power}
\begin{tabular*}{0.62\linewidth}{@{\extracolsep{\fill}}cccc@{}}
\toprule
$\Delta$ (SD) & $\Delta$ (index) & $k_{\min}$ (clusters) & $N_{\min}$ (hh) \\
\midrule
0.1 & 0.094 & 565 & 12{,}424 \\
0.2 & 0.187 & 142 & 3{,}106 \\
0.3 & 0.281 & 63 & 1{,}381 \\
0.5 & 0.468 & 23 & 497 \\
1.0 & 0.936 & 6 & 125 \\
\bottomrule
\end{tabular*}
\begin{tnotes}
\item[] Two-sided test at $\alpha = 0.05$ with $80\%$ power, displacement included; hh: households.
\item[] \src\file{numbers/power_analysis.csv}
\end{tnotes}
\end{threeparttable}
\end{table}

\begin{table}[htbp]
\centering
\small
\begin{threeparttable}
\caption{Smallest detectable change at real reporting scales.}
\label{tab:s-vignette}
\begin{tabular*}{0.70\linewidth}{@{\extracolsep{\fill}}lccc@{}}
\toprule
Reporting unit & clusters & \multicolumn{2}{c}{min.\ $\Delta$ (SD)} \\
\cmidrule(l){3-4}
 & pooled & sampling & $+$ displ. \\
\midrule
One DHS cluster & 1 & 1.369 & 2.376 \\
District pair, GADM (median)$^{\dagger}$ & 20 & 0.306 & 0.531 \\
District-year, GADM (median) & 33 & 0.238 & 0.414 \\
District-year, survey codes & 44 & 0.206 & 0.358 \\
Country round (median) & 395.5 & 0.069 & 0.119 \\
\bottomrule
\end{tabular*}
\begin{tnotes}
\item[] From sampling alone and with displacement. GADM rows: time-stable GADM~4.1 units (Sec.~\ref{app:gadm}).
\item[] $^{\dagger}$The $414$ held-out change pairs; clusters per round, as the harmonic mean of the pair's two rounds. This is the worked example of main-paper Sec.~4.5.
\item[] \src\file{numbers/vignette_numbers.json}, \file{district_year_sizes.json}, \file{cr13_district_fusion_gadm.json}
\end{tnotes}
\end{threeparttable}
\end{table}

The district row that matters for change claims is the district pair
($^{\dagger}$), the figure the main paper quotes: the district-change result
of Sec.~\ref{app:gadm} rests on $414$ held-out pairs of time-stable
GADM~4.1 district-years, and a change differences two district-years, so its
sampling noise scales with $1/k_1 + 1/k_2$. Each pair's detectable change
therefore uses both rounds' cluster counts, through their harmonic mean;
the median pair pools about $20$ clusters per round (median district-year in
these pairs, $21$) and detects $0.31$\,SD from sampling alone, $0.53$ with
displacement. The
two district-year rows use the review version's definition, all
test-country district-years with at least five clusters, many of which
never enter a change comparison: on GADM units the median pools $33$
clusters (interquartile range $24$--$56$), and on the surveys' own region
codes it pooled $44$, among the $193$ of $195$ district-years with at least
five surveyed clusters. The mean country round
pools $712.6$. The single-cluster row has the most direct practical implication: at
$n = 22$ households the smallest detectable change is roughly $1.4$\,SD,
so cluster-level change claims fall below the resolution the survey design
supports, independently of the model that produced them.

\subsection{Power under Correlated Errors}
\label{app:powerrho}
Eq.~(8) assumes pooled errors are independent. Extending it to errors that
share an intra-class correlation $\rho$ within the pooled unit gives
$\Var(\bar e) = (\sigma^2/k)[1 + (k-1)\rho]$ and
\begin{equation}
k_{\min}(\Delta, \rho) = \frac{z^2 U (1-\rho)}{\Delta^2 - z^2 U \rho},
\qquad
U = \frac{2\,\mathrm{DEFF}\,s^2}{\bar n} + 2\sigma^2_{\mathrm{disp}},
\end{equation}
finite only when $\Delta^2 > z^2 U\rho$. Correlated errors therefore
impose a detection floor $\Delta_{\mathrm{floor}} = z\sqrt{U\rho}\,/\,
\mathrm{SD}(\Delta y)$ that aggregation cannot cross
(Table~\ref{tab:s-rho}).

\begin{table}[htbp]
\centering
\small
\begin{threeparttable}
\caption{Clusters required under correlated errors, and the detection floor they imply.}
\label{tab:s-rho}
\begin{tabular*}{0.62\linewidth}{@{\extracolsep{\fill}}cccc@{}}
\toprule
$\rho$ & $k$ for $0.2$\,SD & $k$ for $0.5$\,SD & floor (SD) \\
\midrule
\textbf{0} & \textbf{142} & \textbf{23} & \textbf{0} \\
0.005 & 478 & 26 & 0.168 \\
0.01 & -- & 29 & 0.238 \\
0.02 & -- & 41 & 0.336 \\
0.05 & -- & -- & 0.531 \\
\bottomrule
\end{tabular*}
\begin{tnotes}
\item[] $U = 0.630$, $\mathrm{SD}(\Delta y) = 0.936$, $z = 2.802$; --: no finite $k$. Bold: the identified case, $\rho = 0$.
\item[] \src\file{numbers/reviewer_stats.json}
\end{tnotes}
\end{threeparttable}
\end{table}

The components we identify contribute $\rho = 0$, since sampling error is
independent across clusters by construction and displacement is drawn
independently per cluster, so the $142$-cluster figure of
Sec.~\ref{app:power} is the identified case. The extension supplies the
sensitivity: a correlated survey-round artifact surviving aggregation
raises the requirement steeply, which strengthens the recommendation to
report change at district scale with explicit intervals. For reference,
the intra-class correlation of cluster-change residuals within
district-year is $0.117$ ($490$ district-years, mean $26.5$ clusters); as
with $2\hat\omega^2$ in Sec.~\ref{app:glsoverflow}, this bounds the
measurement-error correlation from above, since the residual also carries
genuine district-correlated change.

\subsection{Sampling-Corrected Semivariogram Displacement Bound}
\label{app:semivar}
For clusters $i,j$ at true distance $h$, the raw semivariogram of labels
$\gamma(h) = \tfrac12 \E[(y_i - y_j)^2 \mid h]$ decomposes under
Assumption~1 as
\begin{equation}
\gamma(h) \;=\; \gamma_{\mathrm{sp}}(h) \;+\;
 \tfrac12\big(\E[\sigma_a^2(i)] + \E[\sigma_a^2(j)]\big),
\end{equation}
so subtracting the per-lag average sampling term (computed from
$\hat s^2/n_c$ of the pairs in the lag bin) isolates the spatial component
$\gamma_{\mathrm{sp}}(h)$ of the \emph{latent} wealth field plus
displacement. Bins are $1$\,km wide out to $12$\,km, computed within
country $\times$ year cells (which removes real between-place and
temporal structure at large scale); cells with fewer than $30$ clusters
are skipped. Because DHS displacement moves a cluster by at most $h^\ast$
($2$\,km urban, $5$\,km rural), the wealth discrepancy it can induce is at
most that of two locations $h^\ast$ apart:
$\sigma^2_{\mathrm{disp}} \le \gamma_{\mathrm{sp}}(h^\ast)$.

\begin{figure}[htbp]
\centering\begin{minipage}{0.929\linewidth}
\centering
\includegraphics[width=0.95\linewidth]{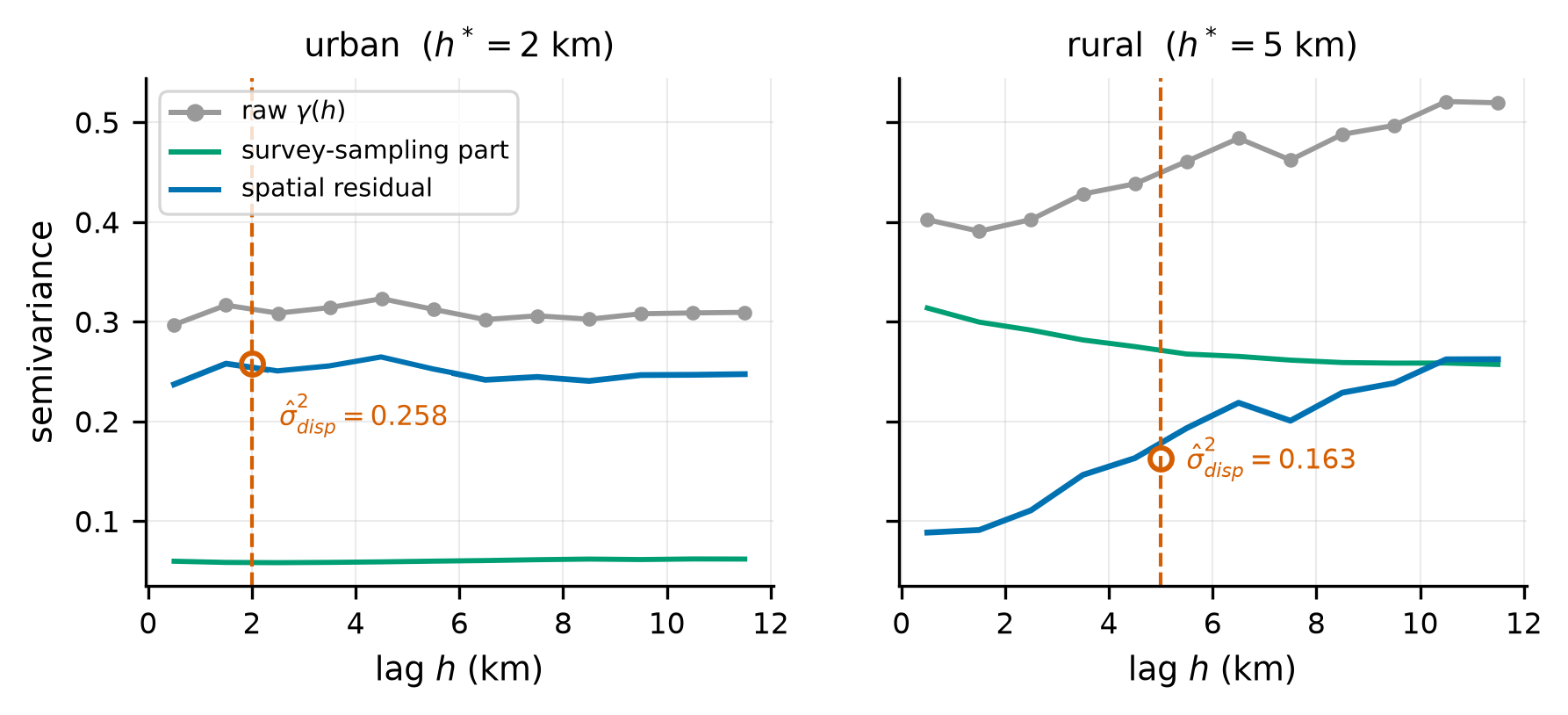}
\caption{Sampling-corrected semivariograms, urban (left) and rural (right).
Each panel shows the raw semivariance, the subtracted sampling term
$\tfrac12 \hat s^2(1/n_i + 1/n_j)$, and the residual spatial component;
the dashed line marks the displacement radius where
$\sigma^2_{\mathrm{disp}}$ is read off. The residual also absorbs genuine
fine-scale wealth variation, so the read-off is a bound.}
\label{fig:s-semivar}
\end{minipage}
\end{figure}

This is a bound, not an estimate, because $\gamma_{\mathrm{sp}}(h^\ast)$
also contains genuine fine-scale wealth variation, which is why the main
paper treats $30.0\%$ as a lower bound and $71.9\%$ only as an upper
envelope. Pooled over the test split the bound roughly doubles the
label-noise budget, $0.156$ to $0.356$, moving the level ceiling from
$0.9663$ to $0.9233$.
Tables~\ref{tab:s-semivar} and~\ref{tab:s-jitter} give the first six lag
bins and the evaluated bounds; Fig.~\ref{fig:s-semivar} plots the full
curves.

\begin{table}[htbp]
\centering
\small
\begin{threeparttable}
\caption{Sampling-corrected semivariograms, first six lag bins.}
\label{tab:s-semivar}
\begin{tabular*}{0.75\linewidth}{@{\extracolsep{\fill}}c ccc ccc@{}}
\toprule
 & \multicolumn{3}{c}{Urban} & \multicolumn{3}{c}{Rural} \\
\cmidrule(lr){2-4}\cmidrule(l){5-7}
Lag (km) & $\gamma$ & sampling & $\gamma_{\mathrm{sp}}$ & $\gamma$ & sampling & $\gamma_{\mathrm{sp}}$ \\
\midrule
0.5 & 0.297 & 0.060 & 0.237 & 0.402 & 0.314 & 0.089 \\
1.5 & 0.316 & 0.059 & 0.258 & 0.391 & 0.300 & 0.091 \\
2.5 & 0.308 & 0.058 & 0.250 & 0.402 & 0.291 & 0.111 \\
3.5 & 0.314 & 0.059 & 0.255 & 0.428 & 0.282 & 0.146 \\
4.5 & 0.323 & 0.059 & 0.264 & 0.438 & 0.275 & 0.163 \\
5.5 & 0.312 & 0.060 & 0.252 & 0.461 & 0.268 & 0.193 \\
\bottomrule
\end{tabular*}
\begin{tnotes}
\item[] Raw semivariance $\gamma$, per-lag sampling term, and spatial remainder $\gamma_{\mathrm{sp}}$; lags are bin centers.
\item[] \src\file{numbers/semivariogram_U.csv}, \file{semivariogram_R.csv}
\end{tnotes}
\end{threeparttable}
\end{table}

\begin{table}[htbp]
\centering
\small
\begin{threeparttable}
\caption{Displacement bounds at the maximum displacement radius.}
\label{tab:s-jitter}
\begin{tabular*}{0.62\linewidth}{@{\extracolsep{\fill}}lcccc@{}}
\toprule
Stratum & $h^\ast$ (km) & $\sigma^2_{\mathrm{disp}}$ & sampling $\sigma_a^2$ & ratio \\
\midrule
urban & 2.0 & 0.258 & 0.045 & 5.67 \\
rural & 5.0 & 0.163 & 0.245 & 0.66 \\
\bottomrule
\end{tabular*}
\begin{tnotes}
\item[] Urban displacement noise exceeds urban sampling noise almost sixfold, which is why the folded share is so much larger than the sampling-only one.
\item[] \src\file{numbers/robust_jitter.csv}
\end{tnotes}
\end{threeparttable}
\end{table}

\FloatBarrier
\section{Estimating \texorpdfstring{$s^2$}{s2} from Public Labels}
\label{app:s2}
This section documents the one estimation step that makes the method
usable without restricted DHS microdata.

\subsection{Estimator Details}
\label{app:estimator}
A stratum is a (country $\times$ urban/rural $\times$ survey year $\times$
admin-1) cell; all its clusters come from a single survey round, so no
real temporal change can enter a within-stratum contrast. Strata with
fewer than $8$ clusters are dropped. The within (fixed-effects) transform
demeans both $d^2_c = (y_c - \bar y_S)^2$ and $u_c = 1/n_c$ within
stratum, removing the stratum intercept $\sigma_b^2$; the pooled slope
across all retained clusters is $\hat s^2$ (main paper, Eq.~3). Standard
errors use residual degrees of freedom $n_{\mathrm{clusters}} -
n_{\mathrm{strata}}$.

Group estimates are fit separately for urban and rural, urbanicity being
the dominant axis of heterogeneity, with tens of thousands of clusters per
group; a country $\times$ urban breakdown was far too noisy to use. Each
raw group slope is clipped to $[0.25\,\hat s^2_{\mathrm{global}},\,
4\,\hat s^2_{\mathrm{global}}]$ and shrunk toward the global value with
pseudo-count $k = 30$, i.e.\ $\hat s^2_g = (m\cdot\mathrm{raw} +
k\,\hat s^2_{\mathrm{global}})/(m + k)$ with $m$ the group size; this
yields $\hat s^2_U = 0.89$ and $\hat s^2_R = 5.56$. The fit uses
$82{,}786$ clusters in $2{,}158$ retained strata, and the bootstrap
resamples whole strata, the exchangeable unit of the within estimator.
These are all labeled clusters, test countries included; $\hat s^2$ uses
only labels and cluster sizes, never images or predictions, and training
uses this one pooled value for every cluster. Fitted on training and
validation countries alone ($72{,}564$ clusters in retained strata), it is
$2.78$ ($t = 5.17$), giving level $\lambda = 0.959$, cluster-change
$\lambda_\Delta = 0.610$ and a noise share of the gap of $36.6\%$ instead
of $30.0\%$. Including the test countries therefore makes the reported
share smaller, not larger, and $2.78$ is below the largest admissible
value, $2.95$ (Sec.~\ref{app:nstrata}). Source:
\file{numbers/cr15_fig3_numbers.json}.

Because the estimator fits empirical dispersion against $1/n$, departures
from simple random sampling fold into $\hat s^2$ automatically, leaving
only the assumption that label noise scales as $1/n$ on average.
Sec.~\ref{app:nstrata} shows that the within-stratum variation in $n$ is
essentially unrelated to wealth, Sec.~\ref{app:lsms} that the same
estimator is identified on a true household panel, and
Sec.~\ref{app:deff} reports sensitivity to the design effect.

\begin{figure}[htbp]
\centering\begin{minipage}{0.929\linewidth}
\centering
\begin{subfigure}[t]{0.48\linewidth}
\centering
\includegraphics[width=\linewidth]{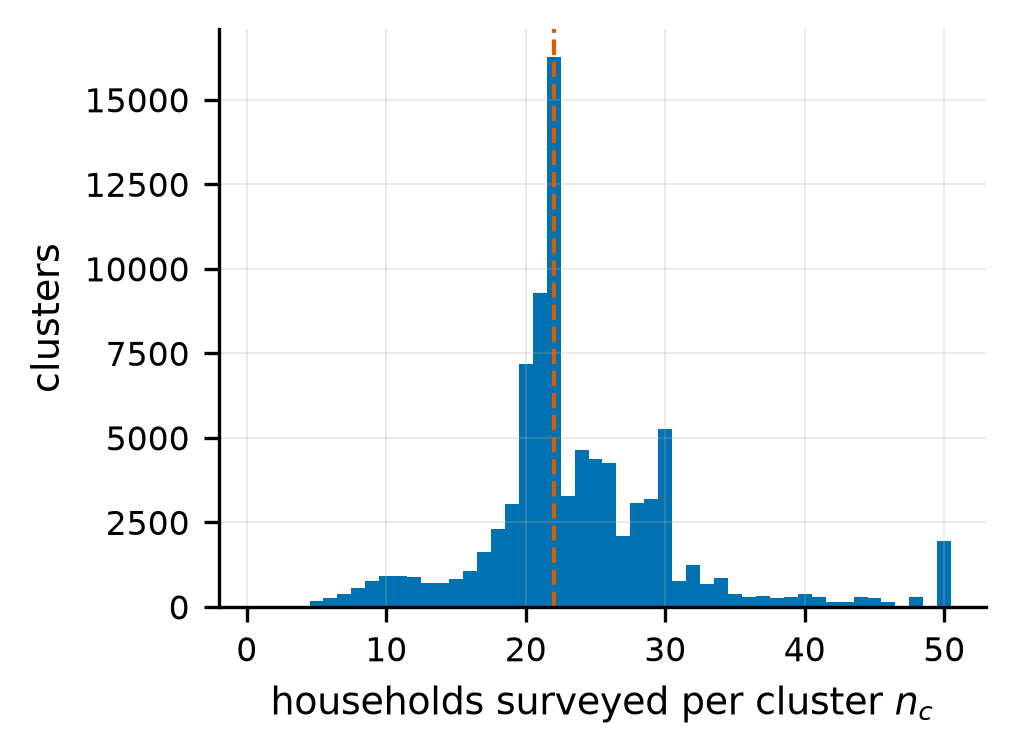}
\caption{}
\label{fig:s-nprob-a}
\end{subfigure}\hfill
\begin{subfigure}[t]{0.48\linewidth}
\centering
\includegraphics[width=\linewidth]{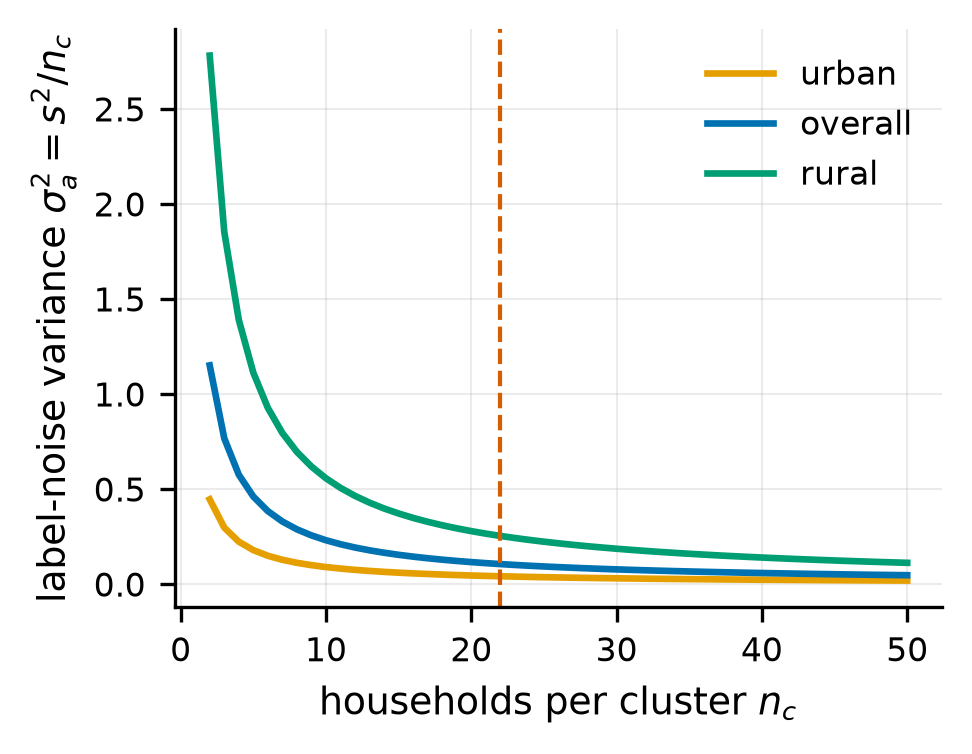}
\caption{}
\label{fig:s-nprob-b}
\end{subfigure}

\vspace{6pt}
\begin{subfigure}[t]{0.3\linewidth}
\centering
\includegraphics[width=\linewidth]{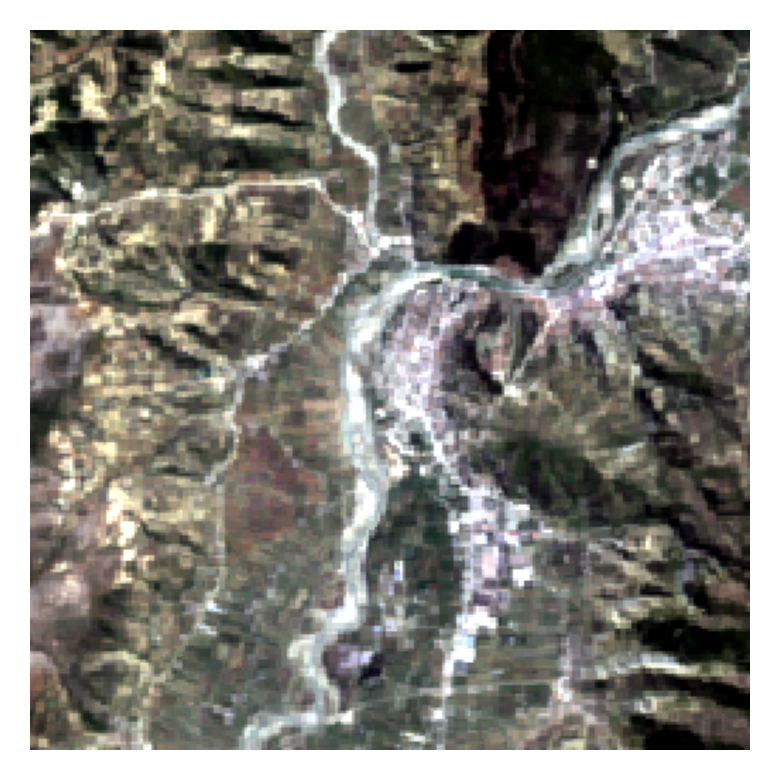}
\caption{}
\label{fig:s-nprob-c}
\end{subfigure}\hspace{0.06\linewidth}%
\begin{subfigure}[t]{0.3\linewidth}
\centering
\includegraphics[width=\linewidth]{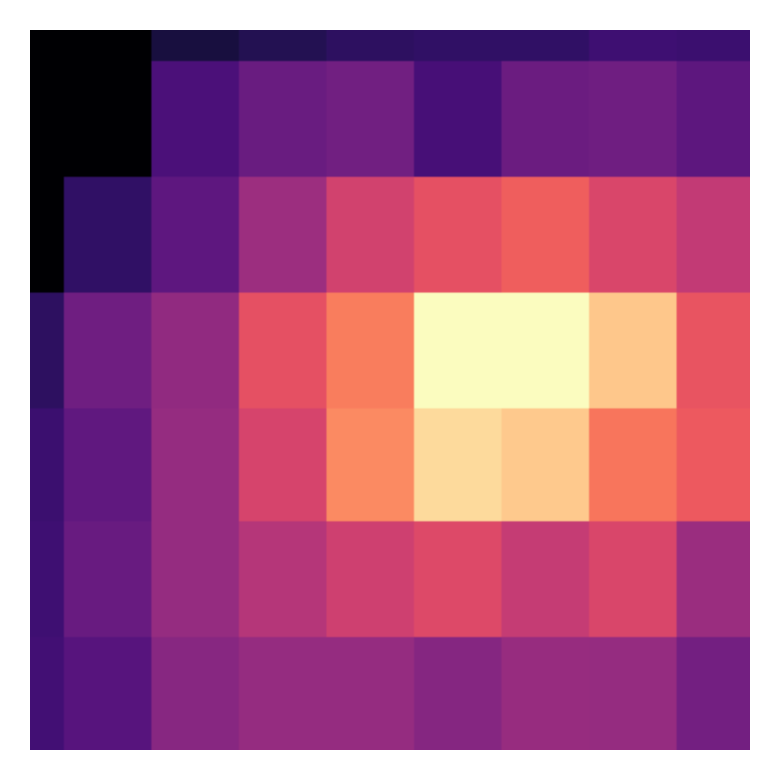}
\caption{}
\label{fig:s-nprob-d}
\end{subfigure}
\caption{Label noise in the raw data, and the inputs for one tile.
(a)~Households surveyed per cluster (dashed: median $22$).
(b)~The implied label-noise variance $\sigma_a^2 = s^2/n_c$ against $n_c$,
for the urban, rural and pooled $\hat s^2$ of Sec.~\ref{app:estimator}.
(c)~RGB composite. (d)~Nightlights band.}
\label{fig:s-nprob}
\end{minipage}
\end{figure}

\subsection{Heterogeneity of the Household Variance \texorpdfstring{$s^2$}{s2}}
\label{app:s2het}
Table~\ref{tab:s-s2het} reports within-stratum re-estimates of $s^2$ by
survey era and by wealth tercile. The era difference is real but modest
and coincides with the DMSP-to-VIIRS nightlights switch, which is the
basis of the main paper's ``stable by sensor era but not by stratum
wealth''. The wealth dependence is an order of magnitude and its direction
is favorable to our claim: a single grouped $\sigma_a^2$ understates
noise in the poorest clusters, so the true ceiling there is lower than
reported and the irreducible share we quote is conservative. It is also
the most likely explanation for the poorest-quintile calibration exception
in Table~\ref{tab:s-subg}.

\begin{table}[htbp]
\centering
\small
\begin{threeparttable}
\caption{Heterogeneity of $\hat s^2$ by survey era and wealth tercile.}
\label{tab:s-s2het}
\begin{tabular*}{0.62\linewidth}{@{\extracolsep{\fill}}lccc@{}}
\toprule
Subset & $\hat s^2$ & $t$ & clusters \\
\midrule
Survey era $\le 2011$ & 2.624 & 4.36 & 24{,}890 \\
Survey era $\ge 2012$ & 1.730 & 2.38 & 57{,}896 \\
\midrule
Poorest wealth tercile & 10.754 & 7.46 & 28{,}587 \\
Middle wealth tercile & 8.823 & 5.63 & 26{,}014 \\
Richest wealth tercile & 0.490 & 1.08 & 28{,}185 \\
\bottomrule
\end{tabular*}
\begin{tnotes}
\item[] Within-stratum re-estimates on the subset named in each row.
\item[] \src\file{numbers/s2_heterogeneity.json}
\end{tnotes}
\end{threeparttable}
\end{table}

Per-country estimates ($43$ countries) are noisy as expected from single-country stratum counts
(median country $\hat s^2 = 9.6$; $14$ of $43$ countries individually
significant at $t > 2$); the pooled estimator remains
$\hat s^2 = 2.298$ ($t = 5.09$, bootstrap $95\%$ CI $[1.15, 3.74]$,
$\sigma_b^2 = 0.641$).
Table~\ref{tab:s-percountry} lists the largest contributors.
Single-country estimates span a wide range, as expected when each country
contributes few strata: seven have a within-stratum slope not
distinguishable from zero, and four have estimates large enough that the
implied per-country ceiling falls to zero. These values are reported for
transparency and are not used downstream; all ceilings and shares use the
pooled estimate, whose bootstrap interval already spans the dispersion.

\begin{table}[htbp]
\centering
\small
\begin{threeparttable}
\caption{Per-country $\hat s^2$ for the eight countries contributing the most clusters.}
\label{tab:s-percountry}
\begin{tabular*}{0.62\linewidth}{@{\extracolsep{\fill}}lrrrr@{}}
\toprule
Country & clusters & $\hat s^2$ & $t$ & $\lambda_{\mathrm{lvl}}$ \\
\midrule
IA & 26{,}736 & 0.875 & 0.4 & 0.985 \\
CO & 4{,}612 & 0.247 & 0.3 & 0.982 \\
PE & 3{,}332 & 11.756 & 4.6 & 0.866 \\
NG & 2{,}898 & 22.228 & 2.4 & 0.667 \\
MW & 2{,}099 & 9.579 & 1.1 & 0.724 \\
TZ & 1{,}998 & 22.579 & 4.8 & 0.416 \\
KE & 1{,}970 & 6.182 & 1.1 & 0.907 \\
PH & 1{,}904 & 0.825 & 0.7 & 0.953 \\
\midrule
All 43 & 80{,}862 & \multicolumn{3}{l}{median 9.614; range 0.001--126.366} \\
\bottomrule
\end{tabular*}
\begin{tnotes}
\item[] Eight of $43$ countries. The $\lambda_{\mathrm{lvl}}$ column is the level ceiling implied by each country's own $\hat s^2$, shown as a diagnostic; the paper uses the pooled value of Table~\ref{tab:s-band}.
\item[] \src\file{numbers/s2_per_country.csv}
\end{tnotes}
\end{threeparttable}
\end{table}

\subsection{Limitations of Repeated-Pair Estimation}
\label{app:pairslope}
Regressing squared label differences of nearby repeated-survey pairs on
$1/n$, the obvious estimator of $s^2$, yields \emph{negative} slopes at
every radius, because DHS resurveys neither the same households nor the
same enumeration areas: between-location variation, true change and GPS
displacement all enter the same contrast, and pair selection correlates
with density and wealth. Controlling for stratum recovers a positive but
attenuated slope (Table~\ref{tab:s-pairslope}), which is why the paper
estimates $s^2$ within strata instead; a negative slope is uninterpretable
as a variance, so we treat this route as a validation of the displacement
correction rather than as an estimator.

\begin{table}[htbp]
\centering
\small
\begin{threeparttable}
\caption{Repeated-pair slope diagnostic.}
\label{tab:s-pairslope}
\begin{tabular*}{0.62\linewidth}{@{\extracolsep{\fill}}lccc@{}}
\toprule
Radius & pairs & naive slope & stratum-controlled \\
\midrule
$\le$2\,km & 9{,}017 & $-$0.813 & 0.181 \\
$\le$5\,km & 13{,}378 & $-$1.043 & 0.096 \\
$\le$10\,km & 13{,}378 & $-$1.043 & 0.096 \\
\bottomrule
\end{tabular*}
\begin{tnotes}
\item[] Slope of squared label differences on $1/n$ for nearby repeated-survey pairs.
\item[] \src\file{numbers/validate_pairslope.csv}
\end{tnotes}
\end{threeparttable}
\end{table}

\subsection{Design-Effect and Bootstrap-Band Sensitivity}
\label{app:deff}
We set $\sigma_a^2 = \mathrm{DEFF}\cdot s^2/n$ with $\mathrm{DEFF} = 1.0$,
the calibrated default for an estimator that already absorbs departures
from simple random sampling. The exact
$n_{\mathrm{eff}} = (\sum w)^2/\sum w^2$ needs household weights we do not
have, so we probe the choice two ways. Retraining the pipeline at
$\mathrm{DEFF} = 1.5$ leaves level accuracy unchanged ($r^2 = 0.686$
against the flagship's $0.687$; NLL $1.637$ against $1.635$;
Table~\ref{tab:s-ext}), the same insensitivity the $s^2 = 1$ ablation
shows in Sec.~\ref{app:ablations}. And the $s^2$ bootstrap band of
Table~\ref{tab:s-band}, spanning a factor of $3.2$, already brackets any
plausible design effect, since $\mathrm{DEFF} = 1.5$ moves $\sigma_a^2$
less than moving $s^2$ to the upper band end. Table~\ref{tab:s-deff}
gives the variance budget.

Ceilings throughout come from the canonical computation reported in
Table~\ref{tab:s-band}; an older sweep that disagrees with it is
superseded (Sec.~\ref{app:provenance}).

\begin{table}[htbp]
\centering
\small
\begin{threeparttable}
\caption{The label-noise budget on the test split.}
\label{tab:s-deff}
\begin{tabular*}{0.62\linewidth}{@{\extracolsep{\fill}}lcc@{}}
\toprule
Component & variance & implied $\lambda_{\mathrm{lvl}}$ \\
\midrule
$\Var(y)$ (test split) & 4.6412 & -- \\
$\E[\sigma_a^2]$, sampling only & 0.1565 & 0.9663 \\
$\E[\sigma^2_{\mathrm{disp}}]$, displacement & 0.1997 & -- \\
Both, $0.1565 + 0.1997$ & 0.3561 & 0.9233 \\
\bottomrule
\end{tabular*}
\begin{tnotes}
\item[] Displacement more than doubles the budget, and the level ceiling falls accordingly.
\item[] \src\file{numbers/robust_folded_ceiling.json}
\end{tnotes}
\end{threeparttable}
\end{table}

\subsection{Sensitivity to Estimator Hyperparameters}
\label{app:s2sens}
Neither of the estimator's two tuning constants, the shrinkage
pseudo-count and the minimum stratum size, materially affects the estimate
(Table~\ref{tab:s-s2sens}).

\begin{table}[htbp]
\centering
\small
\caption{Sensitivity of $\hat s^2$ to the estimator's two tuning constants.}
\label{tab:s-s2sens}
\begin{subtable}[t]{0.33\linewidth}
\centering
\caption*{(a) Shrinkage pseudo-count $k$}
\begin{tabular}{@{}rccc@{}}
\toprule
$k$ & $\hat s^2$ & $\hat s^2_U$ & $\hat s^2_R$ \\
\midrule
0 & 2.298 & 0.893 & 5.559 \\
10 & 2.298 & 0.893 & 5.558 \\
\textbf{30} & \textbf{2.298} & \textbf{0.894} & \textbf{5.557} \\
100 & 2.298 & 0.897 & 5.552 \\
300 & 2.298 & 0.907 & 5.540 \\
\bottomrule
\end{tabular}
\end{subtable}\hfill
\begin{subtable}[t]{0.62\linewidth}
\centering
\caption*{(b) Minimum stratum size $\min K$}
\begin{tabular}{@{}rccrrcc@{}}
\toprule
$\min K$ & $\hat s^2$ & $t$ & strata & clusters & $\hat s^2_U$ & $\hat s^2_R$ \\
\midrule
5 & 2.300 & 5.1 & 2{,}541 & 85{,}082 & 0.873 & 5.62 \\
\textbf{8} & \textbf{2.298} & \textbf{5.1} & \textbf{2{,}158} & \textbf{82{,}786} & \textbf{0.894} & \textbf{5.56} \\
12 & 2.250 & 5.0 & 1{,}773 & 79{,}162 & 0.854 & 5.48 \\
20 & 2.107 & 4.4 & 1{,}082 & 68{,}582 & 0.809 & 5.24 \\
30 & 1.441 & 2.8 & 575 & 56{,}406 & 0.462 & 4.08 \\
\bottomrule
\end{tabular}
\end{subtable}

\vspace{6pt}
\parbox{\linewidth}{\raggedright\footnotesize Bold: the baselines, $k = 30$
and $\min K = 8$. Every value lies inside the bootstrap interval
$[1.15, 3.74]$ across which all ceilings and shares are reported, so no
downstream quantity changes. \src\file{numbers/reviewer_stats.json}}
\end{table}

The pseudo-count is immaterial: the global estimate does not move, and
group estimates move only in the third decimal even at $k = 300$, since
each group carries tens of thousands of clusters. The clip to
$[0.25\,\hat s^2, 4\,\hat s^2]$ is never active, the fitted group slopes
being $0.89$ and $5.56$ against bounds of $0.57$ and $9.19$. The minimum
stratum size leaves the estimate flat between $5$ and $12$ with the
urban/rural ordering unchanged; at the most aggressive threshold only a
quarter of the strata survive and the retained set is systematically
different, being large admin-1 regions in large surveys, so the drift
there reflects which strata remain rather than the estimator.

\subsection{No Finite-Population Correction}
\label{app:fpc}
The noise model of main-paper Sec.~3.1 uses
$\sigma_a^2(c) = \mathrm{DEFF}\cdot s^2_{g(c)}/n_c$ with no
finite-population correction. The target $\mu_c$ is the superpopulation
wealth level of the place, which is what imagery predicts and what persists
across rounds, not the mean of the roster enumerated in one round; against
it the $n_c$ surveyed households are draws from the place's population, and
the sampling variance of their mean is $s^2/n_c$. Targeting the roster mean
instead would scale $\sigma_a^2$ by $(1 - n_c/N_c) \approx 0.8$--$0.93$ for
typical cluster sizes $N_c \approx 100$--$300$, a factor of the size the
design-effect multiplier absorbs (Sec.~\ref{app:deff}).

\FloatBarrier
\section{SANE-F: Architecture and Training}
\label{app:sanef}
SANE-F is one instantiation of the SANE loss, not a new loss. It shares no
weights with the ResNet models and is trained and evaluated under an
identical protocol; the main paper's Fig.~1 shows the pipeline, and this
section gives the layer-level specification.

\paragraph{Encoder (frozen).}
\file{facebook/dinov3-vitl16-pretrain-sat493m}: DINOv3
distilled to satellite imagery, ViT-L/16, $1024$-d embedding, $24$ blocks,
$\approx\!300$M parameters. The input is the RGB bands (Landsat $3,2,1
\rightarrow R,G,B$) with a per-band $2$--$98$ percentile stretch, resized
to $224$\,px ($14\times14$ patches). The CLS token is cached to disk; no
gradient ever reaches the encoder.

\paragraph{Spectral branch (trained).}
The five non-RGB bands (SWIR1, SWIR2, TEMP, NIR, NIGHTLIGHTS), i.e.\
exactly the channels DINOv3's RGB pretraining never saw: three $3\times3$
stride-2 convolutions ($5\!\to\!32\!\to\!64\!\to\!128$), each with
BatchNorm and ReLU, then adaptive average pooling to $1$, flatten, and
\texttt{Linear}$(128\!\to\!128)$ with ReLU.

\paragraph{Fusion and heads.}
The $1024$-d frozen embedding is concatenated with the $128$-d spectral
vector, followed by \texttt{Linear}$(1152\!\to\!512)$ and
\texttt{Linear}$(512\!\to\!256)$, each with BatchNorm, ReLU and dropout
$0.3$, then a mean head \texttt{Linear}$(256\!\to\!1)$ and a log-variance
head \texttt{Linear}$(256\!\to\!1)$.

\paragraph{Training.}
Adam, lr $10^{-3}$, weight decay $10^{-2}$, batch $64$, up to $25$ epochs
with patience $6$, dropout $0.3$, $\beta$-NLL with $\beta = 0.5$. The
two-stage recipe fits the mean under the \textsc{anchored} variant in
stage~1, then freezes the mean path (spectral branch, fusion trunk, mean
head) and retrains only the variance head in stage~2. Band normalization
uses per-band training statistics; augmentation is random crop plus
horizontal and vertical flips. The implementation is listed in
Sec.~\ref{app:repro}.

\paragraph{Frozen encoder and domain mismatch.}
Proposition~1 bounds fine-tuned models identically, and the LoRA ablation
confirms it: fine-tuning raises level accuracy to $0.741$ and leaves
cluster change at $0.023$ (Table~\ref{tab:s-cluster}). Freezing buys a
reproducible feature cache and a canonical extraction protocol.
DINOv3-SAT is pretrained on $\approx\!0.6$\,m RGB whereas SustainBench
provides $30$\,m $8$-band Landsat. SANE-F's role is instrumental: it shows
that the strongest available representation raises level accuracy while
cluster-scale change stays at zero (Sec.~\ref{app:change}).

\FloatBarrier
\section{Noise-Model Validation}
\label{app:validation}
Four pre-specified checks establish that $\hat s^2$ means what we claim;
Sec.~\ref{app:agg} carries the most weight, since it uses no $\hat s^2$
at all.

\subsection{Semi-Synthetic Recovery}
\label{app:synth}
Latent fields with known $(s^2, r^2_{\mathrm{latent}})$ are generated on
the real cluster geometry and survey sample sizes; the full pipeline
($\hat s^2$ estimation, ceiling, correction) is then run blind.
Recovery bias stays within $11\%$, the ceiling $\lambda$ within $0.01$,
and the corrected $r^2$ within $0.008$ of truth
(Table~\ref{tab:s-synth}). The last two columns are the sharper test: the
predicted observed $r^2$, that is $\lambda$ times the latent $r^2$,
matches the realized one to three decimals in every setting.

\begin{table}[htbp]
\centering
\small
\begin{threeparttable}
\caption{Semi-synthetic recovery of $s^2$, the ceiling and the corrected $r^2$.}
\label{tab:s-synth}
\begin{tabular*}{0.85\linewidth}{@{\extracolsep{\fill}}cc c c cc cc@{}}
\toprule
$s^2$ true & $r^2$ latent & $\hat s^2$ & bias (\%) & $\lambda$ true & $\lambda$ est & $r^2$ obs & $r^2$ corr \\
\midrule
1.0 & 0.5 & $1.06 \pm 0.21$ & $+6.2$ & 0.983 & 0.981 & 0.492 & 0.501 \\
1.0 & 0.7 & $0.90 \pm 0.18$ & $-9.9$ & 0.982 & 0.984 & 0.688 & 0.700 \\
2.3 & 0.5 & $2.06 \pm 0.25$ & $-10.6$ & 0.960 & 0.964 & 0.480 & 0.498 \\
2.3 & 0.7 & $2.05 \pm 0.32$ & $-10.9$ & 0.960 & 0.964 & 0.673 & 0.698 \\
5.0 & 0.5 & $4.84 \pm 0.27$ & $-3.2$ & 0.918 & 0.921 & 0.458 & 0.497 \\
5.0 & 0.7 & $4.50 \pm 0.26$ & $-10.1$ & 0.916 & 0.925 & 0.641 & 0.693 \\
\bottomrule
\end{tabular*}
\begin{tnotes}
\item[] $\hat s^2$ is mean $\pm$ std over replicates.
\item[] \src\file{numbers/validate_synthetic.csv}
\end{tnotes}
\end{threeparttable}
\end{table}

\subsection{The Aggregation Curve}
\label{app:agg}
\begin{figure}[htbp]
\centering\begin{minipage}{0.929\linewidth}
\centering
\includegraphics[width=0.62\linewidth]{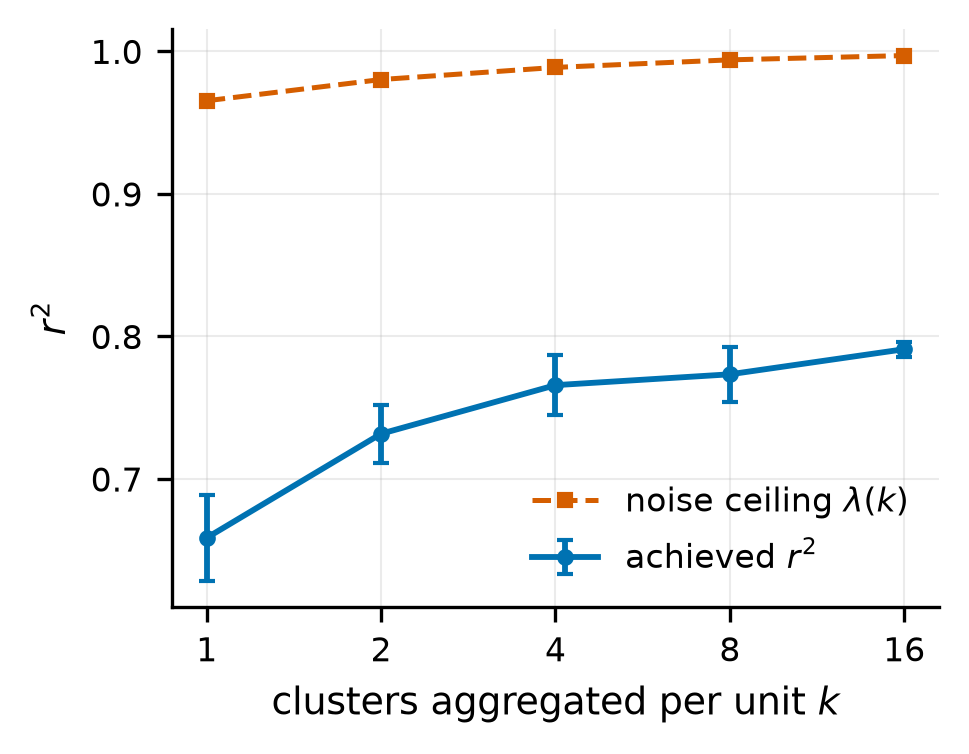}
\caption{Aggregation curve for the level task: achieved $r^2$ and the
reliability ceiling $\lambda(k)$ as $k$ random test clusters are pooled per
district-year. No free parameters connect the two curves, and the achieved
curve uses no $\hat s^2$. Error bars are standard deviations over grouping
draws (Table~\ref{tab:s-agg}). This is a levels result; it does not
measure change.}
\label{fig:s-agg}
\end{minipage}
\end{figure}

Table~\ref{tab:s-agg} and Fig.~\ref{fig:s-agg} give the aggregation curve
of main-paper Sec.~4.1, a result about levels: achieved test $r^2$ and the ceiling $\lambda$ when
predictions and labels are averaged over $k$ nearby clusters. It provides
complementary evidence that does not depend on $\hat s^2$: the achieved-$r^2$ column is
computed directly from predictions and labels, and its monotone rise from
$0.659$ at $k = 1$ to $0.791$ at $k = 16$ is a model-free fact. The ceiling
$\lambda(k) = 1 - \E[\hat s^2/n]/\Var(\bar y_k)$ against which it is
compared is computed from $\hat s^2$, and fixes the level the achieved
curve approaches. Groups are district-years with at least $16$ test
clusters; $k$ clusters are drawn without replacement within a
district-year, so draws are independent across groups, and ten repetitions
average over the draw.

\begin{table}[htbp]
\centering
\small
\begin{threeparttable}
\caption{Aggregation curve for the level task.}
\label{tab:s-agg}
\begin{tabular*}{0.62\linewidth}{@{\extracolsep{\fill}}ccc@{}}
\toprule
$k$ clusters & achieved $r^2$ & ceiling $\lambda(k)$ \\
\midrule
1 & $0.6587 \pm 0.0300$ & 0.9653 \\
2 & $0.7317 \pm 0.0203$ & 0.9802 \\
4 & $0.7658 \pm 0.0211$ & 0.9887 \\
8 & $0.7734 \pm 0.0191$ & 0.9940 \\
16 & $0.7910 \pm 0.0054$ & 0.9970 \\
\bottomrule
\end{tabular*}
\begin{tnotes}
\item[] Achieved $r^2$ is mean $\pm$ std over grouping draws.
\item[] \src\file{numbers/validate_aggregation.csv}
\end{tnotes}
\end{threeparttable}
\end{table}

\subsection{Normality of the Cluster Mean}
\label{app:clt}
Assumption~1 uses normality only for the likelihood, the posterior, and
interval coverage. We check it on the Nigeria GHS--Panel microdata of
Sec.~\ref{app:lsms}, with enumeration areas keyed state $\times$ LGA
$\times$ EA and the first-principal-component housing index. The
household-level index is itself decidedly non-Gaussian (skew $-0.26$, excess
kurtosis $-1.13$). Drawing $n$ households with replacement from each EA's
own households ($951$ EA-waves with at least eight households, $20$ draws
each), the standardized mean is already Gaussian at $n = 5$ (skew $0.01$,
excess kurtosis $-0.11$, Shapiro--Wilk $W = 0.999$), and nominal $90\%$
intervals cover $90.8\%$, $90.2\%$ and $90.1\%$ at $n = 5$, $10$ and the
median DHS cluster size $22$ ($W \ge 0.999$ throughout). Draws without
replacement, which the panel's ten households per EA limit to $n \le 7$,
agree once the finite-population correction is applied (coverage
$90.1$--$90.3\%$ at $n = 3$, $5$, $7$; $W \ge 0.993$). It is the central
limit theorem acting on the \emph{mean} that we rely on, and it holds well
below our median cluster size. The between-EA ICC of the index is $0.818$.
The review version's figures for this check (coverage $89.7$--$91.1\%$,
ICC $0.637$) grouped households by EA number alone, which merges different
EAs, and are superseded (Sec.~\ref{app:errata}).

\subsection{Limitations of the GLS Decomposition}
\label{app:glsoverflow}
The fitted survey random effect (Sec.~\ref{app:gls}) gives
$\hat\omega^2 = 0.242$, so $2\hat\omega^2 = 0.484$ is $51.1\%$ of
$\Var(\Delta y) = 0.947$ on its own. But the three components do not add:
sampling $0.305$ $+$ displacement $0.392$ $+$ survey-round $0.484 = 1.18
> 0.947$. The overflow is itself the diagnosis. A random effect fitted on
residuals cannot separate measurement artifact (enumeration procedure,
index construction, sensor era) from genuine country-level change, which
is \emph{also} survey-round correlated, so folding $2\hat\omega^2$ into
the headline would double-count real change as noise. The headline keeps
only the identified components, and the GLS figure is reported as an upper
bound on artifact (main paper, Sec.~4.3).

\subsection{Ceiling Sensitivity Band}
\label{app:band}
Table~\ref{tab:s-band} expands the $s^2$ bootstrap band behind every
banded claim in the main paper. The district ceiling is never binding
across the band, which is the formal statement of the paper's
recommendation to report change at district scale. The table's district
column uses the surveys' region codes; on the time-stable units of
Sec.~\ref{app:gadm} the district ceiling is $0.909$ (country-clustered 95\%
CI $0.85$--$0.97$; $0.83$ with displacement), still far from binding.

\begin{table}[htbp]
\centering
\small
\begin{threeparttable}
\caption{Ceilings and sampling-only noise shares across the $\hat s^2$ $95\%$ interval.}
\label{tab:s-band}
\begin{tabular*}{0.70\linewidth}{@{\extracolsep{\fill}}lccccc@{}}
\toprule
Band & $s^2$ & $\lambda_{\mathrm{lvl}}$ & $\lambda_{\Delta}$, cluster & $\lambda_{\Delta}$, district & Noise share \\
\midrule
CI low & 1.155 & 0.983 & 0.838 & 0.977 & 14.8\% \\
point & 2.298 & 0.966 & 0.678 & 0.955 & 30.0\% \\
CI high & 3.745 & 0.945 & 0.475 & 0.926 & 50.0\% \\
\bottomrule
\end{tabular*}
\begin{tnotes}
\item[] Share via the identity of Sec.~\ref{app:gapid}. Folding the displacement bound in at each band end gives the $55.2$--$93.8\%$ range quoted in the main paper.
\item[] \src\file{numbers/ceilings_canonical.json} (\file{s2_band})
\end{tnotes}
\end{threeparttable}
\end{table}

\FloatBarrier
\section{Wealth-Level Prediction Results}
\label{app:level}

\subsection{Seed Counts and the \texorpdfstring{$\pm$}{+/-} Convention}
\label{app:seeds}
Main-paper Table~1 reports mean $\pm$ standard deviation over seeds with
divisor $n$ (population convention); a reader recomputing with the sample
convention ($n-1$) obtains slightly larger values, and both are given in
Table~\ref{tab:s-seeds}. Seed counts differ by model because compute was
allocated to the comparisons that carry inferential weight; note that the
\emph{baselines} received the most seeds (homoscedastic $4$, the
\textsc{anchored} variant $4$) against SANE-F's $3$.

On the SANE-F margin: SANE-F ($0.7365$, $n = 3$) against DINOv3-SAT $+$
spectral concat ($0.7186$, $n = 4$) is a Welch $t$ of $2.15$ on
$\approx\!3.6$ df, $p \approx 0.10$, which is why the main text describes
that margin as within seed noise. The claim SANE-F carries is not that it
wins a leaderboard but that the strongest level model still does not move
change (Sec.~\ref{app:change}). Within the ResNet tier the same caution
applies in the other direction: \textsc{anchored} against learned $\sigma$
is $p \approx 0.12$, so on this benchmark the accuracy edge comes from
having a variance head at all rather than from anchoring it. Anchoring's
value is the decomposition (Secs.~\ref{app:prop1}--\ref{app:prop2}), not
the point estimate, which is why the $s^2 = 1$ ablation of
Sec.~\ref{app:ablations} leaves $r^2$ untouched while corrupting every
measurement output built on it.

\begin{table}[!ht]
\centering
\small
\begin{threeparttable}
\caption{Seed counts and spread for each row of main-paper Table~1.}
\label{tab:s-seeds}
\begin{tabular*}{0.70\linewidth}{@{\extracolsep{\fill}}l cccc@{}}
\toprule
Table~1 row & runs & mean & sd$_{n}$ & sd$_{n-1}$ \\
\midrule
Random forest & 1 & 0.6970 & -- & -- \\
ResNet-18, homoscedastic & 4 & 0.6753 & 0.0076 & 0.0088 \\
ResNet-18, learned $\sigma$ & 3 & 0.6846 & 0.0020 & 0.0025 \\
ResNet-18, deep ensemble & 1 ens. & 0.6860 & -- & -- \\
ResNet-18, \textsc{both} 2-stage & 1 & 0.6870 & -- & -- \\
ViT-B (ImageNet-1k) & 3 & 0.6758 & 0.0038 & 0.0046 \\
SatMAE (ViT-L) & 1 & 0.6340 & -- & -- \\
Prithvi-EO-2.0 $+$ spec & 1 & 0.7140 & -- & -- \\
DINOv3-SAT, RGB probe & 1 & 0.7140 & -- & -- \\
DINOv3-SAT $+$ spec, concat & 4 & 0.7186 & 0.0136 & 0.0157 \\
SANE-F & 3 & 0.7365 & 0.0037 & 0.0045 \\
DINOv3-SAT LoRA $+$ spec & 1 & 0.7410 & -- & -- \\
\midrule
\multicolumn{5}{@{}l@{}}{\emph{Supplement-only variants (no Table~1 row)}} \\
SANE \textsc{anchored} (mean only) & 4 & 0.6864 & 0.0096 & 0.0111 \\
SANE \textsc{both}, single-stage & 5 & 0.6823 & 0.0060 & 0.0067 \\
\bottomrule
\end{tabular*}
\begin{tnotes}
\item[] sd$_{n}$: population convention, as in the main paper; sd$_{n-1}$: sample convention.
\item[] \src\file{numbers/table1_level.csv}, \file{experiment_log.csv}
\end{tnotes}
\end{threeparttable}
\end{table}

\subsection{Loss-Variant and Baseline Ablations}
\label{app:ablations}
Table~\ref{tab:s-abl} collects the rows referenced from the caption of
main-paper Table~1: MOSAIKS, MC dropout, the \textsc{anchored} and GLS
variants, and the fixed-$s^2$ ablation.

\begin{table}[!ht]
\centering
\small
\begin{threeparttable}
\caption{Loss-variant and baseline ablations, country-split test set ($n = 10{,}543$).}
\label{tab:s-abl}
\begin{tabular*}{0.70\linewidth}{@{\extracolsep{\fill}}l ccccc@{}}
\toprule
Ablation & $r^2$ & NLL & ECE & Cov$_{90}$ & AUSE \\
\midrule
MOSAIKS features$^{\mathrm{a}}$ & 0.426 & -- & -- & -- & -- \\
MC dropout ($30\times$)$^{\ast}$ & 0.674 & 1.629 & 0.078 & 0.841 & 0.287 \\
\textsc{anchored}, mean only & 0.687 & 8.787$^{\dagger}$ & 0.343 & 0.347 & 0.442 \\
SANE $+$ GLS effect & 0.646 & 1.726 & 0.104 & 0.837 & 0.310 \\
Fixed $s^2 = 1$ & 0.686 & 1.642 & 0.098 & 0.848 & 0.308 \\
SANE 2-stage (ref.) & 0.687 & 1.635 & 0.087 & 0.829 & 0.313 \\
\bottomrule
\end{tabular*}
\begin{tnotes}
\item[] $^{\dagger}$The \textsc{anchored} row has no learned variance component, so its NLL is computed against $\sigma_a$ alone and is not comparable to the two-headed rows; the main text quotes $8.79$ only to show that anchoring without a model-variance head undercovers. It also has the highest AUSE ($0.442$ against $0.313$): its $\sigma$ orders clusters by $1/n_c$ alone, ranking label noise correctly but not total error.
\item[] $^{\ast}$The MC-dropout row predates the current recipe (it lacks the \file{lr/wd/ema_fbn} tags every other row carries) and is not like-for-like.
\item[] $^{\mathrm{a}}$MOSAIKS is a point predictor with no variance head, so its UQ columns are undefined rather than unrun.
\item[] \src\file{numbers/table1_level.csv}
\end{tnotes}
\end{threeparttable}
\end{table}

Two results must be stated carefully. First, \emph{fixing $s^2 = 1$ does
not collapse the regressor}: an earlier run suggested $r^2 = 0.492$, but
that was an old-recipe confound rather than an $s^2$ effect, and under the
current recipe the same ablation gives $0.686$, indistinguishable from the
flagship. The correct claim is that $s^2$ is irrelevant to the point
predictor and load-bearing for every measurement output built on it:
fusion gain ($+3.7\%$ with $s^2 = 1$ in the fusion weights, against $+8.5\%$
for the same predictions with the estimated $s^2$; Sec.~\ref{app:fusion}), recalibrated
intervals (ECE $0.041$ against $0.022$, Table~\ref{tab:s-recal}), and
poorest-quintile NLL ($2.014$ against $2.060$). The $0.492$ figure is
superseded. Second, the \textsc{anchored} and GLS rows are diagnostics,
not competitors: the former isolates what anchoring alone does without a
model-variance head, the latter measures correlated survey noise
(Sec.~\ref{app:glsoverflow}).

\subsection{Uniform Recalibration Protocol}
\label{app:recal}
A single scalar $t$ (or an urban/rural pair) minimizing validation NLL is
applied to the non-anchored variance only ($t \cdot \sigma_e^2$; models
without an anchor rescale $\sigma^2_{\mathrm{tot}}$), fitted on validation
and applied identically to every method. Table~\ref{tab:s-recal} is the
complete protocol output. Every model needs $t > 1$: all of them
under-estimate variance under country shift. The $\beta_0$ head row is a
robustness check and is indistinguishable from the $\beta = 0.5$ flagship,
so the $\beta$ choice does not drive the calibration result.

\begin{table}[htbp]
\centering
\footnotesize
\setlength{\tabcolsep}{3.2pt}
\begin{threeparttable}
\caption{Recalibration results for all models.}
\label{tab:s-recal}
\begin{tabular}{@{}l ccc ccc ccc ccc@{}}
\toprule
 & \multicolumn{3}{c}{Temperature} & \multicolumn{3}{c}{NLL} & \multicolumn{3}{c}{ECE} & \multicolumn{3}{c}{Recalibrated} \\
\cmidrule(lr){2-4}\cmidrule(lr){5-7}\cmidrule(lr){8-10}\cmidrule(l){11-13}
Model & $t$ & $t_U$ & $t_R$ & raw & recal. & grp. & raw & recal. & grp. & Cov$_{90}$ & p20 & small-$n$ \\
\midrule
SANE 2-stage & 1.65 & 1.53 & 1.77 & 1.635 & 1.589 & 1.587 & 0.087 & 0.022 & 0.022 & 0.914 & 2.060 & 1.511 \\
SANE 2-stage ($\beta_0$ head) & 1.67 & 1.58 & 1.77 & 1.636 & 1.587 & 1.585 & 0.090 & 0.023 & 0.024 & 0.915 & 2.054 & 1.502 \\
SANE both (s1) & 1.45 & 1.36 & 1.56 & 1.645 & 1.611 & 1.610 & 0.087 & 0.035 & 0.034 & 0.911 & 2.021 & 1.608 \\
SANE both (s2) & 1.38 & 1.28 & 1.51 & 1.623 & 1.597 & 1.595 & 0.075 & 0.028 & 0.028 & 0.907 & 2.079 & 1.546 \\
SANE both (s3) & 1.45 & 1.35 & 1.56 & 1.629 & 1.599 & 1.597 & 0.086 & 0.035 & 0.035 & 0.913 & 2.057 & 1.556 \\
SANE $+$ GLS & 1.31 & 1.24 & 1.38 & 1.726 & 1.690 & 1.688 & 0.104 & 0.062 & 0.060 & 0.891 & 2.231 & 1.695 \\
Fixed $s^2{=}1$ ablation & 1.47 & 1.30 & 1.60 & 1.642 & 1.606 & 1.604 & 0.098 & 0.041 & 0.041 & 0.923 & 2.014 & 1.596 \\
learned (s1) & 1.41 & 1.22 & 1.57 & 1.630 & 1.599 & 1.596 & 0.088 & 0.034 & 0.034 & 0.915 & 2.021 & 1.564 \\
learned (s2) & 1.41 & 1.22 & 1.57 & 1.618 & 1.591 & 1.588 & 0.080 & 0.028 & 0.029 & 0.915 & 2.044 & 1.533 \\
learned (s3) & 1.49 & 1.33 & 1.64 & 1.623 & 1.591 & 1.590 & 0.088 & 0.031 & 0.031 & 0.922 & 1.980 & 1.551 \\
homoscedastic & 1.00 & 0.83 & 1.14 & 1.707 & 1.707 & 1.701 & 0.029 & 0.029 & 0.031 & 0.900 & 2.192 & 1.752 \\
ViT-B ImageNet (SANE) & 1.52 & 1.53 & 1.51 & 1.619 & 1.586 & 1.586 & 0.085 & 0.029 & 0.029 & 0.925 & 1.878 & 1.645 \\
deep ensemble & 1.42 & 1.33 & 1.55 & 1.629 & 1.602 & 1.600 & 0.082 & 0.035 & 0.035 & 0.910 & 2.046 & 1.582 \\
SANE-F (flagship) & 1.93 & 1.53 & 2.37 & 1.609 & 1.523 & 1.524 & 0.077 & 0.014 & 0.018 & 0.909 & 2.040 & 1.257 \\
DINOv3-SAT $+$ spec (SANE) & 1.85 & 1.78 & 1.93 & 1.549 & 1.503 & 1.503 & 0.087 & 0.020 & 0.020 & 0.935 & 1.934 & 1.331 \\
DINOv3-SAT SANE (RGB only) & 1.52 & 1.67 & 1.35 & 1.526 & 1.525 & 1.523 & 0.054 & 0.026 & 0.025 & 0.949 & 1.802 & 1.423 \\
DINOv3-SAT $+$ spec, learned $\sigma$ & 1.53 & 1.42 & 1.63 & 1.581 & 1.565 & 1.564 & 0.081 & 0.029 & 0.030 & 0.941 & 1.973 & 1.453 \\
Prithvi-EO-2.0 probe (SANE) & 1.73 & 1.75 & 1.71 & 1.571 & 1.546 & 1.546 & 0.076 & 0.023 & 0.023 & 0.940 & 1.829 & 1.512 \\
Prithvi-EO-2.0 $+$ spec (SANE) & 1.88 & 1.81 & 1.96 & 1.545 & 1.515 & 1.515 & 0.058 & 0.031 & 0.033 & 0.940 & 1.763 & 1.408 \\
\bottomrule
\end{tabular}
\begin{tnotes}
\item[] $t$: global temperature; $t_U$, $t_R$: urban and rural temperatures of the grouped variant; ``grp.'' columns use the grouped temperatures. Recalibrated columns: coverage, poorest-quintile NLL (p20) and smallest sample-size quartile NLL (small-$n$), all after global recalibration.
\item[] \src\file{numbers/recalibration_table.csv}
\end{tnotes}
\end{threeparttable}
\end{table}

\begin{figure}[htbp]
\centering\begin{minipage}{0.929\linewidth}
\centering
\begin{subfigure}[t]{0.48\linewidth}
\centering
\includegraphics[width=\linewidth]{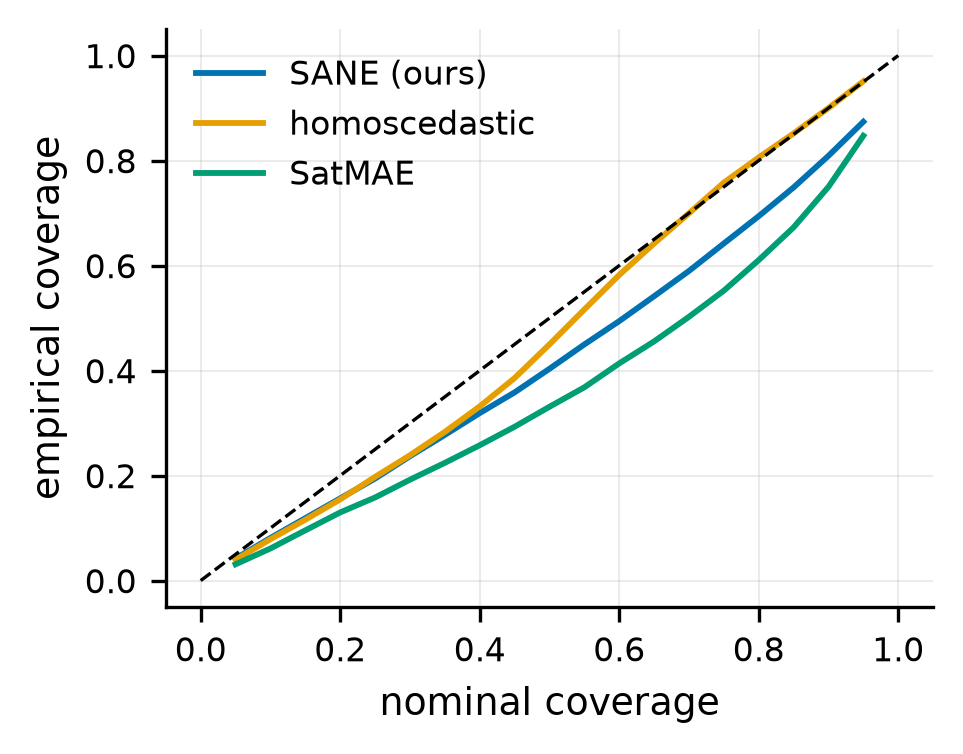}
\caption{}
\label{fig:s-calib-a}
\end{subfigure}\hfill
\begin{subfigure}[t]{0.48\linewidth}
\centering
\includegraphics[width=\linewidth]{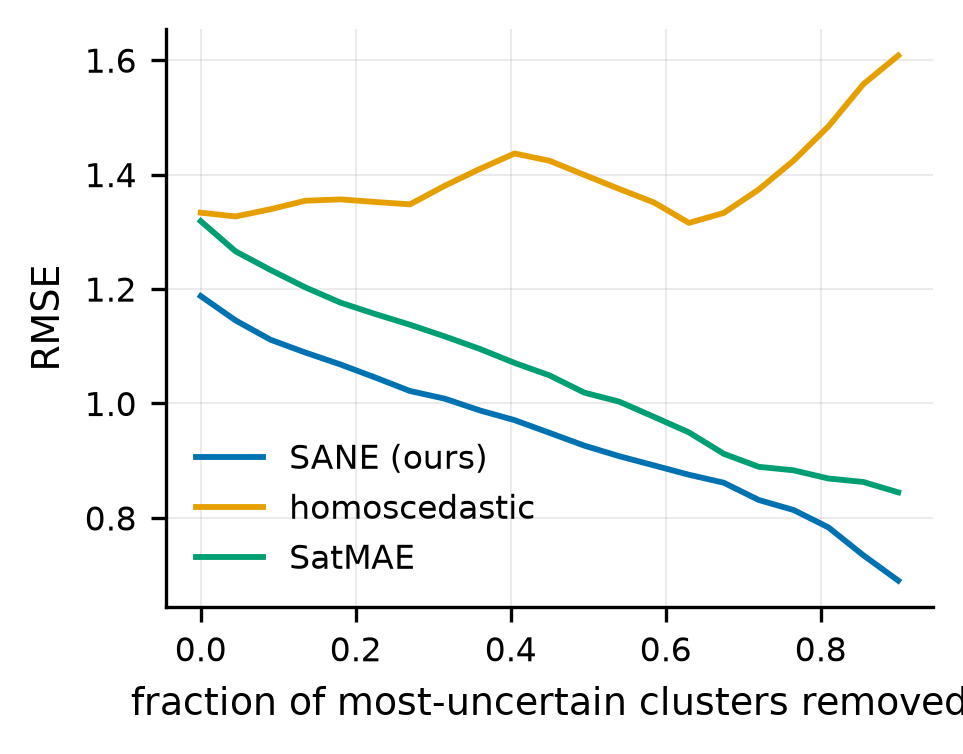}
\caption{}
\label{fig:s-calib-b}
\end{subfigure}

\vspace{6pt}
\begin{subfigure}[t]{0.48\linewidth}
\centering
\includegraphics[width=\linewidth]{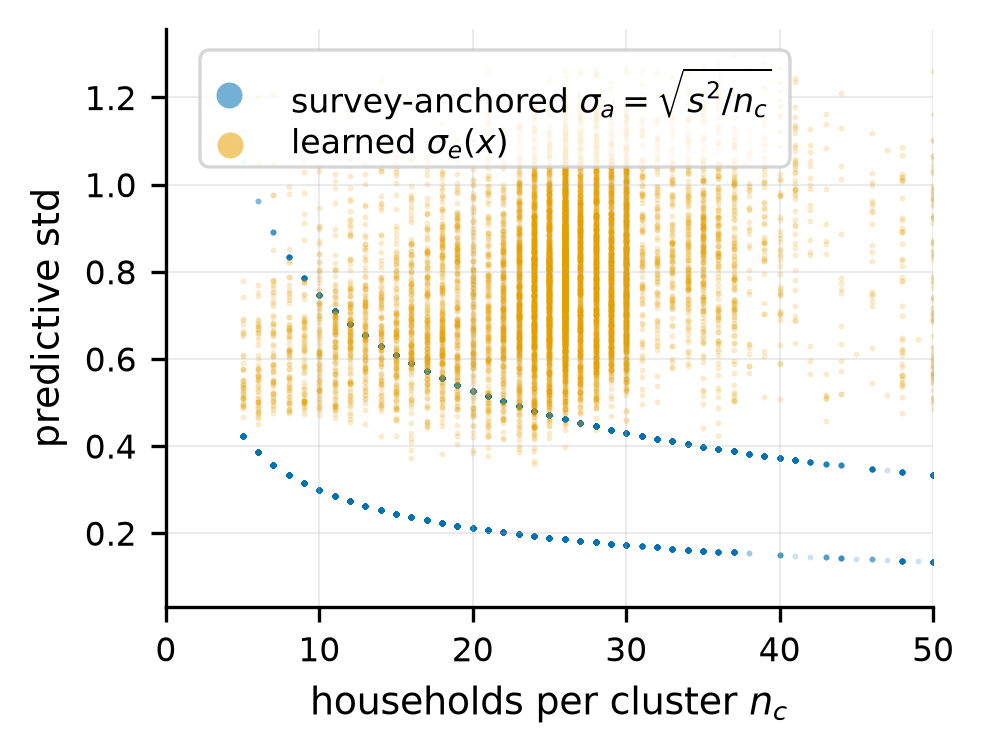}
\caption{}
\label{fig:s-calib-c}
\end{subfigure}\hfill
\begin{subfigure}[t]{0.48\linewidth}
\centering
\includegraphics[width=\linewidth]{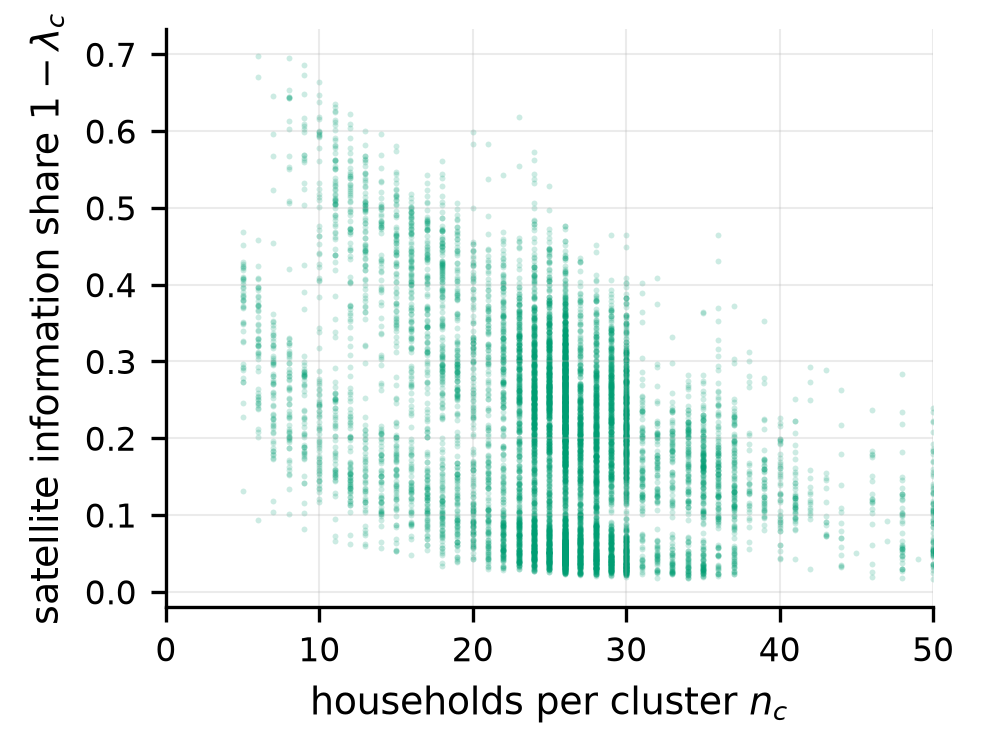}
\caption{}
\label{fig:s-calib-d}
\end{subfigure}
\caption{Uncertainty diagnostics. (a)~Calibration reliability diagram and (b)~sparsification curves for SANE, the homoscedastic model and SatMAE. (c)~The two predictive standard deviations against survey sample size $n_c$: the survey-anchored $\sigma_a = \sqrt{s^2/n_c}$, which follows the $s^2/n_c$ law by construction, and the learned $\sigma_e(x)$. (d)~Satellite information share $1 - \lambda_c$ of the fusion posterior against $n_c$.}
\label{fig:s-calib}
\end{minipage}
\end{figure}

\subsection{Subgroup Calibration}
\label{app:subg}
Table~\ref{tab:s-subg} reports raw poorest-quintile and rural subgroup
metrics for the models of main-paper Table~1, and
Table~\ref{tab:s-subg2} all eight subgroups for two representative models.
The smallest sample-size quartile is where anchoring pays: for SANE-F it
is the best subgroup on every metric at once ($r^2 = 0.782$, NLL $1.210$,
ECE $0.011$, coverage $0.907$ against a nominal $0.90$), against
homoscedastic $1.752$ after recalibration, while its largest-$n$ quartile
is among its worst ($0.588$, $1.833$, $0.121$, $0.763$). This follows from
the anchored variance: small-$n$ clusters are where the known $s^2/n_c$
term accounts for most of the total variance, so the predictive
distribution is set largely by survey design rather than by the network.
Calibration in the poorest quintile is weaker for every model, and
Sec.~\ref{app:s2het} gives the mechanism: $\hat s^2$ is roughly
$20\times$ larger in the poorest tercile than in the richest, so a single
grouped $\sigma_a^2$ understates the label noise there. That is a property
of the grouping rather than of anchoring, and indicates where a
wealth-stratified $\sigma_a^2$ would improve the method. A single global
recalibration temperature also trades subgroups against one another: for
SANE-F the smallest-$n$ NLL moves $1.210$ raw to $1.257$ recalibrated
while the aggregate improves $1.609$ to $1.523$.

\begin{table}[!ht]
\centering
\small
\begin{threeparttable}
\caption{Raw subgroup metrics for the poorest quintile and rural clusters.}
\label{tab:s-subg}
\begin{tabular*}{0.85\linewidth}{@{\extracolsep{\fill}}l ccc ccc@{}}
\toprule
& \multicolumn{3}{c}{Poorest quintile} & \multicolumn{3}{c}{Rural} \\
\cmidrule(lr){2-4}\cmidrule(lr){5-7}
Model & NLL & ECE & Cov$_{90}$ & NLL & ECE & Cov$_{90}$ \\
\midrule
SANE (2-stage, ResNet-18) & 2.35 & 0.353 & 0.592 & 1.74 & 0.099 & 0.805 \\
Learned $\sigma$ (ResNet-18, s1) & 2.23 & 0.340 & 0.635 & 1.71 & 0.102 & 0.821 \\
Homoscedastic (ResNet-18) & 2.19 & 0.287 & 0.771 & 1.76 & 0.056 & 0.881 \\
ViT-B ImageNet (SANE) & 2.03 & 0.287 & 0.729 & 1.68 & 0.095 & 0.846 \\
SatMAE (SANE) & 2.20 & 0.316 & 0.594 & 1.83 & 0.143 & 0.738 \\
DINOv3-SAT RGB probe (SANE) & 1.91 & 0.236 & 0.783 & 1.56 & 0.052 & 0.898 \\
Prithvi-EO-2.0 probe (SANE) & 2.02 & 0.278 & 0.701 & 1.63 & 0.089 & 0.847 \\
Prithvi-EO-2.0 $+$ spec (SANE) & 1.97 & 0.267 & 0.706 & 1.59 & 0.078 & 0.844 \\
SANE-F (flagship) & 2.46 & 0.324 & 0.570 & 1.73 & 0.091 & 0.799 \\
\bottomrule
\end{tabular*}
\begin{tnotes}
\item[] Country-split test set; pre-recalibration values. Each row is the base run of its model; per-seed spread is in Table~\ref{tab:s-seeds}.
\item[] \src\file{numbers/table2_subgroups.csv}
\end{tnotes}
\end{threeparttable}
\end{table}

\begin{table}[!ht]
\centering
\footnotesize
\begin{threeparttable}
\caption{All eight subgroups for two representative models.}
\label{tab:s-subg2}
\begin{tabular}{@{}l r cccc c cccc@{}}
\toprule
& & \multicolumn{4}{c}{SANE (2-stage, ResNet-18)} & & \multicolumn{4}{c}{SANE-F (flagship)} \\
\cmidrule(lr){3-6}\cmidrule(lr){8-11}
Subgroup & $n$ & $r^2$ & NLL & ECE & Cov$_{90}$ & & $r^2$ & NLL & ECE & Cov$_{90}$ \\
\midrule
All & 10{,}543 & 0.687 & 1.635 & 0.087 & 0.829 & & 0.735 & 1.609 & 0.077 & 0.809 \\
Urban & 4{,}067 & 0.431 & 1.472 & 0.068 & 0.867 & & 0.512 & 1.426 & 0.053 & 0.826 \\
Rural & 6{,}476 & 0.595 & 1.738 & 0.099 & 0.805 & & 0.674 & 1.725 & 0.091 & 0.799 \\
Smallest-$n$ quartile & 2{,}770 & 0.647 & 1.552 & 0.100 & 0.854 & & \textbf{0.782} & \textbf{1.210} & \textbf{0.011} & \textbf{0.907} \\
Largest-$n$ quartile & 2{,}791 & 0.560 & 1.721 & 0.095 & 0.801 & & 0.588 & 1.833 & 0.121 & 0.763 \\
Poorest quintile & 2{,}109 & 0.012 & 2.346 & 0.353 & 0.592 & & 0.006 & 2.462 & 0.324 & 0.570 \\
DMSP era ($\le$2011) & 3{,}201 & 0.580 & 1.790 & 0.123 & 0.775 & & 0.652 & 1.794 & 0.130 & 0.757 \\
VIIRS era ($\ge$2012) & 7{,}342 & 0.706 & 1.568 & 0.071 & 0.853 & & 0.753 & 1.529 & 0.053 & 0.832 \\
\bottomrule
\end{tabular}
\begin{tnotes}
\item[] Raw, pre-recalibration values. Bold: SANE-F's smallest-$n$ quartile, its best subgroup on every metric (Sec.~\ref{app:subg}).
\item[] \src\file{numbers/uq_both_2stage_test_uq_subgroups.csv}, \file{hybridsane_both_flag_2stage_test_uq_subgroups.csv}
\end{tnotes}
\end{threeparttable}
\end{table}

\subsection{Extended Leaderboard}
\label{app:ext}
Table~\ref{tab:s-ext} lists runs referenced in the text but not in
main-paper Table~1: the Prithvi-EO-2.0 pure probe, the
$\mathrm{DEFF} = 1.5$ and $\beta_0$ ablations, and the ResNet-50 backbone.
The contribution of the non-RGB bands shows in the gap between SANE-F
($0.737$), which trains a spectral branch over them, and the RGB-only
DINOv3-SAT probe ($0.714$).

\begin{table}[htbp]
\centering
\small
\begin{threeparttable}
\caption{Extended level leaderboard, country-split test set.}
\label{tab:s-ext}
\begin{tabular*}{0.70\linewidth}{@{\extracolsep{\fill}}l ccccc@{}}
\toprule
Model & $r^2$ & NLL & ECE & Cov$_{90}$ & AUSE \\
\midrule
Hist.\ gradient boosting$^{\mathrm{b}}$ & 0.690 & -- & -- & -- & -- \\
Nightlights-only ridge$^{\mathrm{b}}$ & 0.281 & -- & -- & -- & -- \\
Ridge (bench.\ feat.)$^{\mathrm{b}}$ & 0.504 & -- & -- & -- & -- \\
ResNet-18, no var.\ head$^{\mathrm{b}}$ & 0.628 & -- & -- & -- & -- \\
ResNet-50, \textsc{both} (SANE) & 0.694 & 1.571 & 0.059 & 0.854 & 0.335 \\
SANE, DEFF $= 1.5$ & 0.686 & 1.637 & 0.085 & 0.848 & 0.324 \\
SANE 2-stage, $\beta_0$ head & 0.686 & 1.636 & 0.090 & 0.828 & 0.313 \\
Prithvi-EO-2.0 probe (SANE) & 0.699 & 1.571 & 0.076 & 0.852 & 0.318 \\
DINOv3 $+$ spec, mean-pool & 0.702 & 1.569 & 0.070 & 0.845 & 0.321 \\
DINOv3 $+$ spec, learned $\sigma$ & 0.712 & 1.581 & 0.081 & 0.862 & 0.313 \\
SANE-F, best seed (s2) & 0.742 & 1.559 & 0.075 & 0.831 & 0.317 \\
\bottomrule
\end{tabular*}
\begin{tnotes}
\item[] $^{\mathrm{b}}$Point predictors with no variance head, so the UQ columns are undefined; they are listed for the $r^2$ ladder alone.
\item[] \src\file{numbers/table1_level.csv}
\end{tnotes}
\end{threeparttable}
\end{table}

\subsection{Country-Clustered Intervals}
\label{app:clustered}
Seed standard deviation measures optimization variance. Because the split
is country-wise, the unit of generalization is the country, so we also
report a country-clustered nonparametric bootstrap ($B = 3{,}000$,
resampling whole countries; Table~\ref{tab:s-clustered}).

\begin{table}[!ht]
\centering
\small
\begin{threeparttable}
\caption{Country-clustered bootstrap intervals for the main downstream results.}
\label{tab:s-clustered}
\begin{tabular*}{0.70\linewidth}{@{\extracolsep{\fill}}lccc@{}}
\toprule
Quantity & point & 95\% CI & $P({>}\,0)$ \\
\midrule
Fusion gain, SANE-F source & 12.2\% & [10.3, 14.3]\% & 1.000 \\
Fusion gain, ResNet SANE & 9.9\% & [7.9, 11.9]\% & 1.000 \\
District change $r^2$, ResNet & 0.198 & [0.062, 0.374] & -- \\
District change $r^2$, SANE-F & 0.102 & [0.028, 0.193] & -- \\
Cluster change $r^2$, SANE & 0.0036 & [0.0001, 0.0106] & -- \\
\bottomrule
\end{tabular*}
\begin{tnotes}
\item[] $B = 3{,}000$ resamples of whole countries. District rows use the time-stable units of Sec.~\ref{app:gadm}.
\item[] \src\file{numbers/reviewer_stats.json}; district rows, \file{cr3_district_change_gadm.json}; cluster row, \file{cr8_cluster_change_cis.json}
\end{tnotes}
\end{threeparttable}
\end{table}

The fusion result holds in every one of $3{,}000$ country resamples across
$33$ countries, and district-scale change is bounded away from zero while
cluster-scale change is $\approx 0$ (Table~\ref{tab:s-cluster}), so the
two-scale contrast is unaffected by clustering.

\paragraph{Level task.}
With $12$ test countries, marginal intervals are necessarily wide, so the
paired comparison, in which every model is evaluated on the same countries
resampled jointly, is the informative one (Table~\ref{tab:s-paired}).
SANE-F is ahead of every same-backbone comparator and the margin over the
homoscedastic baseline excludes zero. Among the strongest representations
the ordering is consistent while the intervals overlap, the expected
resolution of a $12$-country test set; the level ladder is therefore best
read as a consistent ordering. This does not bear on the paper's argument,
since SANE-F is included to show that the strongest available
representation still does not move cluster-scale change.

\begin{table}[!ht]
\centering
\small
\begin{threeparttable}
\caption{Paired country-clustered comparison against SANE-F on the level task.}
\label{tab:s-paired}
\begin{tabular*}{0.70\linewidth}{@{\extracolsep{\fill}}lccc@{}}
\toprule
Comparator & $\Delta r^2$ & 95\% CI & $P({>}\,0)$ \\
\midrule
ResNet homosced. & $+0.067$ & [$+0.011$, $+0.117$] & 0.99 \\
ResNet SANE & $+0.048$ & [$-0.005$, $+0.105$] & 0.96 \\
Random forest & $+0.038$ & [$-0.023$, $+0.094$] & 0.91 \\
DINOv3-SAT RGB probe & $+0.020$ & [$-0.006$, $+0.045$] & 0.94 \\
DINOv3 $+$ spec concat & $-0.002$ & [$-0.030$, $+0.028$] & 0.44 \\
\bottomrule
\end{tabular*}
\begin{tnotes}
\item[] Positive $\Delta r^2$ favors SANE-F. The concat row uses that model's single best seed ($0.737$); its four-seed mean is $0.719$ (Table~\ref{tab:s-seeds}).
\end{tnotes}
\end{threeparttable}
\end{table}

\subsection{Split-Conformal Details}
\label{app:conformal}
Table~\ref{tab:s-conf} expands the split-conformal result of main-paper
Sec.~4.2: the validation-fitted factor $q$ of the interval $\mu \pm
q\sigma$, and the resulting test coverage and mean width, against each
model's own adaptive intervals. Split conformal attains its $90\%$
target on held-out countries for the ResNet and SANE-F models
($0.897$--$0.900$) and over-covers slightly for the DINOv3-SAT probe
($0.935$). Because it rescales $\sigma$, it inherits the sharpness of the
underlying model: its intervals are $14\%$ narrower on SANE-F than on the
homoscedastic model ($3.73$ against $4.32$). It is a distribution-free
coverage guarantee rather than a calibration improvement, and it supplies no
survey/model decomposition, which is the comparison of
Table~\ref{tab:s-recal}. Sec.~\ref{app:errata} explains the correction to
the review version's figures.

\begin{table}[htbp]
\centering
\small
\begin{threeparttable}
\caption{Split-conformal intervals against each model's own intervals.}
\label{tab:s-conf}
\begin{tabular*}{0.70\linewidth}{@{\extracolsep{\fill}}l ccc cc@{}}
\toprule
& \multicolumn{3}{c}{Split conformal} & \multicolumn{2}{c}{Model intervals} \\
\cmidrule(lr){2-4}\cmidrule(lr){5-6}
Base model & factor & Cov$_{90}$ & width & Cov$_{90}$ & width \\
\midrule
Homoscedastic & 1.628 & 0.897 & 4.32 & 0.900 & 4.36 \\
SANE 2-stage & 1.951 & 0.898 & 3.86 & 0.829 & 3.25 \\
DINOv3-SAT RGB probe & 1.879 & 0.935 & 3.92 & 0.888 & 3.44 \\
SANE-F & 2.127 & 0.900 & 3.73 & 0.809 & 2.88 \\
\bottomrule
\end{tabular*}
\begin{tnotes}
\item[] Factor: the validation-fitted $q$ of the interval $\mu \pm q\sigma$. The review version's DINOv3-SAT $+$ spectral row was not recomputed and is omitted.
\item[] \src conformal columns, \file{numbers/cr9_october_corrections.json}; model columns, the \file{*_uq_metrics.json} files
\end{tnotes}
\end{threeparttable}
\end{table}

\FloatBarrier
\section{Water Index: Second SDG Target}
\label{app:water}
We ran the same pipeline on SustainBench's water-access index as a
consistency check on a second target. The labels-only estimator of
Sec.~\ref{app:estimator}, run on the water labels, is only weakly
identified: $\hat s^2 = 0.88$ ($t = 2.7$; 95\% CI $0.06$--$1.82$; urban
$0.22$, rural $3.37$), where the asset index has $t = 5.09$. SANE trained
with this $\hat s^2$ (anchored first stage, variance head in the second, as
for asset wealth) matches the homoscedastic model (Table~\ref{tab:s-water}):
test $r^2$ $0.49$ against $0.47$ and NLL $1.39$ against $1.42$, with neither
difference significant across the $12$ test countries (paired
country-clustered bootstrap, $B = 3{,}000$: NLL $-0.034$, 95\% CI $-0.21$ to
$+0.13$, $P(\text{better}) = 0.61$; $r^2$ $+0.019$, $-0.02$ to $+0.06$,
$P = 0.82$). On the validation countries the homoscedastic model is slightly
more accurate ($r^2$ $0.348$ against $0.331$). We therefore report water as
a consistency check of the pipeline on a second target, not as an
improvement; it stays within the SustainBench benchmark family
(Sec.~\ref{app:limits}). The review version's row ($r^2$ $0.507$, NLL
$1.337$) came from a single-stage model trained with the asset index's
$\hat s^2$, not the method described here, and is superseded
(Sec.~\ref{app:errata}).

\begin{table}[htbp]
\centering
\small
\begin{threeparttable}
\caption{SustainBench water index, country-split test set ($n = 10{,}545$).}
\label{tab:s-water}
\begin{tabular*}{0.70\linewidth}{@{\extracolsep{\fill}}lcccc@{}}
\toprule
Model & $r^2$ & NLL & ECE & Cov$_{90}$ \\
\midrule
Homoscedastic baseline & 0.474 & 1.424 & 0.045 & 0.877 \\
SANE (2-stage, water $\hat s^2$) & 0.493 & 1.390 & 0.054 & 0.829 \\
\emph{Review version (1-stage, asset $s^2$)} & \emph{0.507} & \emph{1.337} & \emph{0.063} & \emph{0.860} \\
\bottomrule
\end{tabular*}
\begin{tnotes}
\item[] Italic row: the review version's, kept for comparison.
\item[] \src\file{numbers/cr11_water_row.json}
\end{tnotes}
\end{threeparttable}
\end{table}

\FloatBarrier
\section{Temporal Generalization (Time Split)}
\label{app:timesplit}
Retraining the identical recipes on a chronological split
(Table~\ref{tab:s-time}) shows a universal spatial-to-temporal drop that
is \emph{worst for the classical models}, ruling out a deep-learning
artifact.

\begin{table}[htbp]
\centering
\small
\begin{threeparttable}
\caption{Spatial and temporal generalization of the same recipes.}
\label{tab:s-time}
\begin{tabular*}{0.62\linewidth}{@{\extracolsep{\fill}}lccc@{}}
\toprule
Model & spatial $r^2$ & temporal $r^2$ & drop \\
\midrule
Ridge (bench.\ features) & 0.504 & 0.251 & 0.253 \\
Random forest (bench.\ feat.) & 0.697 & 0.352 & 0.345 \\
Deep homoscedastic (ResNet-18) & 0.668 & 0.527 & 0.140 \\
Deep SANE (ResNet-18) & 0.686 & 0.520 & 0.166 \\
\bottomrule
\end{tabular*}
\begin{tnotes}
\item[] Temporal test set $n = 46{,}246$.
\item[] \src temporal, \file{timesplit/}; spatial, \file{numbers/table1_level.csv}
\end{tnotes}
\end{threeparttable}
\end{table}

\FloatBarrier
\section{Wealth-Change Prediction Results}
\label{app:change}
Table~\ref{tab:s-cluster} gives the cluster-scale runs, all one to two
orders of magnitude below the ceiling ($\lambda_\Delta = 0.678$;
Table~\ref{tab:s-band}). Their change intervals are calibrated: the SANE
time-matched row covers $0.902$ of held-out pairs at a nominal $0.90$. The
final version reports district-scale change on time-stable GADM~4.1 units
(Sec.~\ref{app:gadm}); Table~\ref{tab:s-district} keeps the review
version's district rows, computed on the surveys' own region codes, for
comparison.

\begin{figure}[htbp]
\centering\begin{minipage}{0.929\linewidth}
\centering
\begin{subfigure}[t]{0.46\linewidth}
\centering
\includegraphics[height=6.6cm]{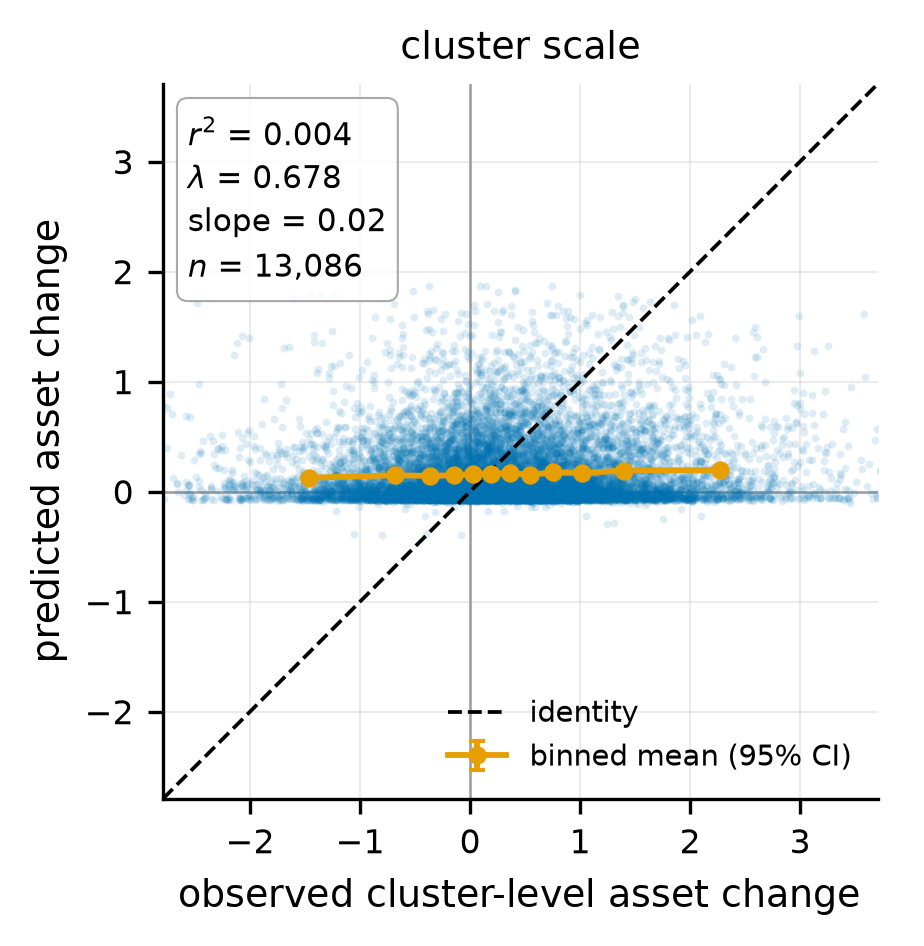}
\caption{}
\label{fig:s-twoscale-a}
\end{subfigure}\hfill
\begin{subfigure}[t]{0.5\linewidth}
\centering
\includegraphics[height=6.6cm]{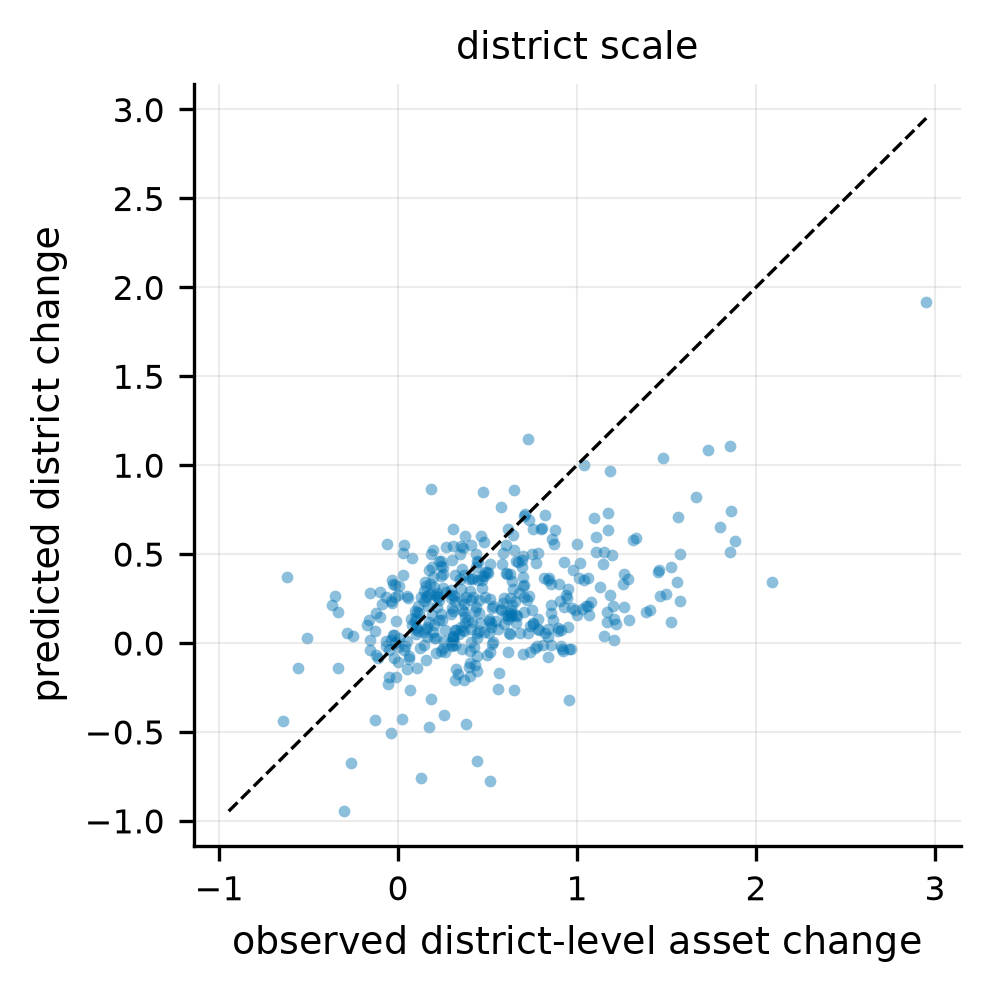}
\caption{}
\label{fig:s-twoscale-b}
\end{subfigure}
\caption{The two-scale change result. (a)~Cluster scale: predicted against
observed cluster-level change on $13{,}086$ pairs ($r^2 = 0.004$ against a
ceiling of $0.678$), with binned means and 95\% intervals. (b)~District
scale: ResNet SANE level predictions aggregated to held-out time-stable
(GADM~4.1) admin-1 districts and differenced ($r^2 = 0.198$ on $414$ pairs,
against a ceiling of $0.909$). Dashed lines: identity. The review version's
survey-code district panel ($r^2 = 0.490$) is superseded
(Sec.~\ref{app:errata}).}
\label{fig:s-twoscale}
\end{minipage}
\end{figure}

\begin{table}[htbp]
\centering
\footnotesize
\begin{threeparttable}
\caption{Cluster-scale change.}
\label{tab:s-cluster}
\begin{tabular}{@{}l cccccc@{}}
\toprule
Run & $r^2$ & NLL & ECE & Cov$_{90}$ & AUSE & $n$ \\
\midrule
Cluster $\Delta$, SANE (time-matched pairs) & 0.0036 & 1.453 & 0.043 & 0.902 & 0.502 & 13{,}086 \\
Cluster $\Delta$, learned $\sigma$ & 0.0000 & 1.422 & 0.045 & 0.903 & 0.548 & 13{,}086 \\
Cluster $\Delta$, homoscedastic & 0.0050 & 1.458 & 0.049 & 0.908 & 0.506 & 13{,}086 \\
Cluster $\Delta$, \textsc{anchored} & 0.0034 & 3.288 & 0.168 & 0.633 & 0.511 & 13{,}086 \\
Cluster $\Delta$, SANE (country holdout) & 0.0005 & 1.376 & 0.057 & 0.900 & 0.587 & 2{,}258 \\
Cluster $\Delta$, SANE (grid/time pairing) & 0.0002 & 1.480 & 0.031 & 0.876 & 0.491 & 8{,}414 \\
Cluster $\Delta$ from differenced SANE level maps & 0.0118 & 1.606 & 0.140 & 0.971 & 0.414 & 13{,}086 \\
Cluster $\Delta$, DINOv3-SAT LoRA, differenced$^{\mathrm{c}}$ & 0.023 & -- & -- & -- & -- & 13{,}086 \\
\bottomrule
\end{tabular}
\begin{tnotes}
\item[] Every entry is one to two orders of magnitude below the ceiling $\lambda_\Delta = 0.678$ and indistinguishable from predicting zero.
\item[] $^{\mathrm{c}}$UQ columns were not exported for this run; the row reports $r^2$, the quantity the comparison uses. The grid/time pairing yields $8{,}414$ pairs rather than $13{,}086$ because grid matching discards pairs that nearest-neighbor matching retains.
\item[] \src\file{numbers/table3_delta.csv}
\end{tnotes}
\end{threeparttable}
\end{table}

\begin{table}[htbp]
\centering
\footnotesize
\begin{threeparttable}
\caption{District-scale change on the surveys' own admin-1 codes (review version).}
\label{tab:s-district}
\begin{tabular}{@{}l cccccc@{}}
\toprule
Run & $r^2$ & NLL & ECE & Cov$_{90}$ & AUSE & $n$ \\
\midrule
District $\Delta$ from SANE level maps (ResNet source) & 0.4905 & 0.871 & 0.035 & 0.835 & 0.461 & 316 \\
District $\Delta$ from SANE-F level maps & 0.3513 & 0.870 & 0.014 & 0.861 & 0.495 & 316 \\
District $\Delta$, ridge de-biasing on ResNet features & 0.2215 & 1.892 & 0.232 & 0.538 & 0.352 & 316 \\
District $\Delta$, ridge de-biasing on SANE-F features & 0.0083 & 2.065 & 0.215 & 0.617 & 0.444 & 316 \\
\bottomrule
\end{tabular}
\begin{tnotes}
\item[] Held-out-country districts; ceiling $\lambda_\Delta = 0.955$. For $45\%$ of clusters these codes do not track a fixed area across rounds; the final version uses time-stable GADM~4.1 units instead (Sec.~\ref{app:gadm}, Table~\ref{tab:s-gadm}).
\item[] \src\file{numbers/table3_delta.csv}
\end{tnotes}
\end{threeparttable}
\end{table}

\paragraph{Two pairing protocols.}
Main-paper Fig.~3 uses nearest-neighbor/time pairing, matching clusters
across rounds within the displacement radius; the \emph{difflevels}
protocol instead differences two level predictions for the paired
locations. The nearest-neighbor/time numbers cluster around $0.004$, and
across the level ladder from the homoscedastic ResNet ($0.675$) to the
LoRA fine-tune ($0.741$) the difflevels numbers move only within
$0.016$--$0.029$, the range the main text quotes; the SANE difflevels row
of Table~\ref{tab:s-cluster} sits just below that window at $0.0118$,
which is measured across the ladder rather than over every run. Both
protocols give $\approx 0$, one to two orders of magnitude below the
$0.678$ ceiling.

\paragraph{Invariance across representations.}
Cluster change is $\approx\!0$ for random features, a CNN, four
foundation-model probes, and a LoRA fine-tune alike, and the best level
model in the study ($r^2 = 0.741$) reaches $0.023$ in change, roughly
$30\times$ below what the label noise alone permits. Fig.~\ref{fig:s-twoscale}
shows the two scales side by side. Where the variance of a change label
actually goes is set out in Sec.~\ref{app:lsms}, which compares the DHS
pseudo-panel against a true panel directly.

\paragraph{Survey-code districts.}
On the surveys' region codes the district figures are $0.490$ (ResNet) and
$0.351$ (SANE-F), both from pinned runs (Sec.~\ref{app:provenance}). The
strictest variant (test-country districts only) gives $r^2 = 0.588$ on
$n = 89$, and the all-countries diagnostic gives $0.371$. A learned ridge
de-biasing layer \emph{underperforms} the plain difference ($0.222$ vs.\
$0.490$), so the district result is not an artifact of extra fitting. All of
these use the survey region codes. On time-stable GADM~4.1 units the same
code gives $0.198$ (ResNet) and $0.102$ (SANE-F), the values the final main
paper reports; there the test-country-only variant gives $0.306$ on $142$
pairs and ridge de-biasing $0.024$ against $0.198$ (Sec.~\ref{app:gadm}).

\FloatBarrier
\section{Survey--Satellite Fusion Results}
\label{app:fusion}
Table~\ref{tab:s-fusion} expands main-paper Table~2 across all three
satellite sources on the identical $13{,}378$-pair revisit protocol (raw
survey MSE $0.938$ throughout). Each pair matches a round-one cluster with a
cluster of a later survey round at a nearby location (main-paper Sec.~3.7);
``revisit'' below refers to these geographically matched pairs. The Fay--Herriot image-free control
reaches MSE $0.860$ ($+8.3\%$; rural $+12.8\%$, urban $+3.7\%$, mean
weight on the label $0.798$), so
generic shrinkage earns most of the baseline gain and imagery adds up to
four further points (paired, country-clustered intervals in
Sec.~\ref{app:fh}). With a misspecified $s^2 = 1$ in the fusion weights the
gain of the same predictions falls from $+8.5\%$ to $+3.7\%$, below that
image-free control, the cleanest
demonstration that the \emph{estimated} $s^2$ is what makes the fusion
work. In Table~\ref{tab:s-lam} the weight
on the survey label rises with $n_c$ exactly as Prop.~2 requires.

\paragraph{Change fusion.}
On time-stable GADM~4.1 units the district-holdout gain is $+9.8\%$
(country-clustered 95\% CI $7.3$--$12.0$) with the ResNet prior and
$+11.1\%$ with SANE-F; on the review version's survey-code
districts it was $+9.4\%$ over $331$ units ($20$ reps, winrate $0.584$). The
mean shrinkage weight is $\bar\rho = 0.854$ at cluster scale and $0.908$ at
district scale (satellite share $14.6\%$ and $9.2\%$; survey-code
districts).

\begin{figure}[htbp]
\centering\begin{minipage}{0.929\linewidth}
\centering
\begin{subfigure}[t]{0.48\linewidth}
\centering
\includegraphics[width=\linewidth]{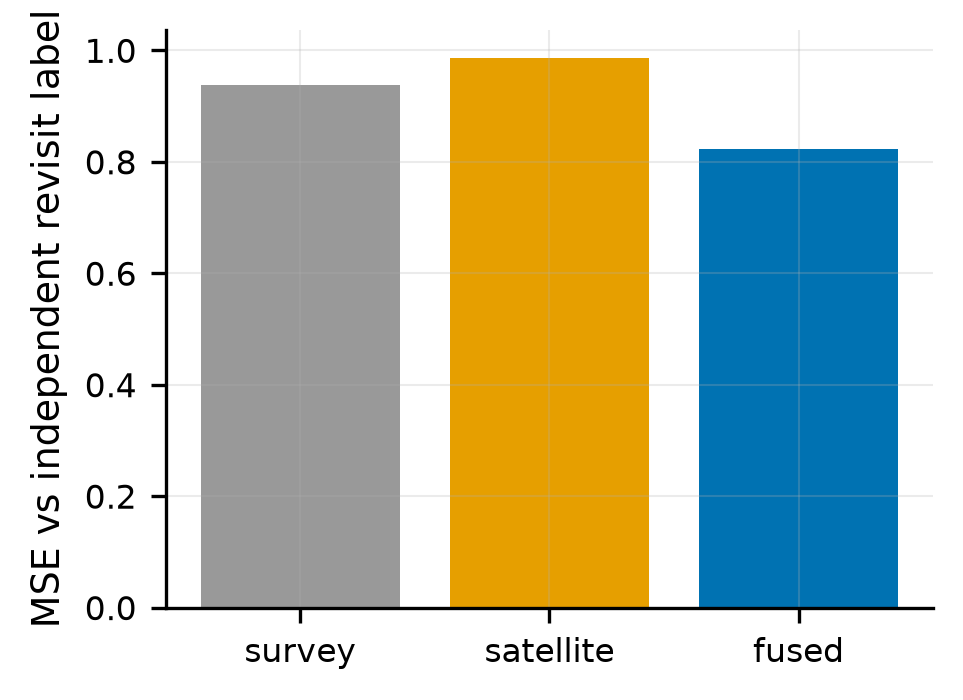}
\caption{}
\label{fig:s-fusion-a}
\end{subfigure}\hfill
\begin{subfigure}[t]{0.48\linewidth}
\centering
\includegraphics[width=\linewidth]{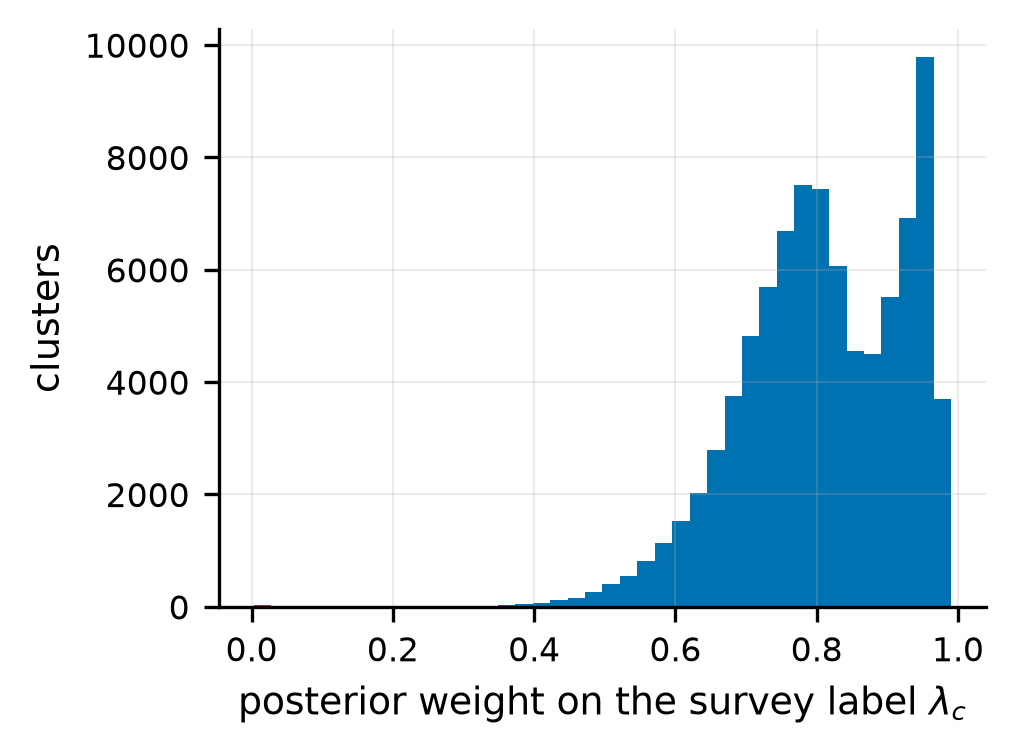}
\caption{}
\label{fig:s-fusion-b}
\end{subfigure}
\caption{Fusion diagnostics. (a)~MSE against the independent round-two label for the raw survey label, the satellite prior and the fused estimate (SANE-F source). (b)~Distribution of the posterior weight on the survey label, $\lambda_c$.}
\label{fig:s-fusion}
\end{minipage}
\end{figure}

\paragraph{Negative control.}
Predicting a district's held-out half from fused rather than raw labels is
$5.5\%$ \emph{worse} on time-stable GADM units (95\% CI $0.2$ to $21.0\%$
worse; $3.8\%$ worse with the SANE-F prior), and was $6.5\%$
worse on the review version's survey-code districts ($n = 193$ units, $20$
repetitions; last column of Table~\ref{tab:s-fusion}). The mechanism is
that the satellite prior's error is spatially correlated within a district, so pooling within one
violates the conditional-unbiasedness condition of Proposition~2
(Sec.~\ref{app:prop2}). Across time, which is the setting the paper
actually claims, the errors are independent and the guarantee holds. This
scope condition also motivates the GLS variant of Sec.~\ref{app:gls}.

\begin{table}[htbp]
\centering
\footnotesize
\begin{threeparttable}
\caption{Fusion breakdown by satellite source.}
\label{tab:s-fusion}
\begin{tabular}{@{}l cc ccc c cc c@{}}
\toprule
 & \multicolumn{2}{c}{MSE} & \multicolumn{3}{c}{Gain over raw label} & & & & \\
\cmidrule(lr){2-3}\cmidrule(lr){4-6}
Source & satellite & fused & all & rural & urban & Win rate & $\bar\lambda$ & Satellite share & District holdout \\
\midrule
GLS source & 1.124 & 0.854 & 9.0\% & 13.3\% & 4.5\% & 0.596 & 0.869 & 13.1\% & $-$6.5\% \\
ResNet SANE source & 1.094 & 0.845 & 9.9\% & 15.0\% & 4.7\% & 0.595 & 0.841 & 15.9\% & $-$6.5\% \\
SANE-F source & 0.987 & 0.824 & 12.2\% & 19.0\% & 5.2\% & 0.601 & 0.808 & 19.2\% & $-$6.1\% \\
\bottomrule
\end{tabular}
\begin{tnotes}
\item[] Raw survey MSE $0.938$ throughout. District holdout: the within-district holdout of Sec.~\ref{app:fusion} on the review version's survey-code districts ($-5.5\%$ ResNet, $-3.8\%$ SANE-F on GADM units); the fused estimator inherits the satellite prior's district-correlated bias, so the guarantee does not apply there.
\item[] \src\file{numbers/fusion_*_level_metrics.json}
\end{tnotes}
\end{threeparttable}
\end{table}

\begin{table}[!htbp]
\centering
\small
\begin{threeparttable}
\caption{Mean posterior weight on the survey label by sample-size quartile.}
\label{tab:s-lam}
\begin{tabular*}{0.50\linewidth}{@{\extracolsep{\fill}}lc@{}}
\toprule
Sample-size quartile & $\bar\lambda$ \\
\midrule
$n_c \in (5, 20]$ & 0.816 \\
$n_c \in (20, 22]$ & 0.829 \\
$n_c \in (22, 27]$ & 0.849 \\
$n_c \in (27, 108]$ & 0.875 \\
\bottomrule
\end{tabular*}
\begin{tnotes}
\item[] ResNet SANE source.
\item[] \src\file{numbers/fusion_uq_both_2stage_level_metrics.json}
\end{tnotes}
\end{threeparttable}
\end{table}

\FloatBarrier
\section{External Validation on Household Panels}
\label{app:lsms}
The DHS pseudo-panel matches nearby but distinct places, so a natural
objection is that what we call label noise is really spatial mismatch. True
household panels have none by construction. We use two: SustainBench's LSMS
change task, on which we also evaluate our DHS-trained models, and the
Nigeria General Household Survey--Panel, which validates the label model
without imagery.

\paragraph{SustainBench LSMS change task.}
SustainBench's own release of the task has $1{,}665$ change labels from
$1{,}287$ clusters and $7{,}984$ households in five countries (Ethiopia
2011--15, Malawi 2010--16, Nigeria 2010--15, Tanzania 2008--12, Uganda
2005--09--13), with $3$ to $16$ households per label (median $6$). Each
label is the mean asset change of the same households in both rounds, so
there is no spatial mismatch, and the within-cluster variance of household
changes already contains the cross-wave covariance. We apply the estimator
of Sec.~\ref{app:estimator} unchanged, with strata country $\times$ survey
pair $\times$ GADM~4.1 admin-1 (at least $8$ labels; $994$ labels in $66$
strata) and a cluster bootstrap ($B = 2{,}000$) that resamples clusters with
all their pairs.
On the benchmark's target label the estimator is identified
($\hat s^2_\Delta = 1.58$, $t = 5.7$) and bounds change $r^2$ at
$\lambda_\Delta = 0.47$ (Table~\ref{tab:s-lsms}): about half the variance of
the change labels is household sampling noise, against $\lambda = 0.81$ for
the levels of the same households.

Identification is sound. Within strata, $\mathrm{corr}(n, \text{label}) =
-0.01$ and $\mathrm{corr}(n, d^2) = -0.18$, the sign the noise model
predicts; $64\%$ of the variation in $1/n$ lies within strata; and the
identifying weight is spread across countries (Nigeria $36\%$, Ethiopia
$30\%$, Tanzania $22\%$, Uganda $7\%$, Malawi $4\%$), unlike the DHS case of
Sec.~\ref{app:nstrata}. $\lambda_\Delta$ is $0.55$, $0.47$ and $0.49$ with
minimum stratum sizes $5$, $8$ and $12$, $0.48$ without admin-1 in the
strata, and $0.47$ with country-specific $\hat s^2$, the cleaner version
because SustainBench builds the index with a separate PCA per country.
Within single countries, with each country's own $\hat s^2$, the labels are
noisier still ($\lambda_\Delta = 0.41$ Uganda, $0.35$ Ethiopia, $0.22$
Tanzania, at or below zero for Nigeria and Malawi), so the pooled value owes
part of its signal to differences between countries and survey pairs.

\begin{table}[htbp]
\centering
\footnotesize
\begin{threeparttable}
\caption{The labels-only estimator on a true household panel: SustainBench's LSMS change task.}
\label{tab:s-lsms}
\begin{tabular*}{0.90\linewidth}{@{\extracolsep{\fill}}lccccc@{}}
\toprule
Label & $\hat s^2$ ($t$) & 95\% CI & $\lambda$ & 95\% CI & sampling share \\
\midrule
indexOfDiff (benchmark target) & 1.58 (5.7) & [0.75, 2.03] & 0.47 & [0.32, 0.75] & 53\% [25, 68] \\
diffOfIndex (secondary) & 1.36 (3.7) & [0.52, 2.43] & 0.01 & [$-0.64$, 0.60] & 99\% \\
Level, same households & 2.25 (4.1) & [0.55, 3.76] & 0.81 & [0.69, 0.95] & 19\% [5, 31] \\
\bottomrule
\end{tabular*}
\begin{tnotes}
\item[] Cluster-bootstrap 95\% intervals, $B = 2{,}000$. \emph{indexOfDiff} is the benchmark's prediction target; the level row uses the round-level index of the same households.
\item[] \src\file{numbers/cr5_sustainbench_lsms_change.json}
\end{tnotes}
\end{threeparttable}
\end{table}

\paragraph{Our models on the LSMS panel.}
Both level models, trained on DHS only, were applied zero-shot to
SustainBench's LSMS imagery, with predicted change the difference of the two
predicted levels; no LSMS label is used for training or calibration. They
transfer to LSMS \emph{levels} ($r^2 = 0.48$ for ResNet SANE and $0.55$ for
SANE-F, cluster-bootstrap 95\% CIs $0.44$--$0.51$ and $0.52$--$0.59$, over
$2{,}763$ cluster-years; weakest in Ethiopia, $0.17$ and $0.08$), yet their
differenced predictions explain none of the change labels: on the benchmark target $r^2 = 0.000$ (95\% CI
$0.000$--$0.003$) for ResNet SANE and $0.001$ ($0.000$--$0.008$) for SANE-F,
against $\lambda_\Delta = 0.47$, and no single country exceeds $0.02$.
This is a transfer result, not a leaderboard entry.

\paragraph{Nigeria GHS--Panel.}
We use the harmonized NUPD release
(\texttt{NGA\_2010-2019\_NUPD\_v01\_M\_CSV}), housing module~V, waves~1
(2010/11) and~2 (2012/13), the only waves the module contains, accessed
21 July 2026; the household index is the first principal component of the
dummy-coded housing characteristics, pooled over waves. Enumeration areas
are keyed state $\times$ LGA $\times$ EA, since the EA code alone repeats
across LGAs. The panel has $497$ EAs with a median of $10$ re-interviewed
households (interquartile range $9$--$10$), and $99.3\%$ of wave-2
households were interviewed in wave~1. The sampling variance of an EA's
change is $s_1^2/n_1 + s_2^2/n_2 - 2 m c_{12}/(n_1 n_2)$, where $m$ is the
number of households interviewed in both waves and $c_{12}$ their within-EA
cross-wave covariance; the within-EA cross-wave correlation is $0.43$ (the
pooled household correlation of $0.88$ mostly reflects differences between
EAs). Sampling noise is then $39.1\%$ of EA-level change variance (EA
bootstrap 95\% CI $33.7$--$46.6\%$), and would be $66.3\%$
($56.5$--$78.9\%$) had the households been drawn afresh at the same EAs, as
DHS does. Across index
constructions the share is $39.1\%$ (first principal component), $49.9\%$
(sum of the first five) and $66.8\%$ (simple additive index); adding
$\mathcal N(0,1)$ noise to the household index raises it to $87\%$ on
average over $20$ seeds ($76$--$101\%$), so index measurement error pushes
the share up. The population and index differ from DHS, so this is a design
contrast rather than a controlled comparison: re-interviewing households,
not removing mismatch, is what reduces sampling noise.

\begin{table}[htbp]
\centering
\small
\begin{threeparttable}
\caption{Where the variance of a change label goes, under three survey designs.}
\label{tab:s-decomp}
\begin{tabular*}{0.92\linewidth}{@{\extracolsep{\fill}}lccc@{}}
\toprule
Component & DHS pseudo-panel & SustainBench LSMS & Nigeria GHS--Panel \\
 & ($13{,}378$ pairs) & ($1{,}665$ labels) & ($497$ EAs) \\
\midrule
Survey sampling noise & 28\% [23, 33] & 53\% [25, 68] & 39\% [34, 47] \\
Spatial mismatch & 43\% [38, 50] & 0 by construction & 0 by construction \\
Remainder (bounds real change) & 29\% [18, 38] & 47\% & 61\% \\
Sampling share under fresh draws & -- & -- & 66\% [57, 79] \\
\bottomrule
\end{tabular*}
\begin{tnotes}
\item[] Removing spatial mismatch by construction does not remove sampling noise; re-interviewing the same households reduces it. Shares are of $\Var(\Delta y)$ within each design, with country-clustered (DHS), cluster-bootstrap (LSMS) and EA-bootstrap (Nigeria) 95\% intervals, and are not comparable in absolute terms across columns.
\item[] \src\file{numbers/cr6_pseudopanel_variance_split.json}, \file{cr5_sustainbench_lsms_change.json}, \file{cr4_nigeria_panel.json}
\end{tnotes}
\end{threeparttable}
\end{table}

\paragraph{Scope condition.}
The within-stratum estimator is \emph{not identified} on the Nigeria
GHS--Panel, which takes an essentially fixed $10$ households per EA, so
there is no within-stratum variation in $n$ and hence no $1/n$ slope to fit;
it is identified on SustainBench's LSMS change labels, where $n$ ranges from
$3$ to $16$. The method requires variable cluster sizes. This is a genuine
scope condition on where it applies, and we state it as such.

\FloatBarrier
\section{Uncertainty-Aware Targeting}
\label{app:targeting}
This study was cut from the main text for space. The metric is the
fraction of genuinely poorest-quintile clusters missed at a given budget,
over $2{,}109$ test clusters; lower is better. Each model funds the
clusters with the lowest predicted wealth (point ranking) or the lowest
lower confidence bound $\mu - 1.645\,\sigma_{\mathrm{tot}}$ (LCB).
Table~\ref{tab:s-aid} is the $20\%$-budget snapshot and
Table~\ref{tab:s-aidsweep} the full sweep.

\begin{table}[htbp]
\centering
\small
\begin{threeparttable}
\caption{Fraction of poorest-quintile clusters missed at a $20\%$ budget.}
\label{tab:s-aid}
\begin{tabular*}{0.62\linewidth}{@{\extracolsep{\fill}}lccc@{}}
\toprule
Strategy & SANE-F & ResNet & Homosc. \\
\midrule
Oracle (true wealth) & 0.000 & 0.000 & 0.000 \\
Point-estimate ranking & 0.434 & 0.477 & 0.490 \\
Lower conf.\ bound (LCB) & 0.429 & 0.490 & 0.490 \\
Upper conf.\ bound (UCB) & 0.451 & 0.476 & 0.490 \\
Random allocation & 0.814 & 0.814 & 0.814 \\
\bottomrule
\end{tabular*}
\begin{tnotes}
\item[] Lower is better. \src\file{numbers/cr10_targeting.json}
\end{tnotes}
\end{threeparttable}
\end{table}

\begin{table}[htbp]
\centering
\small
\begin{threeparttable}
\caption{Fraction of poorest-quintile clusters missed, across budgets.}
\label{tab:s-aidsweep}
\begin{tabular*}{0.80\linewidth}{@{\extracolsep{\fill}}lcccccc@{}}
\toprule
 & \multicolumn{2}{c}{SANE-F} & \multicolumn{2}{c}{ResNet SANE} & & \\
\cmidrule(lr){2-3}\cmidrule(lr){4-5}
Budget & point & LCB & point & LCB & homosc. & random \\
\midrule
5\% & 0.8431 & 0.8421 & 0.8445 & 0.8521 & 0.8540 & 0.9478 \\
10\% & 0.6961 & 0.6913 & 0.7117 & 0.7202 & 0.7131 & 0.9066 \\
15\% & 0.5571 & 0.5524 & 0.5870 & 0.5936 & 0.5875 & 0.8592 \\
20\% & 0.4343 & 0.4291 & 0.4775 & 0.4898 & 0.4903 & 0.8137 \\
25\% & 0.3352 & 0.3229 & 0.3684 & 0.4016 & 0.3907 & 0.7672 \\
30\% & 0.2489 & 0.2319 & 0.2883 & 0.3125 & 0.2963 & 0.7183 \\
35\% & 0.1759 & 0.1655 & 0.2266 & 0.2376 & 0.2176 & 0.6705 \\
40\% & 0.1152 & 0.1038 & 0.1565 & 0.1636 & 0.1503 & 0.6188 \\
\bottomrule
\end{tabular*}
\begin{tnotes}
\item[] Lower is better; point: point-estimate ranking; LCB: lower-confidence-bound ranking.
\item[] \src\file{numbers/cr10_targeting.json}
\end{tnotes}
\end{threeparttable}
\end{table}

\paragraph{Structural finding.}
For the homoscedastic model, LCB, UCB and point ranking give
\emph{identical} results at every budget, to eight decimal places
($0.49027975$ at the $20\%$ budget). A constant $\sigma$ cannot reorder
anything, so uncertainty-aware allocation only becomes an available option
once $\sigma$ varies per cluster. That is a direct consequence of the
anchored heteroscedastic variance, and it holds at every budget.

\paragraph{Magnitude.}
Ranking by SANE-F's lower confidence bound misses $42.9\%$ of the
poorest-quintile clusters at a $20\%$ budget (point ranking $43.4\%$,
homoscedastic model $49.0\%$, random $81.4\%$). With SANE-F, LCB is ahead of
point ranking at every budget from $5$ to $40\%$, by $0.1$ to $1.7$ points,
but no single difference is significant across the $12$ test countries
(country-clustered bootstrap, $P(\text{LCB better}) = 0.67$--$0.83$); with
the ResNet flagship, LCB is slightly worse than point ranking ($49.0\%$
against $47.8\%$ at $20\%$). SANE-F's point ranking misses $5.5$ points fewer
of the poorest clusters than the homoscedastic model (95\% CI $-13.8$ to
$+1.2$; $P = 0.93$). These differences are consistent in direction but
within sampling error; the review version's LCB result ($47.0\%$ against
$47.8\%$) came from an early ResNet model and is superseded
(Sec.~\ref{app:errata}).

\FloatBarrier
\section{Extended Limitations}
\label{app:limits}

\paragraph{$s^2$ is strongly wealth-dependent.}
As Sec.~\ref{app:s2het} shows, $\hat s^2$ is $10.75$ in the poorest
tercile against $0.49$ in the richest, while we use one global $\hat s^2$
with urban/rural multipliers. Noise in the poorest clusters is therefore
understated, their true ceiling is lower than reported, and the headline
share is conservative. It also explains the poorest-quintile calibration
exception of Table~\ref{tab:s-subg}. Refining this requires household
microdata.

\paragraph{Design effect and sensor era.}
$\mathrm{DEFF} = 1.0$ is a calibrated default, not a measurement; the
exact $n_{\mathrm{eff}}$ needs household weights we do not have, and
sensitivity is in Secs.~\ref{app:deff} and~\ref{app:s2sens}. Separately,
band~7 is DMSP for surveys $\le 2011$ and VIIRS for $\ge 2012$, which are
not radiometrically comparable; survey year is exposed so that models and
evaluation can stratify (Table~\ref{tab:s-s2het} reports both eras), but
the spectral branch consumes them as a single channel.

\paragraph{Displacement is bounded, not identified.}
The semivariogram of Sec.~\ref{app:semivar} absorbs genuine fine-scale
variation, so $\sigma^2_{\mathrm{disp}}$ is overstated by an unknown
amount. The sampling-only share ($30.0\%$) is a lower bound and the
folded share ($71.9\%$) an upper envelope, never a point estimate.

\paragraph{The GLS $\omega^2$ is reported separately.}
For the accounting reason given in Sec.~\ref{app:glsoverflow}: the three
components sum to $1.18$ against $\Var(\Delta y) = 0.947$, so folding the
survey-round term in would double-count real change as noise.

\paragraph{Fine-tuning is an ablation, not the flagship.}
LoRA ($r = 8$, $q/v$ projections, adapt-then-probe) reaches level $0.741$,
above the frozen flagship's $0.737$. The frozen configuration is used as the
flagship because it carries seed error bars and a reproducible feature
cache; the fine-tuned result is reported alongside it for completeness.

\paragraph{Benchmark family.}
All satellite training and level results are DHS surveys on SustainBench
with a country-held-out split. Beyond DHS, the true-panel evidence of
Sec.~\ref{app:lsms} uses LSMS: SustainBench's LSMS change task, on which our
DHS-trained models transfer to levels but not to change, and the Nigeria
GHS--Panel, which validates the label model without imagery. The water index
(Sec.~\ref{app:water}) is a consistency check on a second target within
the same benchmark, not evidence of instrument generality.

\paragraph{Ethics and data use.}
We use only publicly released, displaced DHS coordinates and LSMS
microdata under its public-use terms, and never attempt re-identification
or recovery of true locations. Fine-grained wealth maps can be misused for
exclusionary targeting; reporting change at district scale with explicit
intervals, as the paper recommends, also limits the resolution at which
such misuse is possible.

\FloatBarrier
\section{Reproducibility}
\label{app:repro}

\subsection{Training Recipe}
All ResNet-18 runs share one recipe: ImageNet initialization with an
8-band input stem, AdamW (lr $2\times10^{-4}$, weight decay $0.01$),
cosine schedule, EMA of weights, frozen BatchNorm statistics after
warm-up, batch size $64$, $224$-px tiles with the benchmark's band
normalization, early stopping on validation NLL. Foundation-model probes
freeze the backbone and train the SANE head (and, for SANE-F, the spectral
branch) under the identical loss; two-stage variants fit the mean first,
then the variance head on frozen means. Following Seitzer et al.\ (2022)
we use $\beta$-NLL with $\beta = 0.5$, since plain NLL lets the variance
head down-weight hard examples and degrades the mean
($r^2$ $0.71 \to 0.66$). Recalibration is in Sec.~\ref{app:recal}, SANE-F
in Sec.~\ref{app:sanef}; the fusion, ceiling and power computations are
deterministic given a predictions file.

\subsection{Artifact-to-Claim Mapping}
\begin{table}[!ht]
\centering
\small
\caption{Artifact index.}
\label{tab:s-artifacts}
\begin{tabularx}{\linewidth}{@{}>{\raggedright\arraybackslash}p{4.4cm}>{\raggedright\arraybackslash}X l@{}}
\toprule
Analysis & Artifacts & Section \\
\midrule
Reliability ceilings, gap decomposition, $s^2$ band & \file{ceilings_canonical.json} (sole source for ceilings and shares) & B.3, E.5 \\
$\hat s^2$, interval, groups, per country & \file{s2_estimates.json}, \file{s2_heterogeneity.json}, \file{s2_per_country.csv} & C.1, C.2 \\
Displacement bound & \file{robust_jitter.csv}, \file{semivariogram_U.csv}, \file{semivariogram_R.csv}, \file{robust_folded_ceiling.json} & B.8, C.4 \\
DEFF and $s^2$-band sweep (superseded ceilings) & \file{robust_s2band.csv} & C.4, N.3 \\
Power law & \file{power_analysis.csv}, \file{vignette_numbers.json}, \file{district_year_sizes.json} & B.6 \\
Correlated errors, tuning constants, clustered intervals & \file{reviewer_stats.json} & B.7, C.5, F.6 \\
GLS $\hat\omega^2$ & \file{uq_both_gls_lr0.0002_wd0.01_ema_fbn_omega2.json} & B.5 \\
Level leaderboard, seeds, ablations & \file{table1_level.csv}, \file{experiment_log.csv} & F.1, F.2, F.5 \\
Recalibration & \file{recalibration_table.csv} & F.3 \\
Subgroups & \file{table2_subgroups.csv}, \file{*_test_uq_subgroups.csv} & F.4 \\
Split conformal, corrections, GLS sum & \file{cr9_october_corrections.json}, \file{*_uq_metrics.json} & E.4, F.7, P \\
Noise-model checks & \file{validate_synthetic.csv}, \file{validate_aggregation.csv}, \file{validate_pairslope.csv}, \file{cr14_clt_check_true_ea.json} & C.3, E.1--E.3 \\
Water index & \file{cr11_water_row.json}; run directory \file{water/} & G \\
Time split & \file{timesplit/}; spatial baseline in \file{table1_level.csv} & H \\
Cluster and district change & \file{table3_delta.csv}, \file{delta_admin_*}, \file{cr3_district_change_gadm.json}, \file{cr8_cluster_change_cis.json}, \file{cr15_fig3_numbers.json} & C.1, I, O.3 \\
Fusion, level and change & \file{fusion_*_metrics.json} (change weights: \file{fusion_uq_both_2stage_change_metrics.json}), \file{fh_baseline.json}, \file{cr1_fusion_vs_fh_paired.json}, \file{cr13_district_fusion_gadm.json} & J, O.1, O.3 \\
True household panels & \file{cr5_sustainbench_lsms_change.json}, \file{cr4_nigeria_panel.json} & K \\
Targeting & \file{cr10_targeting.json} & L \\
Sample size within strata & \file{cr2_sample_size_within_strata.json}, \file{cr12_leaveout_s2.json} & O.2 \\
Change-variance split & \file{cr6_pseudopanel_variance_split.json} & O.4 \\
\bottomrule
\end{tabularx}

\vspace{4pt}
\parbox{\linewidth}{\raggedright\footnotesize Paths are relative to the
root of the code repository. Files are in \file{numbers/}
unless another directory is shown; \file{src/} holds the code, and
\file{water/} and \file{timesplit/} the two auxiliary studies.}
\end{table}
Table~\ref{tab:s-artifacts} indexes every claim to its artifact. Code
entry points are \file{src/estimate_s2.py} and
\file{src/noise_model.py} (estimator),
\file{src/losses.py} (SANE and GLS), \file{src/train_uq_hybrid.py}
(SANE-F), \file{src/canonical_ceiling.py}, \file{src/eb_fusion.py},
\file{src/robustness.py} (displacement and power),
\file{src/recalibrate.py}, \file{src/validate_noise_model.py},
\file{src/lsms_validate.py}, \file{src/aid_allocation.py},
\file{src/reviewer_stats.py}, and \file{src/figures_extra.py}; the
final-version analyses come from \file{src/camera_ready.py} (items cr1--cr4
and cr6--cr15) and \file{src/lsms_change.py} (cr5).
\file{MANIFEST.json} at the repository root lists the $42$ artifacts of the
review version, each with its SHA-256, byte size and producing command,
together with the Python and package requirements and the dataset
identifiers (SustainBench; LSMS \texttt{NGA\_2010-2019\_NUPD\_v01\_M},
accessed 21 July 2026); \file{numbers/README.md} lists the final-version
files with their regeneration commands and external inputs (GADM~4.1
level-1 boundaries; SustainBench's LSMS change release).
Regeneration commands are listed in \file{README.md} at the repository
root, which also serves as the reproducibility checklist source;
\file{requirements.txt} pins the environment.

\subsection{Provenance Notes}
\label{app:provenance}
Every number in this supplement is read from a released artifact file,
named in the note under its table or indexed in
Table~\ref{tab:s-artifacts}. In the code repository the artifacts are
in \file{numbers/}, the code in \file{src/}, and the two auxiliary studies
in \file{water/} and \file{timesplit/}, with \file{MANIFEST.json} and
\file{README.md} at its root; the final-version
files are \file{numbers/cr1_*} to \file{cr15_*}.

Ceilings, reliabilities and the gap decomposition come from
\file{numbers/ceilings_canonical.json} and from no other file.
\file{numbers/robust_s2band.csv} also contains an $s^2$-band sweep, but its
ceilings ($\lambda_{\mathrm{lvl}} = 0.978$, cluster $\lambda_\Delta = 0.788$
at the point estimate) come from a superseded computation and disagree with
the canonical file ($0.966$ and $0.678$); Table~\ref{tab:s-band} reports the
canonical values.

The \texttt{change\_admin} entry point overwrites per-source district files
unless \texttt{-{}-source-tag} is passed. The survey-code district figures
of Sec.~\ref{app:change} are pinned in
\file{delta_admin_resnet_difflevels} ($0.490$) and
\file{delta_admin_sanef_difflevels} ($0.351$); an earlier draft quoted
$0.367$ from an unpinned run, and that value is superseded.

Where an earlier value has been superseded we say so explicitly rather than
silently dropping it (Secs.~\ref{app:ablations}, \ref{app:change}
and~\ref{app:errata}).

\FloatBarrier
\section{Additional Analyses and Robustness Checks}
\label{app:final}
This section reports the analyses added for the final version, in the
order of the main paper. All use the released predictions and public labels; nothing was
retrained except the water run of Sec.~\ref{app:water}. Bootstrap seed $42$
throughout.

\subsection{Paired Comparison of Fusion and \texorpdfstring{Fay--Herriot}{Fay-Herriot}}
\label{app:fh}
The image-free Fay--Herriot control of Sec.~\ref{app:fusion} recovers most
of the fusion gain, so the question is what the satellite prior adds on
\emph{identical} pairs. On the same $13{,}378$ revisit pairs, we score each
round-one estimator against the independent round-two label and report the
increment $(\mathrm{MSE}_{\mathrm{FH}} - \mathrm{MSE}_{\mathrm{fused}}) /
\mathrm{MSE}_{\mathrm{raw}} \times 100$, the extra reduction in points of raw
MSE, with a paired country-clustered bootstrap ($B = 3{,}000$) that
resamples the $33$ countries and applies each draw to every estimator. The
point estimates
reproduce the review files exactly (raw $0.9382$, Fay--Herriot $0.8603$,
fused $0.8453$ ResNet and $0.8236$ SANE-F). The SANE-F increment is positive
in all $3{,}000$ resamples, the ResNet increment in $96\%$
(Table~\ref{tab:s-fh}). The same bootstrap gives gains over the raw label of
$8.3\%$ ($6.5$--$10.5$) for Fay--Herriot, $9.9\%$ ($7.9$--$11.9$) for ResNet
fusion and $12.2\%$ ($10.2$--$14.4$) for SANE-F fusion; the slight
difference from Table~\ref{tab:s-clustered} is bootstrap noise.

\begin{table}[htbp]
\centering
\small
\begin{threeparttable}
\caption{Imagery increment over Fay--Herriot on identical revisit pairs.}
\label{tab:s-fh}
\begin{tabular*}{0.75\linewidth}{@{\extracolsep{\fill}}lcclccc@{}}
\toprule
Pairs & $n$ & Countries & Prior & Increment & 95\% CI & $P({>}\,0)$ \\
\midrule
All & 13.4k & 33 & SANE-F & $+3.91$ & [$2.18$, $5.62$] & 1.000 \\
 & &  & ResNet & $+1.60$ & [$-0.15$, $3.17$] & 0.962 \\
Held-out & 4.8k & 14 & SANE-F & $+5.52$ & [$2.08$, $8.30$] & 1.000 \\
 & &  & ResNet & $+2.92$ & [$-0.32$, $5.34$] & 0.963 \\
\bottomrule
\end{tabular*}
\begin{tnotes}
\item[] Increment in points of raw MSE; paired country-clustered bootstrap, $B = 3{,}000$. Held-out: pairs in held-out countries.
\item[] \src\file{numbers/cr1_fusion_vs_fh_paired.json}
\end{tnotes}
\end{threeparttable}
\end{table}

\subsection{Sample Size within Strata}
\label{app:nstrata}
The estimator identifies $s^2$ from within-stratum variation in $n$
(Sec.~\ref{app:ident}); if $n$ tracked wealth within strata, that variation
could confound the slope. It does not, in any way that moves the estimate
(the estimator's $2{,}158$ strata and $82{,}786$ clusters). The pooled
within-stratum correlation of $n$ with demeaned wealth is $-0.029$ (urban
$-0.061$, rural $-0.005$). Stratum by stratum ($2{,}105$ strata with any
variation in $n$) the median correlation is $-0.044$ (interquartile range
$-0.23$ to $0.15$): small, but outside the $\pm 0.01$ band obtained by
shuffling $n$ within strata, so larger clusters tend to be very slightly
poorer. Controlling for satellite-predicted wealth and its square leaves
$\hat s^2$ at $2.42$ or $2.33$ (Table~\ref{tab:s-nstrata}); controlling for
the label itself would be mechanical, since $d^2$ is a function of $y$.
Within strata $\mathrm{corr}(n, d^2) = -0.031$, the sign the noise model
predicts: smaller samples scatter more, which is the identifying signal
rather than a confounder. Within-stratum variation is $10.4\%$ of the total
variation in $n$ and $26.1\%$ of that in $1/n$, the regressor.

\paragraph{Where the variation comes from.}
The public cluster file reports only the number of households entering the
asset index, not the selected take, household result codes or vacant
dwellings, so it cannot show directly why $n$ varies, and we make no claim
about it. Across all strata $44.6\%$ of clusters sit at their stratum's
modal $n$, $37.2\%$ below it and $18.3\%$ above ($3.5\%$ more than three
above). The identifying weight is concentrated: two surveys whose cluster
takes vary by design, Colombia 2010 ($42\%$) and Egypt 2014 ($25\%$), carry
$67\%$ of it from $7.6\%$ of the clusters ($n$ ranges $5$--$24$ and
$5$--$108$; $47\%$ of their clusters lie above the modal take). In all
other countries the pattern fits a fixed take less losses ($47\%$ of
clusters at the mode, $37\%$ below, $2\%$ more than three above).

\paragraph{Excluding Colombia and Egypt.}
Without these two surveys $\hat s^2 = 6.47$ (from them alone, $0.26$),
consistent with the strong wealth dependence of $s^2$
(Table~\ref{tab:s-s2het}). That value is not admissible: it exceeds the
largest $\hat s^2$ the sampling-corrected semivariogram of
Sec.~\ref{app:semivar} admits, $2.95$. At that maximum the identified
sampling share of the level-to-change gap rises from $30.0\%$ to $38.9\%$
and the pseudo-panel split of Sec.~\ref{app:split} becomes $36/32/32$, so the
reported estimate is conservative.

\begin{table}[htbp]
\centering
\small
\begin{threeparttable}
\caption{$\hat s^2$ under wealth controls and without the two surveys that carry most of the identifying weight.}
\label{tab:s-nstrata}
\begin{tabular*}{0.62\linewidth}{@{\extracolsep{\fill}}lcc@{}}
\toprule
Specification & $\hat s^2$ & 95\% CI \\
\midrule
As in the paper & 2.30 & [1.25, 3.60] \\
$+$ satellite wealth, square (ResNet) & 2.42 & [1.37, 3.74] \\
$+$ satellite wealth, square (SANE-F) & 2.33 & [1.29, 3.63] \\
Strata $\times$ satellite-wealth tercile & 1.53 & [0.64, 2.59] \\
Excluding Colombia 2010, Egypt 2014 & 6.47 & -- \\
Colombia 2010, Egypt 2014 only & 0.26 & -- \\
\bottomrule
\end{tabular*}
\begin{tnotes}
\item[] $500$ stratum-bootstrap draws, so the base interval differs slightly from the band of Table~\ref{tab:s-band}.
\item[] \src\file{numbers/cr2_sample_size_within_strata.json}, \file{cr12_leaveout_s2.json}
\end{tnotes}
\end{threeparttable}
\end{table}

Splitting each stratum further by satellite-wealth tercile gives $1.53$
($0.64$--$2.59$), inside the bootstrap band across which every ceiling and
share is reported (Table~\ref{tab:s-band}).

\subsection{District Change on Time-Stable Units}
\label{app:gadm}
The review version aggregated clusters to the surveys' own admin-1 codes.
For $45.5\%$ of clusters the survey's region code does not map one-to-one
onto a fixed GADM unit, so these codes do not track a fixed area across
rounds. The final version assigns each held-out-country cluster to a
GADM~4.1 level-1 polygon ($27{,}185$ by point-in-polygon on the released,
displaced coordinates; $134$ to the nearest polygon), the same polygons in
every round, and otherwise keeps the review protocol: district-years with at
least five clusters, $n$-weighted means, pairs of the same unit at least
three years apart, test pairs with the second round in 2015 or later, the
difference-of-levels predictor, and a country-clustered bootstrap
($B = 3{,}000$). The
same code reproduces the review version's survey-code row exactly ($316$
pairs, $r^2 = 0.4905$).

On time-stable units (Table~\ref{tab:s-gadm}) district change $r^2$ is
$0.198$ with the ResNet flagship and $0.102$ with SANE-F, well above the
cluster-scale $0.0036$ (95\% CI $0.0001$--$0.0106$), and every district
interval clears the cluster interval. The bound is $0.909$ and never binds.
The district-years entering these pairs pool a median of $21$ clusters, and
the median pair about $20$ per round once both rounds are combined, so it
detects a change of $0.31$\,SD ($0.53$ with displacement;
Sec.~\ref{app:power}). Label noise is $8\%$ of the gap between level and
district change
for ResNet ($0.041$ of $0.489$) and $7\%$ for SANE-F ($0.044$ of $0.633$),
so at this scale the gap is a modeling problem, not a noise problem.
ResNet beats SANE-F at district scale although SANE-F is the better level
model; we report both and offer no explanation. The robustness checks of
Table~\ref{tab:s-gadmrob} keep district change between $0.08$ and $0.31$ in
every variant, and a learned ridge de-biasing layer again underperforms the
plain difference.

The district fusion of Sec.~\ref{app:fusion} on these units gains $+9.8\%$
(95\% CI $7.3$--$12.0$) with the ResNet prior and $+11.1\%$ with SANE-F; the
within-district holdout is $5.5\%$ worse ($0.2$--$21.0\%$; SANE-F $3.8\%$);
these district-years pool a median of $33$ clusters (interquartile range
$24$--$56$).

\begin{table}[htbp]
\centering
\footnotesize
\begin{threeparttable}
\caption{District-level wealth-change prediction under alternative administrative boundaries.}
\label{tab:s-gadm}
\begin{tabular}{@{}l ccc cc cc c c@{}}
\toprule
Model & Pairs & Districts & Countries & $r^2$ & 95\% CI & $\lambda$ & 95\% CI & $r^2/\lambda$ & $\lambda$, displ. \\
\midrule
\multicolumn{10}{@{}l}{\emph{Survey region codes (review version)}} \\
ResNet & 316 & 124 & 12 & 0.490 & [0.17, 0.76] & 0.955 & [0.89, 0.99] & 0.514 & 0.913 \\
SANE-F & 316 & 124 & 12 & 0.351 & [0.09, 0.66] & 0.955 & & 0.368 & 0.913 \\
\midrule
\multicolumn{10}{@{}l}{\emph{GADM 4.1 time-stable admin-1 units (final version)}} \\
ResNet & 414 & 152 & 13 & 0.198 & [0.062, 0.374] & 0.909 & [0.85, 0.97] & 0.218 & 0.825 [0.72, 0.93] \\
SANE-F & 414 & 152 & 13 & 0.102 & [0.028, 0.193] & 0.909 & & 0.112 & 0.825 \\
\bottomrule
\end{tabular}
\begin{tnotes}
\item[] Held-out countries. Uncertainty: country-clustered bootstrap, $B = 3{,}000$, 95\% intervals. $\lambda$ depends only on the labels, so its interval is shared by both models. $r^2/\lambda$: the noise-corrected $r^2$; last column: the ceiling with displacement included.
\item[] \src\file{numbers/cr3_district_change_gadm.json}
\end{tnotes}
\end{threeparttable}
\end{table}

\begin{table}[htbp]
\centering
\small
\begin{threeparttable}
\caption{Robustness of district-change $r^2$ on GADM units.}
\label{tab:s-gadmrob}
\begin{tabular*}{0.62\linewidth}{@{\extracolsep{\fill}}lcc@{}}
\toprule
Variant & ResNet & SANE-F \\
\midrule
As reported ($414$ pairs) & 0.198 & 0.102 \\
Excluding Tanzania ($228$ pairs) & 0.239 & 0.108 \\
$\ge 10$ clusters per district-year ($356$) & 0.119 & 0.088 \\
Leave one country out & 0.139--0.239 & 0.075--0.124 \\
Test-country clusters only ($142$) & 0.306 & 0.109 \\
Ridge de-biasing layer & 0.024 & 0.000 \\
\bottomrule
\end{tabular*}
\begin{tnotes}
\item[] \src\file{numbers/cr3_district_change_gadm.json}
\end{tnotes}
\end{threeparttable}
\end{table}

\subsection{Split of the Change-Label Variance}
\label{app:split}
Main-paper Sec.~3.7 splits $\Var(\Delta y)$ on the $13{,}378$ revisit pairs
into sampling, spatial mismatch and a remainder that bounds real change.
Sampling is $\hat s^2_g/n_1 + \hat s^2_g/n_2$ with the urban/rural
$\hat s^2$; mismatch is twice the sampling-corrected spatial semivariance
(Sec.~\ref{app:semivar}) at each pair's own separation (median
$1.31$\,km); the remainder is what is left.
Table~\ref{tab:s-split} gives the split with country-clustered intervals.
The remainder, $0.257$ ($0.14$--$0.37$), is the ${\approx}0.26$ the main
paper compares with the ${\approx}1.3$ of unexplained level variance per
round. Evaluating every pair at the full $2$/$5$\,km radius instead
overstates mismatch for rural pairs, whose semivariogram is still rising
between $1$ and $5$\,km; interpolating within lag bins changes nothing.

\begin{table}[htbp]
\centering
\small
\begin{threeparttable}
\caption{Split of the pseudo-panel change-label variance, $\Var(\Delta y) = 0.876$, on the $13{,}378$ revisit pairs.}
\label{tab:s-split}
\begin{tabular*}{0.70\linewidth}{@{\extracolsep{\fill}}lccc@{}}
\toprule
Mismatch taken at & sampling & mismatch & remainder \\
\midrule
Each pair's separation & 27.9 [23, 33] & 42.7 [38, 50] & 29.3 [18, 38] \\
\quad urban & 9.0 & 58.6 & 32.5 \\
\quad rural & 46.8 & 27.1 & 26.0 \\
Same, interpolated & 27.9 & 42.8 & 29.2 \\
Full $2$/$5$\,km radius & 27.9 & 48.6 & 23.5 \\
\bottomrule
\end{tabular*}
\begin{tnotes}
\item[] Percent of $\Var(\Delta y)$, with country-clustered 95\% intervals.
\item[] \src\file{numbers/cr6_pseudopanel_variance_split.json}
\end{tnotes}
\end{threeparttable}
\end{table}

\FloatBarrier
\section{Corrections and Revision History}
\label{app:errata}
Every value below was printed in the review version of this supplement and
has been corrected or replaced. Table~\ref{tab:s-errata} lists each change,
and the notes explain the consequential ones.

\begin{table}[!ht]
\centering
\footnotesize
\caption{Values corrected since the review version.}
\label{tab:s-errata}
\begin{tabularx}{\linewidth}{@{}>{\raggedright\arraybackslash}p{3.1cm}>{\raggedright\arraybackslash}p{2.3cm}>{\raggedright\arraybackslash}p{3.3cm}>{\raggedright\arraybackslash}X l l@{}}
\toprule
Item & Review version & Final version & Cause & Sec. & File \\
\midrule
Split-conformal coverage & ${\approx}0.99$ & $0.90$ ($0.897$--$0.935$) & Interval scored as $\mu \pm 1.645\,q\sigma$ instead of $\mu \pm q\sigma$; widths are also $1.645$ times smaller & \ref{app:conformal} & \texttt{cr9} \\
Fusion gain, $s^2 = 1$ in the weights & $+8.5\%$ & $+3.7\%$ & Printed value kept the estimated $s^2$ in the fusion weights & \ref{app:ablations}, \ref{app:fusion} & \texttt{cr9} \\
GLS displacement component & $0.353$ & $0.392$ & Recomputed & \ref{app:glsoverflow}, \ref{app:limits} & \texttt{cr9} \\
GLS components, sum & $1.14$ & $1.18$ & Follows from the row above & \ref{app:glsoverflow}, \ref{app:limits} & \texttt{cr9} \\
District change $r^2$, ResNet & $0.490$ & $0.198$ & Survey region codes replaced by time-stable GADM~4.1 units & \ref{app:change}, \ref{app:gadm} & \texttt{cr3} \\
District change $r^2$, SANE-F & $0.351$ & $0.102$ & As above & \ref{app:change}, \ref{app:gadm} & \texttt{cr3} \\
District change fusion & $+9.4\%$ & $+9.8\%$ & As above & \ref{app:fusion}, \ref{app:gadm} & \texttt{cr13} \\
Within-district holdout & $-6.5\%$ & $-5.5\%$ & As above & \ref{app:fusion}, \ref{app:gadm} & \texttt{cr13} \\
Detectable district change & $0.21$\,SD (median district-year, $44$ clusters) & $0.31$\,SD, $0.53$ with displacement (median held-out pair, about $20$ clusters per round) & Power now computed on the district pairs that enter change comparisons & \ref{app:power} & \texttt{cr13} \\
Nigeria panel, sampling share & $78$--$82\%$ & $39\%$ ($34$--$47\%$); $66\%$ under fresh draws & Merged EA keys and the independent-draw formula & \ref{app:lsms} & \texttt{cr4} \\
Nigeria panel, noise injection & $96\%$ & $87\%$ (mean of $20$ seeds) & The printed value was a single draw & \ref{app:lsms} & \texttt{cr4} \\
Nigeria subsampling check & $\hat s^2 = 0.659$ vs.\ $0.646$ & Removed & Holds by construction with merged EA groups & \ref{app:lsms} & \texttt{cr5} \\
Normality check, ICC & $0.637$ & $0.818$ & Households grouped by EA number alone, merging EAs & \ref{app:clt} & \texttt{cr14} \\
Normality check, coverage & $89.7$--$91.1\%$ & $90.1$--$90.8\%$ & As above & \ref{app:clt} & \texttt{cr14} \\
Water index, SANE $r^2$ & $0.507$ & $0.493$ & Single-stage model trained with the asset index's $s^2$ & \ref{app:water} & \texttt{cr11} \\
Water index, SANE NLL & $1.337$ & $1.390$ & As above & \ref{app:water} & \texttt{cr11} \\
Targeting, LCB vs.\ point ($20\%$ budget) & $47.0\%$ vs.\ $47.8\%$ & SANE-F $42.9\%$ vs.\ $43.4\%$; ResNet $49.0\%$ vs.\ $47.8\%$ & Early ResNet model & \ref{app:targeting} & \texttt{cr10} \\
\bottomrule
\end{tabularx}

\vspace{4pt}
\parbox{\linewidth}{\raggedright\footnotesize Files are in \file{numbers/} as \file{cr<k>_*} (Table~\ref{tab:s-artifacts}). Survey-code district values are kept, labeled, for comparison.}
\end{table}

\paragraph{Details.}
\begin{itemize}[itemsep=1pt]
\item \textbf{Split-conformal coverage} (Sec.~\ref{app:conformal},
Table~\ref{tab:s-conf}). The review version scored the interval as
$\mu \pm 1.645\,q\sigma$; split conformal is $\mu \pm q\sigma$. Corrected
coverage is $0.90$ ($0.897$--$0.935$), not ${\approx}0.99$, and widths are
$1.645$ times smaller.
\item \textbf{Fusion with $s^2 = 1$} (Secs.~\ref{app:ablations},
\ref{app:fusion}). The printed $+8.5\%$ kept the estimated $s^2$ in the
fusion weights; with $s^2 = 1$ the gain is $+3.7\%$.
\item \textbf{GLS components} (Secs.~\ref{app:glsoverflow},
\ref{app:limits}). Displacement $0.353 \to 0.392$; sum $1.14 \to 1.18$.
\item \textbf{District change} (Secs.~\ref{app:power}, \ref{app:clustered},
\ref{app:change}, \ref{app:fusion}; Fig.~\ref{fig:s-twoscale}). The review
version used the surveys' region codes: $r^2$ $0.490$ (ResNet) and $0.351$
(SANE-F), change fusion $+9.4\%$, within-district holdout $-6.5\%$, and a
power calculation on the median district-year ($44$ clusters, $0.21$\,SD).
The final version uses time-stable GADM units: $0.198$ and $0.102$,
$+9.8\%$ and $-5.5\%$, and power on the median held-out district pair
(about $20$ clusters per round, $0.31$\,SD; $0.53$ with displacement).
Survey-code values are kept, labeled, for comparison.
\item \textbf{Nigeria true panel} (Sec.~\ref{app:lsms}). The printed
$78$--$82\%$ sampling share used merged EA keys (the EA code alone repeats
across LGAs) and the independent-draw formula; with full keys and the
cross-wave covariance of re-interviewed households it is $39\%$
($34$--$47\%$), $66\%$ under fresh draws, and the $96\%$ noise-injection
figure was a single draw. The subsampling check of the review
version ($\hat s^2 = 0.659$ against $0.646$; its Table~32 and Fig.~7) holds by
construction with merged EA groups and is removed; SustainBench's LSMS
change task now carries the true-panel evidence.
\item \textbf{Normality of the cluster mean} (Sec.~\ref{app:clt}). The
review version's check grouped Nigeria households by EA number alone, which
merges different EAs (its filter of EAs with at least $20$ households
selected only such merged groups); with full keys the ICC is $0.818$, not
$0.637$, and nominal $90\%$ intervals cover $90.1$--$90.8\%$ at
$n = 5$--$22$. The conclusion is unchanged.
\item \textbf{Water row} (Sec.~\ref{app:water}). The printed row ($r^2$
$0.507$, NLL $1.337$) came from a single-stage model trained with the asset
index's $s^2$; retrained as described, SANE matches the homoscedastic
model.
\item \textbf{Targeting} (Sec.~\ref{app:targeting}). The printed LCB result
($47.0\%$ against point $47.8\%$) came from an early ResNet model; with the
reported models LCB is ahead for SANE-F only, and not significantly.
\item \textbf{Smaller items.} SatMAE is ViT-L (Table~\ref{tab:s-seeds});
semi-synthetic $\lambda$ recovery is within $0.01$, not $0.007$
(Sec.~\ref{app:synth}); the claim that the temporal barrier ``is not
representational'' is removed (Sec.~\ref{app:sanef}); the DINOv3-SAT $+$
spectral conformal row was not recomputed and is omitted
(Table~\ref{tab:s-conf}).
\end{itemize}

\end{document}